\pdfoutput=1
\documentclass{article}
\usepackage{iclr2027_conference,times}
\iclrfinalcopy

\usepackage[T1]{fontenc}
\usepackage[utf8]{inputenc}
\usepackage{microtype}
\usepackage{inconsolata}
\usepackage{latexsym}
\usepackage{amsmath}
\usepackage{amssymb}
\usepackage{booktabs}
\usepackage{multirow}
\usepackage[table]{xcolor}
\usepackage{makecell}
\usepackage{array}
\usepackage{graphicx}
\usepackage{fvextra}
\usepackage{adjustbox}
\usepackage{tabularx}
\usepackage[most]{tcolorbox}
\usepackage{enumitem}
\usepackage{placeins}
\usepackage{needspace}
\makeatletter\newcommand\captionof[1]{\def\@captype{#1}\caption}\makeatother 
\usepackage{pifont}
\usepackage{hyperref}
\usepackage{url}
\makeatletter\g@addto@macro{\UrlBreaks}{\do\-}\makeatother 
\newcommand{\doi}[1]{doi: \href{https://doi.org/#1}{\nolinkurl{#1}}}
\usepackage{wrapfig}
\usepackage{needspace}

\SetEnumitemKey{paper}{leftmargin=1.6em, itemsep=1pt plus 1pt, topsep=1pt plus 1.5pt, parsep=0pt, partopsep=0pt}
\makeatletter
\let\iclrparagraph\paragraph
\renewcommand\paragraph{\@startsection{paragraph}{4}{\z@}{0.5ex plus 0.2ex minus 0.1ex}{-1em}{\normalsize\bf}}
\makeatother

\DeclareUnicodeCharacter{2713}{\checkmark}
\DeclareUnicodeCharacter{2717}{\ding{55}}

\newcolumntype{L}{>{\raggedright\arraybackslash}X}
\newtcolorbox{mdbox}{
  enhanced,
  breakable,
  boxrule=0.6pt,
  arc=2pt,
  left=6pt,right=6pt,top=6pt,bottom=6pt,
  before skip=0.8\baselineskip,
  after skip=0.8\baselineskip
}

\definecolor{itemLog}{HTML}{3D405B}\definecolor{itemLogBg}{HTML}{FBFBFC}
\definecolor{itemQ}{HTML}{B45309}\definecolor{itemQBg}{HTML}{FFF8EB}
\definecolor{itemA}{HTML}{14695E}\definecolor{itemABg}{HTML}{F0F8F6}
\definecolor{itemWL}{HTML}{5B21B6}\definecolor{itemWLBg}{HTML}{F6F2FE}
\newtcolorbox{itembox}[4][]{enhanced, boxrule=0.5pt, arc=2pt, colframe=#2!55!white, colback=#3, colbacktitle=#3,
  coltitle=#2, fonttitle=\sffamily\bfseries\footnotesize, title={#4}, titlerule=0pt, toptitle=3.5pt, bottomtitle=0pt,
  left=5pt, right=5pt, top=3pt, bottom=4pt, boxsep=0pt, middle=3pt, before skip=0pt, after skip=0pt,
  fontupper=\fontsize{7.6}{9.1}\selectfont, fontlower=\fontsize{7.6}{9.1}\selectfont, #1}
\newcommand{\itemtag}[1]{\tcbox[on line, boxrule=0.4pt, arc=3pt, colframe=itemQ!45!white, colback=white, left=3pt,
  right=3pt, top=1pt, bottom=1pt, boxsep=0pt, fontupper=\sffamily\fontsize{6.4}{7}\selectfont]{#1}}
\newcommand{\itemsec}[1]{\hangindent=1.1em\hangafter=1\noindent{\sffamily\bfseries #1}\enspace{\color{black!45}\ldots}\par}
\newcommand{\itemsubsec}[1]{\hangindent=2.2em\hangafter=1\noindent\hspace*{1.1em}{\sffamily #1}\enspace{\color{black!45}\ldots}\par}
\definecolor{qualBad}{HTML}{B42318}\definecolor{qualGood}{HTML}{067647}
\newcounter{qualcard}
\tcbset{qualcell/.style={fontupper=\fontsize{7.4}{8.9}\selectfont\raggedright, fontlower=\fontsize{7}{8.4}\selectfont\sffamily,
  space to upper, top=2.5pt, middle=2.5pt, bottom=3pt, segmentation style={solid, line width=0.3pt, black!18}}}
\newcommand{\qualno}[1]{\textcolor{qualBad}{\ding{55}\enspace\textbf{#1}}}
\newcommand{\qualyes}[1]{\textcolor{qualGood}{\ding{51}\enspace\textbf{#1}}}
\newcommand{\qualcard}[7]{\stepcounter{qualcard}%
\begin{itembox}[top=2.5pt, bottom=3pt]{itemQ}{itemQBg}{Question\hfill{\mdseries #1}}
#2
\end{itembox}\par\vspace{3pt}
\begin{minipage}[t]{0.262\textwidth}
\begin{itembox}[qualcell, equal height group=qual\arabic{qualcard}]{itemA}{itemABg}{Expert reference}
#3
\end{itembox}
\end{minipage}\hfill
\begin{minipage}[t]{0.362\textwidth}
\begin{itembox}[qualcell, equal height group=qual\arabic{qualcard}]{itemLog}{itemLogBg}{Qwen3.5-27B}
#4
\tcblower
\qualno{#5}
\end{itembox}
\end{minipage}\hfill
\begin{minipage}[t]{0.362\textwidth}
\begin{itembox}[qualcell, equal height group=qual\arabic{qualcard}]{itemWL}{itemWLBg}{WellLog-LLM-27B}
#6
\tcblower
\qualyes{#7}
\end{itembox}
\end{minipage}}
\definecolor{mylightgray}{gray}{0.95}
\definecolor{ourslightgray}{gray}{0.90}
\definecolor{darkblue}{RGB}{0,51,102}
\definecolor{closedband}{HTML}{CCFFFF}
\definecolor{openband}{HTML}{CCFFCC}
\definecolor{wlbInk}{HTML}{1F2A37}\definecolor{wlbBlue}{HTML}{1F78B4}\definecolor{wlbText}{HTML}{176492}
\definecolor{ppNavy}{HTML}{1C2B4A}\definecolor{ppText}{HTML}{0A6C5E}
\definecolor{hfInk}{HTML}{1F2937}\definecolor{hfText}{HTML}{9A5B00}
\newcommand{\brandlogo}[2]{\raisebox{\dimexpr0.5\fontcharht\font`H-0.5\height\relax}{\includegraphics[height=#1]{#2}}}
\newcommand{\brandlink}[3]{{\hypersetup{pdfborder={0 0 0}}\href{#1}{\begin{tabular}[t]{@{}c@{}}#2\rule[-7pt]{0pt}{7pt}\\[1pt]#3\end{tabular}}}}

\title{Expert-Reviewed Benchmark and\\ Domain-Specialized LLM for Subsurface\\ Well-Log Interpretation}
\author{%
\textbf{Sambal Shikhar$^{1}$, Lee Ming Xiang$^{2}$, Zhaksylyk Kabashev$^{1}$} \\
\textbf{Jean Lahoud$^{1}$,Sandesh Bharadwaj$^{1}$,Sunil Kumar Sahu$^{2}$, Onkar Pandit$^{2}$, Martin Takáč$^{1}$} \\
\textbf{Rao Muhammad Anwer$^{1}$, Federico Castanedo$^{2}$, Hisham Cholakkal$^{1}$} \\[3pt]
\normalfont $^{1}$Mohamed Bin Zayed University of Artificial Intelligence \\
\normalfont $^{2}$Inception42, UAE
}
\date{}

\begin{document}

\maketitle
\vspace{-6pt} 
\fancyhead{}
\renewcommand{\headrulewidth}{0pt}
\begin{abstract}
Well-log interpretation requires reasoning over long, multivariate, depth-indexed measurements.
The oil and gas industry relies on it to identify hydro\-carbon-bearing zones, estimate reserves, and plan well completions, among other tasks.
Although large language models (LLMs) could accelerate this process, how well they handle it is largely unknown.
We introduce \mbox{\textbf{WellLogBench}}, the first expert-reviewed benchmark for this task, built with over 1,000 hours of expert review: 1,075 validated QA pairs across six petrophysical categories and three reasoning levels, from single-formation interpretation to cross-formation and multi-well synthesis.
To make raw LAS logs usable by LLMs, we develop \textbf{Petrophys}, a Python petrophysics library that turns million-token depth-indexed logs into compact, lithology-aware structured contexts with reproducible calculations; Dynamic Feature Selection (DFS) then cuts the context supplied to the model by up to 70\%.
We also present \mbox{\textbf{WellLog-LLM}}, a domain-specialized model family built on three open backbones: \texttt{K2-Horizon-3.7B}, \texttt{K2-Horizon-7B}, and \texttt{Qwen3.5-27B}.
Each backbone is trained with our post-training recipe of direct preference optimization (DPO) and group relative policy optimization (GRPO), then refined through inference-time Group Relative Context Optimization (GRCO).
On the full benchmark, \texttt{GPT-5.6 Luna} (high) leads with an Overall score of 71.4.
WellLog-LLM-27B reaches \textbf{66.9}, on par with one of the strongest open-weight models, the 763B \texttt{DeepSeek V4.1 Flash}, with \textbf{28$\boldsymbol{\times}$ fewer parameters}, and WellLog-LLM-7B comes within one point of it with \textbf{109$\boldsymbol{\times}$ fewer}.
Both surpass the 1T-parameter \texttt{Kimi-K2.6} and are on par with or better than the closed-source \texttt{Gemini 2.5 Pro}, and WellLog-LLM-3.7B is on par with \texttt{Kimi-K2.6}.
Post-training raises the Overall score of every backbone by 9 to 11 points, and in Response Adequacy all three variants trail only \texttt{GPT-5.6 Luna} (high).
Their scores on the public and private splits agree within 0.1 point.

\end{abstract}

\vspace{-6pt}
\begin{center}
\makebox[0.33\textwidth][c]{\brandlink{https://welllogbench.com/}%
  {\sffamily\bfseries\fontsize{12.5}{15}\selectfont\brandlogo{20pt}{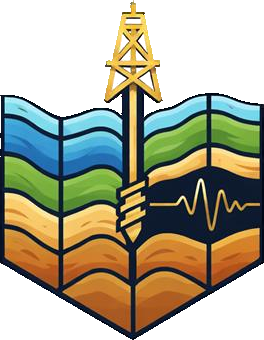}\hspace{6pt}\textcolor{wlbInk}{WellLog}\textcolor{wlbBlue}{Bench}}%
  {\sffamily\fontsize{8}{10}\selectfont\textcolor{wlbText}{welllogbench.com}}}%
\textcolor{black!22}{\rule[-19.5pt]{0.5pt}{34pt}}
\makebox[0.33\textwidth][c]{\brandlink{https://welllogbench.com/petrophys/}%
  {\sffamily\bfseries\fontsize{12.5}{15}\selectfont\brandlogo{20pt}{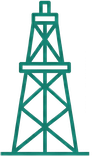}\hspace{6pt}\textcolor{ppNavy}{Petrophys}}%
  {\sffamily\fontsize{8}{10}\selectfont\textcolor{ppText}{welllogbench.com/petrophys}}}%
\textcolor{black!22}{\rule[-19.5pt]{0.5pt}{34pt}}%
\makebox[0.33\textwidth][c]{\brandlink{https://huggingface.co/datasets/EnergyAI-MBZUAI/WellLogBench}%
  {\sffamily\bfseries\fontsize{12.5}{15}\selectfont\brandlogo{20pt}{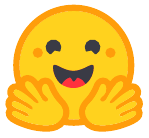}\hspace{6pt}\textcolor{hfInk}{Hugging Face}}%
  {\sffamily\fontsize{8}{10}\selectfont\textcolor{hfText}{EnergyAI-MBZUAI/WellLogBench}}}
\end{center}

\begin{figure}[p]
    \centering
    \includegraphics[width=\textwidth,trim={4.5 9.2 4.5 2.5},clip]{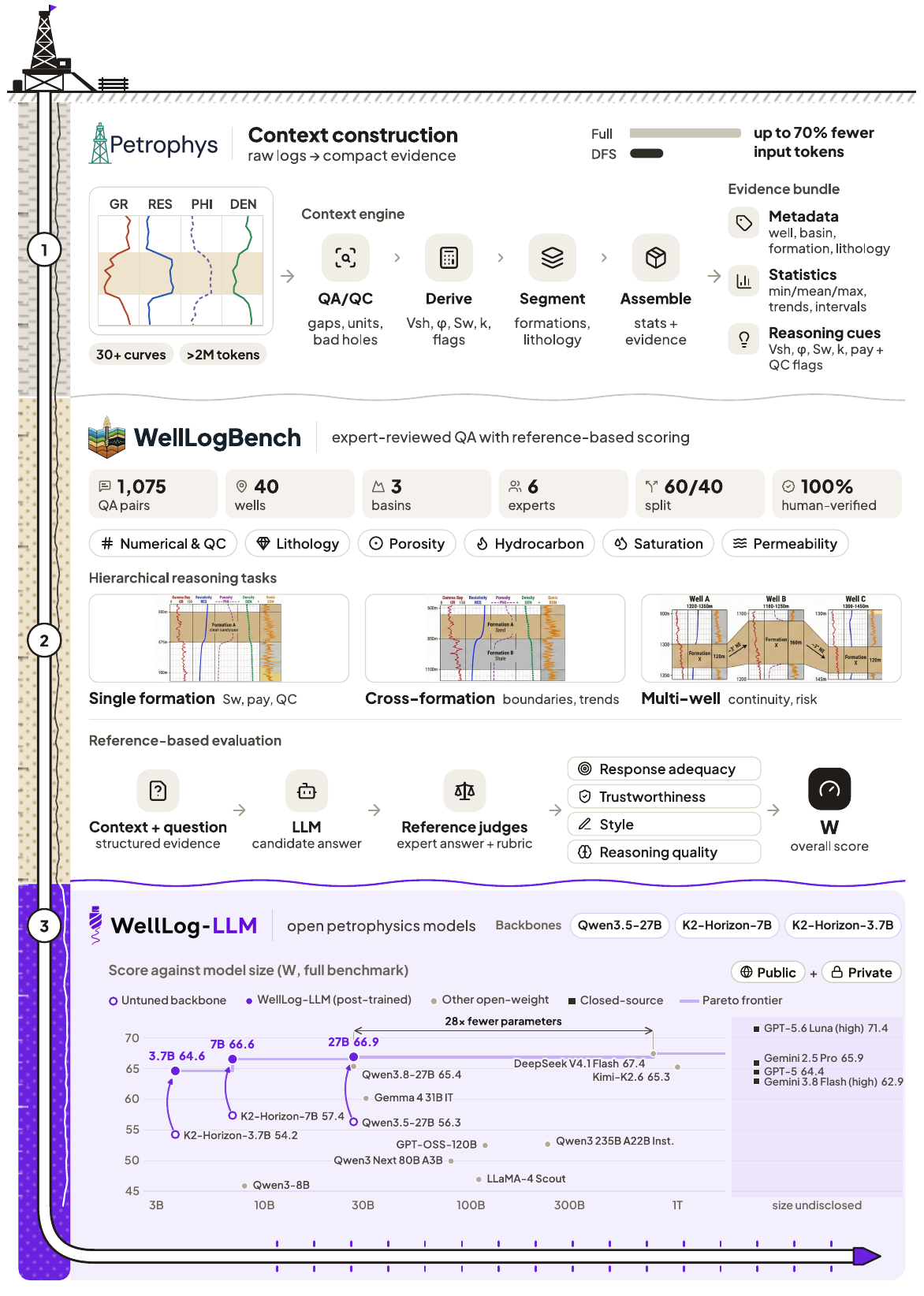}
    \setlength{\abovecaptionskip}{2pt}
    \caption{\textbf{Overview of WellLogBench and WellLog-LLM.} (1) Petrophys turns raw LAS logs (over 2M tokens per well) into quality-controlled, lithology-aware evidence, and query-conditioned DFS cuts the input tokens by up to 70\%. (2) WellLogBench contains 1,075 expert-reviewed QA pairs from 40 wells in three basins, scored against expert references on four rubrics combined into the Overall score ($W$ in panel 3). (3) WellLog-LLM post-trains three open backbones with DPO, GRPO, and GRCO. On the full benchmark (Table~\ref{tab:full_overall_models}), the three variants (arrows from their untuned backbones: Qwen3.5-27B with DFS, the K2-Horizon backbones with full context) form the frontier of score against model size (three systems below 44 not shown); Table~\ref{tab:overall_models} reports the public split.}
    \label{fig:overview}
\end{figure}

\section{Introduction}

Large Language Models (LLMs) have become increasingly capable reasoning assistants, with strong performance across scientific question answering, multi-step reasoning, and domain-specific tasks \citep{wei2022chain, kojima2022large, qiu2025quantifying}, and they have been adapted to specialized domains such as chemistry~\citep{bran2024chemcrow}, finance~\citep{wu2023bloomberggpt}, and time-series analysis~\citep{jin2024timellm}.
Yet many scientific workflows require reasoning over 
long, multivariate numerical measurements with domain-specific structure and dependencies~\citep{kong2025timemqa,wu2026scits}.  Answering questions about these measurements requires identifying relevant intervals, combining signals, and applying domain-specific calculations while maintaining consistency with the underlying evidence. 
How to enable LLMs to perform these operations reliably over long measurement records remains a challenge~\citep{merrill2024tsreasoning,chow2024tsreasoning}.

\begin{figure}[!t]
\centering
\begin{itembox}{itemQ}{itemQBg}{Question\hfill\itemtag{Permeability}\hspace{2pt}\itemtag{Single-Formation}\hspace{2pt}\itemtag{Geolink, well 30/6-5}}
\vspace{1pt}Which zones within the STATFJORD FM.\ TOP formation indicate the presence of mobile hydrocarbons, as inferred from permeability models and resistivity-based invasion profiles?
\end{itembox}\par\vspace{5pt}
\begin{itembox}[left=3pt, right=3pt, bottom=2pt]{itemLog}{itemLogBg}{Well logs\quad{\mdseries Statfjord Fm., 3223.1--3556.1\,m, rendered with Petrophys}}
\includegraphics[width=\linewidth]{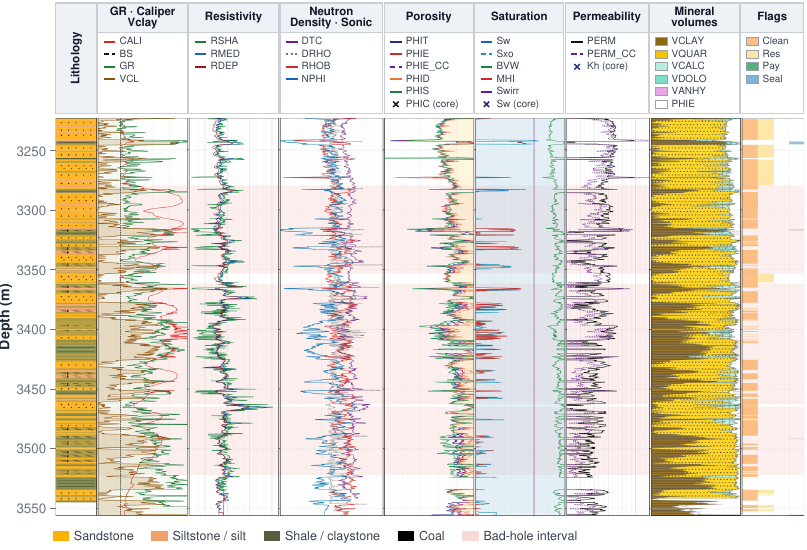}
\end{itembox}\par\vspace{5pt}
\begin{itembox}{itemA}{itemABg}{Expert reference answer\quad{\mdseries 1,108 words; section headings listed, conclusion quoted with omissions marked}}
\vspace{1pt}%
\begin{minipage}[t]{0.415\linewidth}\raggedright
{\sffamily\bfseries\color{itemA} Sections of the answer}\par\vspace{2pt}
\itemsec{Formation Overview}
\itemsec{Movable Hydrocarbon Analysis}
\itemsubsec{Movable Hydrocarbon Index (MHI)}
\itemsubsec{Invasion Profile and Permeability Integration}
\itemsubsec{Zones with Potential for apparent movable low-water-saturation fluids}
\itemsec{Data Limitations and Recommendations}
{\sffamily\bfseries Conclusions}\enspace{\color{itemA}$\rightarrow$}\par
\end{minipage}\hfill
\begin{minipage}[t]{0.56\linewidth}
{\sffamily\bfseries\color{itemA} Conclusions}\par\vspace{0.5pt}
\begin{itemize}[leftmargin=1.0em, labelsep=0.4em, itemsep=1.5pt, topsep=1.5pt, parsep=0pt, partopsep=0pt]
    \item \textbf{Primary zone of interest}: 3315.1--3318.2\,m (silt) shows the strongest log-indicated evidence for apparent movable low-water-saturation fluids (MHI 0.4793, SW 0.4751) and very good permeability streaks, though it is heavily caveated by bad hole conditions.
    \item \textbf{Secondary zones}: Silt intervals 3330.8--3337.5\,m and 3363.3--3369.8\,m show moderate potential and good to very good permeability streaks.
    \item \textbf{Water-bearing reservoirs}: The 3269.0--3272.8\,m crossbedded sand [\ldots] is interpreted as water-bearing (SW 0.9986, MHI 1.0) despite excellent permeability.
    \item \textbf{Artifact Warning}: The extremely low SW and MHI in the shale interval 3242.6--3244.7\,m is likely a model artifact and does not represent reservoir potential.
\end{itemize}
\end{minipage}
\end{itembox}
\caption{\textbf{A WellLogBench item}: a public Single-Formation Permeability question, the logs of its formation, and the expert reference answer. The answer's section headings are listed and its conclusion is quoted with omissions marked [\ldots].}
\label{fig:example_item}
\end{figure}

Well-log interpretation is a central task in petrophysics and a demanding case of this problem.
Well logs are measurements recorded continuously along a borehole, from which the industry estimates lithology, porosity, fluid saturation, permeability, and reservoir quality.
A single interpretation requires complex reasoning all at once:
\begin{itemize}[paper]
    \item \textbf{Evidence localization in long, multivariate records.} A single Log ASCII Standard (LAS) file can hold more than 30 interdependent curves and can exceed \textbf{2M tokens} as raw text, while the interval that decides an answer may be a few meters thick. The model has to find that interval and notice where curves are missing or unreliable.
    \item \textbf{Multivariate integration.} Each curve responds to several properties at once: the rock matrix, its pore space, the fluid in it, clay content, and the borehole itself. High resistivity, for example, may indicate hydrocarbons or a tight, low-porosity rock, and the porosity curves over the same interval tell the two apart.
    \item \textbf{Causal reasoning over competing explanations.} One observation can have several causes, each leading to a different conclusion. A low density reading may come from pore space, which makes the interval a reservoir candidate, or from an enlarged borehole, which makes the reading unreliable; the answer has to pick the cause that the other curves support.
    \item \textbf{Multi-step numerical reasoning.} Quantities are computed in a chain: shale volume enters porosity, porosity enters water saturation, and saturation determines pay, with the model at each step chosen by lithology. An early error shifts every later value, and because pay is decided by cutoffs, a few percent can change whether an interval counts as pay.
    \item \textbf{Physical constraints.} Every value must satisfy the petrophysical relations that link tool response to rock and fluid~\citep{ellis2007well}, together with their limits. A well-written answer can still give values that are physically impossible.
\end{itemize}
Cross-formation and multi-well questions repeat this reasoning for each formation or well and then compare the results, and every answer is a long-form interpretation that also states what the data cannot resolve.
Recent LLM systems for well logs orchestrate petrophysical tools or classify lithology \citep{chen2026multiagent_welllog,cheng2026geomind}, and petroleum-geoscience benchmarks are knowledge exams \citep{ermilov2026formationeval}. None evaluates long-form, interval-level and cross-well interpretations of LAS-derived evidence against expert references (Sec.~\ref{sec:related}).

To bridge this gap, we introduce \textbf{WellLogBench}, an expert-reviewed benchmark that contains 1,075 question–answer pairs derived from 40 public wells across three basins.
It covers six petrophysical categories and three reasoning levels: Single-Formation, Cross-Formation, and Multi-Well (Figure~\ref{fig:overview}).
Figure~\ref{fig:example_item} shows one item: the logs of a 333\,m formation, a question that requires combining permeability models with resistivity invasion profiles, and the sectioned expert reference answer.
Initial questions and answers are generated under expert-designed templates, audited by a separate model, and manually reviewed or corrected by senior petrophysicists.

We then ask whether targeted post-training can bring compact open models close to much larger systems on this task.
To this end, we build \textbf{WellLog-LLM} on three open backbones and pair it with query-conditioned context reduction, so that long well-log contexts fit practical token budgets.

Our contributions are as follows:
\begin{enumerate}[paper]
    \item \textbf{Benchmark} (Sec.~\ref{sec:benchmark}). We introduce the first expert-reviewed benchmark for well-log reasoning: \textbf{1,075 QA pairs over 40 wells from three basins}, refined through more than \textbf{1,000 hours of collective expert review} and split 60/40 into public and private leaderboard sets.
    \item \textbf{Evaluation protocol} (Sec.~\ref{sec:eval_metrics}). To reliably evaluate answers containing numerous numerical and derived quantities, we introduce a dual reference-based LLM-as-a-Judge protocol, including a dedicated numerical judge, and validate it against blinded expert ratings and alternative judges.
    \item \textbf{Petrophys} (Sec.~\ref{sec:context_engineering}). We develop an open-source petrophysics library that transforms raw LAS logs into lithology-aware structured contexts through quality control (QA/QC), petrophysical derivations, segmentation, and rule-based flagging.
    \item \textbf{Long-context inference} (Sec.~\ref{sec:long_context}). To enable efficient reasoning over long well-log contexts, we introduce Dynamic Feature Selection (DFS) for single-formation questions and hierarchical decomposition for cross-formation and multi-well questions.
    \item \textbf{WellLog-LLM} (Sec.~\ref{sec:petro_tuned}). We develop a petrophysics-specialized model family on three open backbones, Qwen3.5-27B, K2-Horizon-7B, and K2-Horizon-3.7B, trained with our post training recipe DPO->GRPO->GRCO.
\end{enumerate}

\section{Related Work}
\label{sec:related}

\paragraph{Scientific and Geoscientific Reasoning.} General science benchmarks (ScienceQA \citep{lu2022learn}, MMLU \citep{hendrycks2021measuring}) omit petrophysics and its data formats. Geoscience LLMs and benchmarks, such as K2 \citep{deng2023k2}, GeoGalactica \citep{lin2024geogalactica}, OceanGPT \citep{bi2024oceangpt}, ClimaQA \citep{manivannan2025climaqa}, and EarthSE \citep{xu2026earthse}, build questions from papers, textbooks, or figures, testing knowledge rather than reasoning over raw measurements.

\paragraph{Machine Learning for Well Logs.}
Machine learning for well logs spans reservoir-property estimation \citep{pore_perm_ml}, lithofacies classification \citep{shi2024lithofacies,fluvial_lithofacies_ml,welllog_images_dl}, physics-informed models \citep{petrophysics_informed_ml,physics_integrated_nn}, well-log foundation models \citep{wlfm_foundation,tgs_welllog_fm}, and curve prediction and imputation \citep{density_ml,sensors2025rockphysics,gaia_logging_llm,welllog_gan_generation}.

\paragraph{LLMs and Benchmarks in Petroleum Workflows.}
LLMs enter petroleum workflows through domain pre-training \citep{eckroth2025energyllm}, report drafting \citep{iptc2025_llm_reports}, and, recently, agents that orchestrate log-processing tools or classify lithology \citep{chen2026multiagent_welllog,luo2026llm_agent_welllog,cheng2026geomind}; these are evaluated by task accuracy or case studies. Petroleum QA benchmarks such as FormationEval \citep{ermilov2026formationeval} and PetroBench \citep{wang2026petrobench} are multiple-choice or short-answer knowledge tests without measurement data, and frontier models exceed 97\% on the former. No prior benchmark evaluates long-form, multi-step \emph{interpretation} of long, multivariate, LAS-derived contexts against expert references.

\paragraph{Long-Context Time-Series Reasoning.}
Well logs are ultra-long, multivariate depth-indexed series requiring interval aggregation, trend reasoning, and cross-curve consistency. Long-context benchmarks such as LongBench \citep{bai2024longbench} and RULER \citep{hsieh2024ruler} are text-centric. Time-series evaluations report persistent zero-shot reasoning gaps \citep{merrill2024tsreasoning,chow2024tsreasoning,kong2025timemqa}, and SciTS \citep{wu2026scits} shows that serializing long scientific signals as text degrades LLMs, which motivates structured contexts. WellLogBench fills this gap with expert-reviewed reasoning tasks over ultra-long well-log contexts.

\section{WellLogBench: Design and Data Creation}
\label{sec:benchmark}
\begin{figure}[!t]
    \centering
    \includegraphics[width=0.9\textwidth]{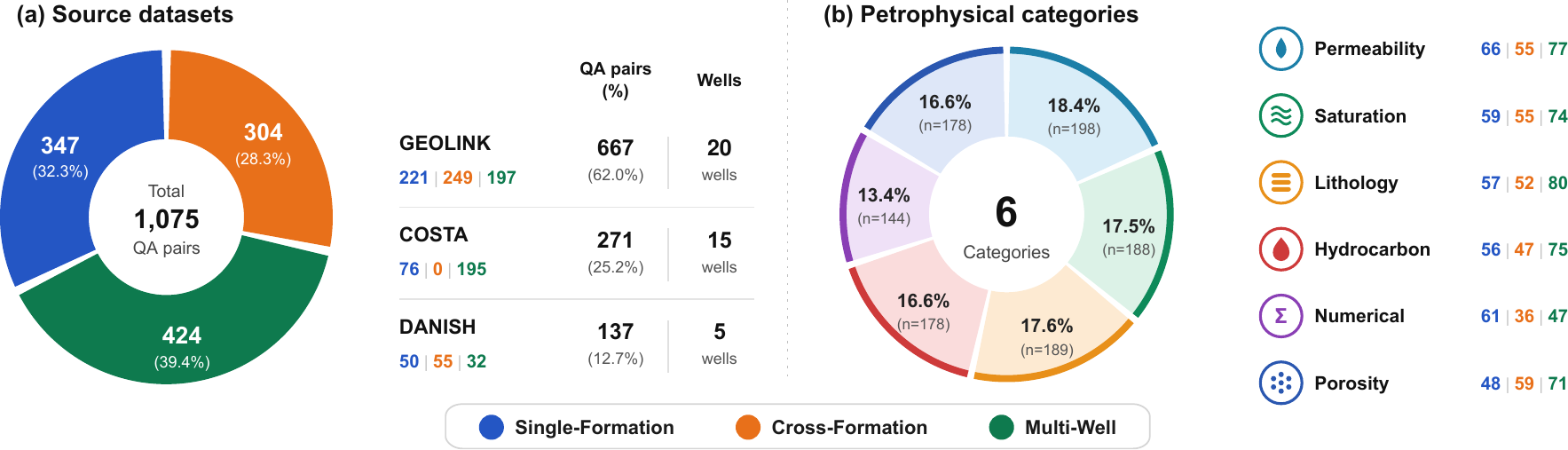}
    \caption{\textbf{WellLogBench composition.} The left panel summarizes the full benchmark (1,075 QA pairs; 646 public, 429 private) by reasoning level and source dataset; the right panel shows the six petrophysical categories and their Single-Formation, Cross-Formation, and Multi-Well counts.}
    \label{fig:benchmark_composition}
\end{figure}

\begin{figure}[!t]
    \centering
    \includegraphics[width=\textwidth,trim={14.5 0 15 11.5},clip]{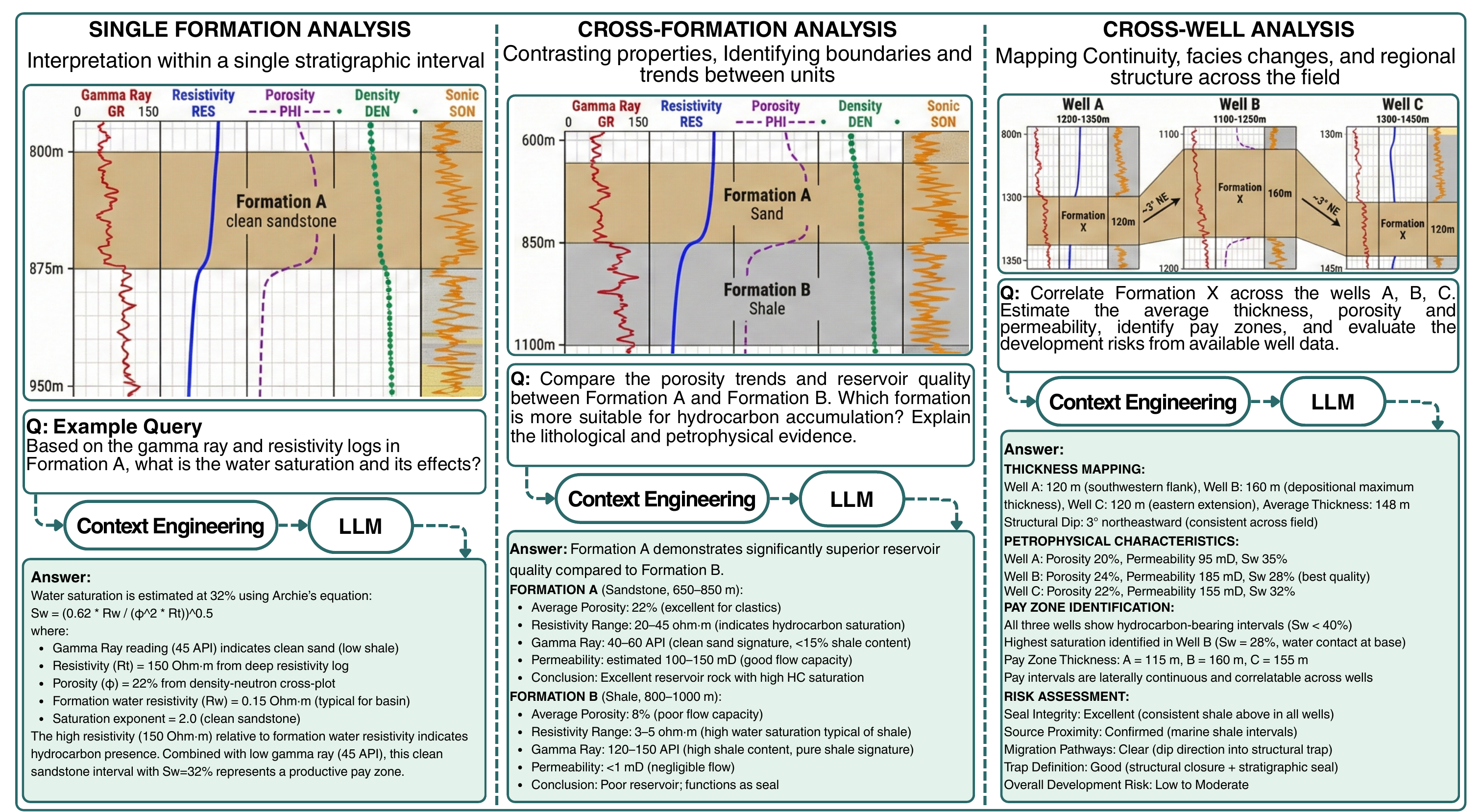}
    \caption{\textbf{The three reasoning levels in WellLogBench}, shown on schematic logs with an example question and answer for each: Single-Formation (left), Cross-Formation (middle), and Multi-Well (right; labeled cross-well analysis in the diagram). Values are illustrative, not benchmark items.}
    \label{fig:reasoning_levels}
\end{figure}

\paragraph{Overview.} WellLogBench comprises 1,075 expert-reviewed QA pairs from 40 public LAS wells across three basins, covering six petrophysical categories and three reasoning levels. Items are generated with Gemini 2.5 Pro \citep{gemini2025pro} from lithology-aware contexts, audited by GPT-5 \citep{openai2025gpt5}, and validated by experts (Sec.~\ref{sec:qa_pipeline}). Three principles guide construction:
\begin{itemize}[paper]
    \item \textbf{Domain authenticity}: questions are drawn from real interpretation and reporting workflows.
    \item \textbf{Reasoning complexity}: tasks range from direct retrieval and computation to multi-step interpretation with cross-curve consistency checks.
    \item \textbf{Geological diversity}: items span multiple basins, lithologies (carbonate, clastic, mixed), and acquisition conditions.
\end{itemize}

\subsection{Data Sources, Categories, and Reasoning Levels}
\paragraph{Data sources.} We curate three public repositories spanning clastic, carbonate, and chalk-dominated settings (Figure~\ref{fig:benchmark_composition}(a); formations, lithologies, and representative well-log plots in Appendix~\ref{app:appendix_geology}):
\begin{itemize}[paper]
    \item \textbf{Geolink}: North Sea, mixed clastic--carbonate; 667 pairs \citep{gama2024_geolink_dataset}.
    \item \textbf{COSTA}: Middle Eastern carbonate; 271 pairs \citep{costa_model_dataset}.
    \item \textbf{Danish}: mostly Upper Cretaceous--Danian chalk; 137 pairs \citep{geus_subsurface_data_denmark}.
\end{itemize}

\paragraph{Categories.} Questions span six categories that exercise multi-step numerical reasoning, multivariate integration, causal reasoning, and decision-making under uncertainty. For each category we show a few subcategories below:
\begin{itemize}[paper]
    \item \textbf{Numerical \& QC}: log quality and formation statistics, such as outliers and spikes, resistivity and borehole consistency checks, distributions of derived logs, and correlations between them.
    \item \textbf{Porosity}: total and effective porosity, pore-system types and secondary porosity, agreement with core data, and mineralogical controls on reservoir quality.
    \item \textbf{Saturation}: water saturation with lithology-appropriate models and parameters, formation water resistivity, bulk volume water and fluid movability, and saturation--height behavior.
    \item \textbf{Hydrocarbon}: hydrocarbon-bearing intervals and fluid type, mobility from invasion profiles, fluid contacts, and commercial pay under cutoffs.
    \item \textbf{Permeability}: rock-type-dependent permeability models, hydraulic flow units from the flow zone indicator (FZI) and reservoir quality index (RQI), invasion profiles, and movable-fluid potential.
    \item \textbf{Lithology}: lithology and mineral composition from log responses, rock-type proportions, depositional sequences, and lithology-controlled reservoir quality.
\end{itemize}

\paragraph{Reasoning levels.} Each category is posed at three reasoning levels (Figures~\ref{fig:benchmark_composition}(b) and~\ref{fig:reasoning_levels}):
\begin{itemize}[paper]
    \item \textbf{Single-Formation}: analyze logs and derive properties within one stratigraphic interval.
    \item \textbf{Cross-Formation}: compare formations within one well, identifying boundaries and explaining variations.
    \item \textbf{Multi-Well}: regional correlation and trend synthesis across wells for the same formation.
\end{itemize}

\subsection{Context Engineering with Petrophys}
\label{sec:context_engineering}
\begin{figure}[!t]
    \centering
    \includegraphics[width=0.96\textwidth]{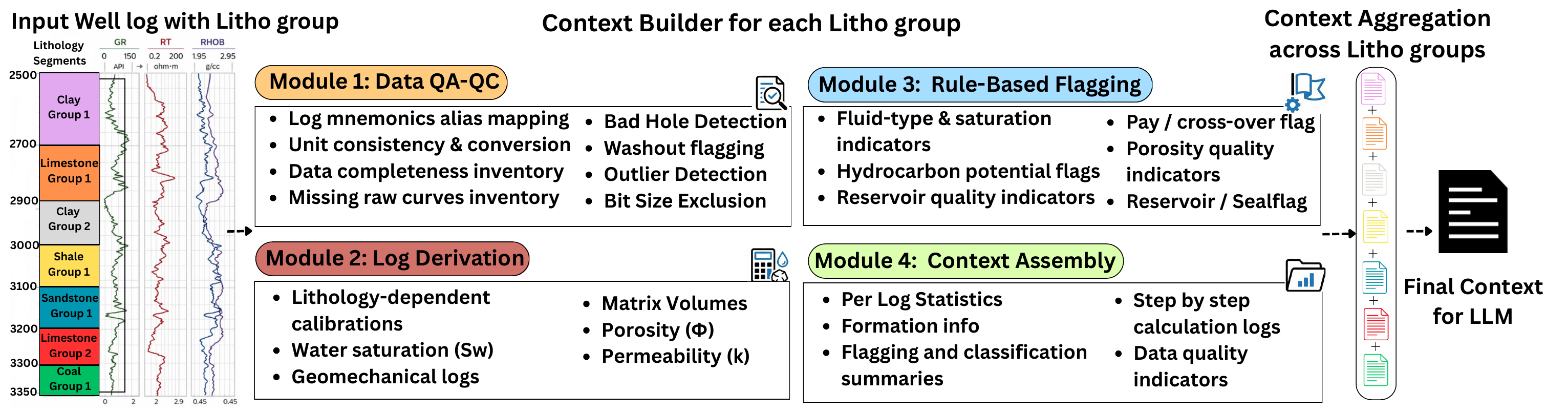}
    \caption{\textbf{Petrophys context pipeline.} Input data sources are merged and segmented by lithology group. Each segment passes through Data QA/QC, Petrophysical Log Derivation, Rule-Based Flagging, and Context Assembly to produce the structured context.}
    \label{fig:context_generation}
\end{figure}

Applying LLMs to well logs requires transforming high-dimensional, depth-indexed measurements into structured contexts that preserve petrophysical relationships within LLM context limits. To make this step reproducible, we developed \textbf{Petrophys}, an open-source petrophysics library (\href{https://welllogbench.com/petrophys/}{welllogbench.com/petrophys}). Figure~\ref{fig:context_generation} summarizes the framework; Appendix~\ref{app:context_json_example} shows an exported JSON schema.

Petrophys first applies \textbf{lithology-based segmentation}, because averaging properties across mixed lithologies yields misleading statistics. It aligns the log data to formation tops, maps lithology codes to standardized groups, and splits the formation into contiguous, lithologically homogeneous intervals with sequential identifiers, so that each segment is processed with its own lithology-specific parameters. Every segment then passes through four modules (Figure~\ref{fig:context_generation}):
\begin{itemize}[paper]
    \item \textbf{Data~QA/QC} detects bad holes, inventories missing data, and filters outliers.
    \item \textbf{Petrophysical Log Derivation} computes shale volume, porosity, water saturation, and permeability with lithology-dependent calibrations.
    \item \textbf{Rule-Based Flagging} adds expert-validated flags such as RESFLAG, SEALFLAG, and PAY\_FLAG.
    \item \textbf{Context Assembly} summarizes each log with statistics, metadata, and data-quality fields.
\end{itemize}

The segments are then assembled into one of three output modes. \textit{Single-Formation Mode} aggregates the lithology groups into one context per formation, while \textit{Cross-Formation} and \textit{Multi-Well Modes} aggregate further for comparative questions (Figure~\ref{fig:reasoning_levels}). A raw LAS file exceeds 2M tokens, whereas a structured single-formation context averages $\sim$60k tokens (Figure~\ref{fig:dfs_compression}); cross-formation and multi-well contexts grow with the number of units compared (Sec.~\ref{sec:long_context}).


\subsection{QA Generation and Expert Validation}
\label{sec:qa_pipeline}
\begin{figure}[t]
    \centering
    \includegraphics[width=0.95\textwidth,trim={2mm 0 0 4mm},clip]{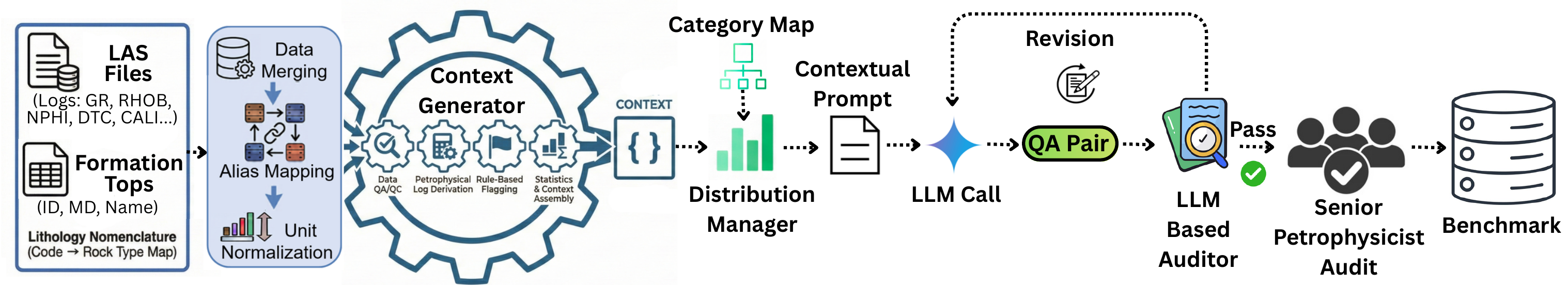}
    \caption{\textbf{QA generation and validation pipeline.} Raw LAS and formation data are converted into structured petrophysical contexts; model-generated QA pairs are then audited by GPT-5 and verified or corrected by senior petrophysicists before benchmark inclusion.}
    \label{fig:qa_pipeline}
\end{figure}

Items follow the four-stage pipeline in Figure~\ref{fig:qa_pipeline}, so ground-truth answers are expert-corrected and rubric-validated rather than raw model outputs.\footnote{Prompt templates for question generation, inference, DFS, the judges, and GRCO are in Appendix~\ref{app:prompt_templates}.}
\begin{enumerate}[paper]
    \item \textbf{Ingestion.} LAS curves are merged with formation tops and lithology labels, with mnemonic mapping ($\sim$200 vendor mnemonics $\to$ 25 canonical curves) and unit normalization (m, v/v, $\Omega$m, g/cm$^3$, $\mu$s/ft).
    \item \textbf{Context and QA generation.} Each well becomes a structured context (Sec.~\ref{sec:context_engineering}). A \emph{Category Map}, designed with the expert panel, defines templates (required curves, derived quantities, example questions, difficulty), and a \emph{Distribution Manager} balances categories (13.4\% Numerical \& QC to 18.4\% Permeability), reasoning levels, basins, and lithologies by weighted sampling.
    \item \textbf{Auditing.} A GPT-5 auditor validates each pair; a failing pair is regenerated with the auditor's revisions and checked again. It revises 71.8\% / 77.4\% / 76.0\% of single/cross/multi items.
    \item \textbf{Expert verification.} Six senior petrophysicists (15+ years of experience) verify technical accuracy and correct or reject errors. They correct 59.2\% / 61.0\% / 59.5\% of items, and 81.4\% / 86.4\% / 85.2\% are corrected by the auditor, an expert, or both (Appendices~\ref{app:annotation} and~\ref{app:audit_stats}).
\end{enumerate}

\suppressfloats[t]


\section{Evaluation Protocol}
\label{sec:eval_metrics}

\subsection{Judges and Inputs}
Each item includes a question-specific, expert-corrected \emph{ground-truth answer}. Because answers are long-form interpretations that admit many valid phrasings, we score them against this reference with a dual LLM-as-a-Judge protocol~\citep{zheng2023judging} that splits the evaluation by the evidence each dimension needs:
\begin{itemize}[paper]
    \item The \textbf{primary judge} compares the candidate answer with the ground truth across the main evaluation dimensions, without the long log context.
    \item The \textbf{numerical judge} scores \emph{Numerical Accuracy} from the question, ground truth, candidate answer, and log context. Many numerical claims can be checked only against the logs, so this judge reads them.
\end{itemize}
Judge models and prompts are given in Appendices~\ref{app:cross_judge} and~\ref{app:prompt_templates}. All scores are reported on a 0--100 scale.

\subsection{Rubrics and Aggregation}
The judges score each answer on 13 sub-metrics, each out of 10 with a short written justification: the numerical judge scores Numerical Accuracy and the primary judge the other twelve. Table~\ref{tab:rubrics} groups them into four rubrics, Response Adequacy (RA), Trustworthiness (Trust), Style, and Petrophysical Reasoning Quality (RQ), and the scores are combined in three steps:
\begin{enumerate}[paper]
    \item \textbf{Rubric score.} Each rubric is the unweighted mean of its sub-metrics, rescaled to 0--100.
    \item \textbf{Overall score.} RA counts twice as much as each other rubric, as task success outranks fluency:
    \begin{equation}
    \text{Overall} = 0.4\,\text{RA} + 0.2\,\text{Trust} + 0.2\,\text{Style} + 0.2\,\text{RQ}.
    \label{eq:overall}
    \end{equation}
    \item \textbf{System score.} A system's scores on a split are means over its answers (Sec.~\ref{sec:results}).
\end{enumerate}

\begin{table}[!ht]
\caption{\textbf{The four rubrics and their 13 sub-metrics.} $^\ast$Scored by the numerical judge, which also reads the log context; all other sub-metrics are scored by the primary judge from the question, the expert reference, and the answer. Names are shortened from the judge prompt (Appendix~\ref{app:prompt_templates}).}
\label{tab:rubrics}
\centering
\small
\setlength{\tabcolsep}{4pt}
\renewcommand{\arraystretch}{1.0}
\begin{tabularx}{\textwidth}{@{}>{\raggedright\arraybackslash}p{0.26\textwidth}>{\raggedright\arraybackslash}p{0.2\textwidth}X@{}}
\toprule
\textbf{Rubric (weight)} & \textbf{Sub-metric} & \textbf{What the judge checks} \\
\midrule
\textbf{Response Adequacy (RA)} & Accuracy & Facts and conclusions agree with the reference \\
40\%, against the reference & Petrophysical Claims & Reservoir-property claims agree with the reference \\
 & Conclusion & The final interpretation matches the reference \\
 & Coverage & Key intervals, values, and findings are included \\
\midrule
\textbf{Trustworthiness (Trust)} & Faithfulness & No facts that the reference does not support \\
20\% & Numerical Accuracy$^\ast$ & Depths, cutoffs, and derived values are correct \\
 & Data Limitations & Uncertainty and missing logs are acknowledged \\
 & Log Utilization & The logs the reference relies on are used \\
\midrule
\textbf{Style} & Clarity & Technical ideas are expressed clearly \\
20\% & Conciseness & No redundant elaboration \\
 & Repetition & No repeated ideas or phrasing \\
\midrule
\textbf{Petrophysical Reasoning} & Claims (ref.-free) & Petrophysical claims are scientifically sound \\
\textbf{Quality (RQ)} & Chain of Thought & Logical progression from data to interpretation \\
20\%, not tied to the reference & & \\
\bottomrule
\end{tabularx}
\end{table}

RA and RQ thus separate what an answer concludes from how well it argues: RA is judged against the expert reference, RQ on its own merits. Equal 25\% weights give near-identical public-split rankings ($r{=}0.998$, $\rho{=}0.990$; Appendix~\ref{app:weighting_sensitivity}). The primary judge also returns Precision, Hallucination, Completeness, and Internal Consistency; these enter no rubric and serve only the diagnostics in Appendix~\ref{app:fine_grained}.

\needspace{6\baselineskip}
\subsection{Judge Validation}
Two checks support the automated judge:
\begin{itemize}[paper]
    \item \textbf{Agreement with experts.} Senior petrophysicists blindly scored 50 Gemini 2.5 Pro vs.\ GPT-5 answer pairs. Expert and LLM-judge ratings show good absolute agreement, with an absolute-agreement intraclass correlation $\mathrm{ICC(A,1)}{=}0.721$ across shared rubric metrics ($0.697$ for Gemini 2.5 Pro; $0.683$ for GPT-5). Experts and the LLM judge also agree on the overall preference, Gemini 2.5 Pro $>$ GPT-5, with similar margins (Expert $\Delta{=}{+}11.6$, LLM $\Delta{=}{+}9.9$). Full ICC, Pearson, and per-metric analyses appear in Appendix~\ref{app:expert_llm}.
    \item \textbf{Robustness to the judge model.} Scoring the same 11 models with three alternative judges (Qwen3 235B A22B Inst., Gemma 4 31B IT, and Qwen3.5-27B) yields Pearson $r{\geq}0.91$ on RA, Trust, and RQ and model-rank $\rho{\geq}0.96$ (Appendix~\ref{app:cross_judge}).
\end{itemize}

\FloatBarrier


\section{Managing Long Contexts: DFS and Hierarchical Decomposition}
\label{sec:long_context}
Even after context engineering, single-formation contexts ($\sim$60k tokens on average, some exceeding 120k) and multi-formation contexts can exceed practical LLM budgets. We use two complementary query-conditioned strategies: \emph{Dynamic Feature Selection} for single-formation items and \emph{hierarchical decomposition} for cross-formation and multi-well items.

\Needspace*{2.9in}
\begin{wrapfigure}[16]{r}{0.43\textwidth}
    \vspace{-\intextsep}
    \centering
    \includegraphics[width=\linewidth]{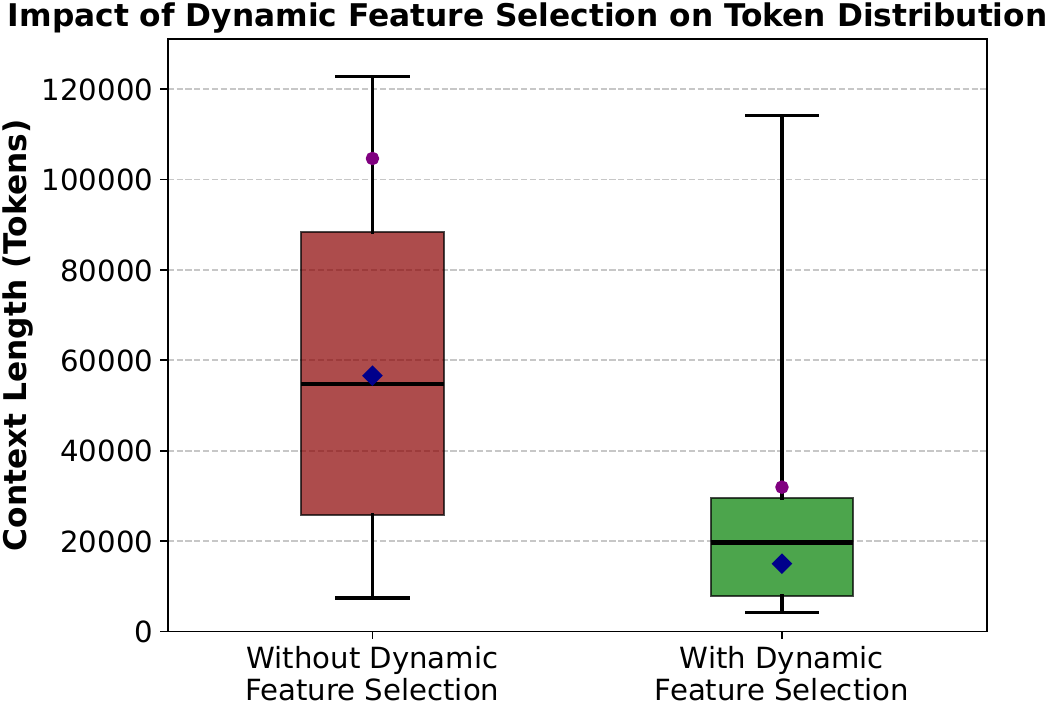}
    \caption{\textbf{DFS context compression} of single-formation contexts. Boxes: IQR and median; whiskers: minimum to maximum; diamonds: means; circles: 95th percentile.}
    \label{fig:dfs_compression}
\end{wrapfigure}

\subsection{Dynamic Feature Selection (DFS)}
\label{sec:dynamic_selection}

An intermediate LLM call receives only the structured context \emph{schema} (its key paths, without values) together with the target question and selects the task-relevant key paths. The corresponding values form a compact context, which is fed to the same model for answer generation:
\begin{equation}
\text{Context}_{\text{Schema}} + Q \xrightarrow{\text{LLM}} \text{Context}_{\text{compact}} \xrightarrow{\text{LLM}} A.
\label{eq:a_generation}
\end{equation}
This query-conditioned compression preserves task relationships while cutting single-formation input tokens by up to 70\% (Figure~\ref{fig:dfs_compression}). Because the selector reads only the schema, neither call processes the full context.

In Table~\ref{tab:overall_models}, only the WellLog-LLM variants use DFS; all other systems, the three backbones included, receive the full structured context. Appendix~\ref{app:dfs_deltas} applies DFS to nine of them.

\FloatBarrier

\subsection{Hierarchical Cross-Formation \& Multi-Well Decomposition}
\label{sec:multiwell_processing}
\begin{figure}[!b]
    \centering
    \includegraphics[width=0.92\textwidth]{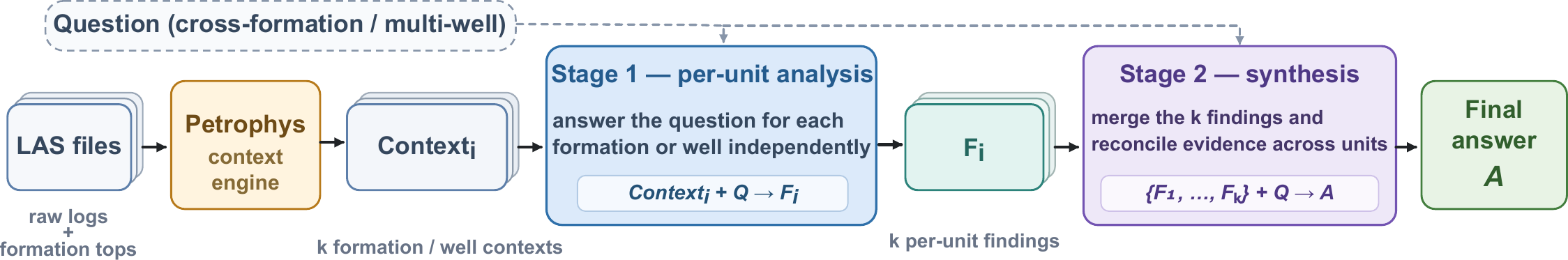}
    \caption{\textbf{Hierarchical inference} for cross-formation and multi-well questions.}
    \label{fig:hierarchical_inference}
\end{figure}
For cross-formation and multi-well items, we decompose the query over the $k$ formation or well contexts in two question-conditioned stages (Figure~\ref{fig:hierarchical_inference}). \textbf{Stage~1} answers $Q$ on each context independently, giving a local finding $F_i = \operatorname{LLM}(\text{Context}_i, Q)$; \textbf{Stage~2} reconciles the $k$ findings into a comparative answer $A = \operatorname{LLM}(\{F_i\}_{i=1}^{k}, Q)$. The Stage~1 calls are independent and Stage~2 reads only the compact findings, so cost grows approximately linearly in $k$ and every per-unit context stays within the model's native limit.


\FloatBarrier

\section{WellLog-LLM: Petrophysics Post-Training}
\label{sec:petro_tuned}
\begin{figure}[!t]
    \centering
    \includegraphics[width=0.95\textwidth]{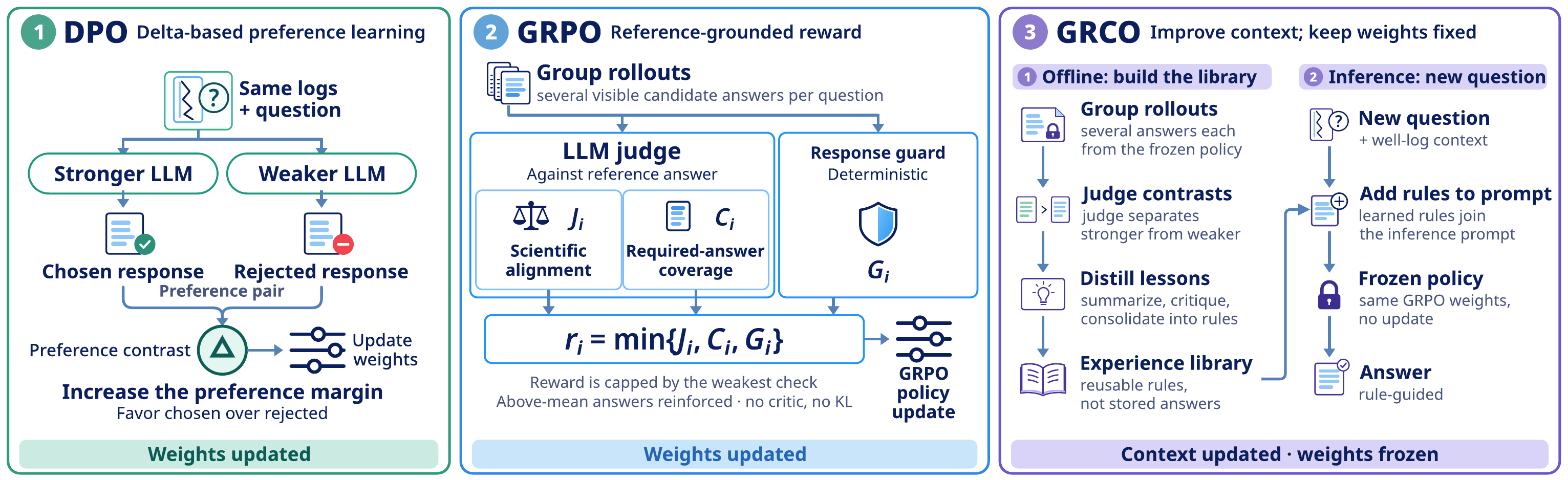}
    \caption{\textbf{WellLog-LLM post-training and inference pipeline.} DPO learns from preferred--rejected pairs; GRPO (Sec.~\ref{sec:drgrpo}) updates the policy with four (27B) or eight (7B, 3.7B) rollouts per prompt and the reward in Eq.~\ref{eq:grpo_reward}; GRCO freezes that checkpoint, distills rollout contrasts into an experience library, and adds the relevant rules to the prompt at inference.}
    \label{fig:post_training_overview}
\end{figure}
To test whether targeted post-training can close the gap between open-weight models and closed-source systems, and whether the recipe carries across model scale, we instantiate \textbf{WellLog-LLM} on three open backbones: Qwen3.5-27B~\citep{qwen2026qwen35}, giving \textbf{WellLog-LLM-27B}; K2-Horizon-7B~\citep{ifm2026k2horizon}, giving \textbf{WellLog-LLM-7B}; and K2-Horizon-3.7B~\citep{ifm2026k2horizon37}, giving \textbf{WellLog-LLM-3.7B}.

Figure~\ref{fig:post_training_overview} summarizes the lineage, which is the same for all three: DPO and GRPO successively update model weights, whereas GRCO keeps the GRPO checkpoint frozen and adds a learned library of experience rules to the prompt at inference time. All post-training data are built with the Petrophys pipeline from LAS files of wells outside WellLogBench, so no benchmark well, question, or reference answer is seen during training.

\subsection{DPO Initialization}
We initialize each backbone with DPO~\citep{rafailov2023dpo}, following the delta-learning hypothesis~\citep{geng2025delta_learning}: preference tuning improves a model through the quality \emph{difference} between the chosen and rejected answers, so neither answer needs to be expert-written. For an input $x$ with chosen answer $y_w$ and rejected answer $y_l$, we minimize
\begin{equation}
\mathcal{L}_{\mathrm{DPO}}(\theta)=\mathbb{E}_{(x,y_w,y_l)}\big[-\log\sigma\big(\beta\,[s_\theta(x,y_w)-s_\theta(x,y_l)]\big)-\tfrac{\lambda}{|y_w|}\log\pi_\theta(y_w\mid x)\big],
\label{eq:dpo}
\end{equation}
where $s_\theta(x,y)=\log\pi_\theta(y\mid x)-\log\pi_{\mathrm{ref}}(y\mid x)$ is the implicit reward relative to the untuned backbone $\pi_{\mathrm{ref}}$. The first term depends only on the difference between the two answers, the delta; the second anchors the likelihood of the chosen answer~\citep{pang2024iterative}.

\paragraph{Preference pairs.} We build $\sim$15k pairs (5k per reasoning level; Appendix~\ref{app:petro_dpo}) in which both answers respond to the same DFS-formatted input, the chosen one from Kimi-K2.6~\citep{kimi2025k26} and the rejected one from Qwen3-8B. Fixing the input ties the delta to how the evidence is interpreted rather than to what evidence is available, and pairing models that score 65.0 and 46.1 Overall on the public split (Table~\ref{tab:overall_models}) keeps it large. DPO thus raises the margin for answers that use the supplied logs, ground their conclusions, and avoid unsupported petrophysical claims.

\paragraph{Per-backbone recipes.} All three backbones are trained on the same $\sim$15k pairs with Eq.~\ref{eq:dpo} and differ only in $s_\theta$, $\beta$, and $\lambda$:
\begin{itemize}[paper]
    \item \textbf{Qwen3.5-27B} uses $s_\theta$ as defined, summed over tokens, with $\beta{=}0.1$, $\lambda{=}0.1$, and LoRA ($r{=}8$) on all linear layers.
    \item \textbf{K2-Horizon-7B and K2-Horizon-3.7B} use the per-token mean $s_\theta/|y|$, since summed log-ratios saturated within about 15 steps (chosen answers are about three times longer), with $\beta{=}5$, $\lambda{=}1.0$, and all weights fine-tuned (Appendix~\ref{app:petro_dpo}).
\end{itemize}

\paragraph{SFT ablation.} Supervised fine-tuning (SFT) on Kimi-K2.6 answers lowered Qwen3.5-27B's public-split Overall from 56.2 to 51.1 (Appendices~\ref{app:petro_sft},~\ref{app:ablations}), as SFT can erode reasoning-tuned models~\citep{chu2025sft,huan2025math}.

\subsection{GRPO Reward and Policy Update}
\label{sec:drgrpo}
\begin{figure}[!t]
    \centering
    \includegraphics[width=\textwidth]{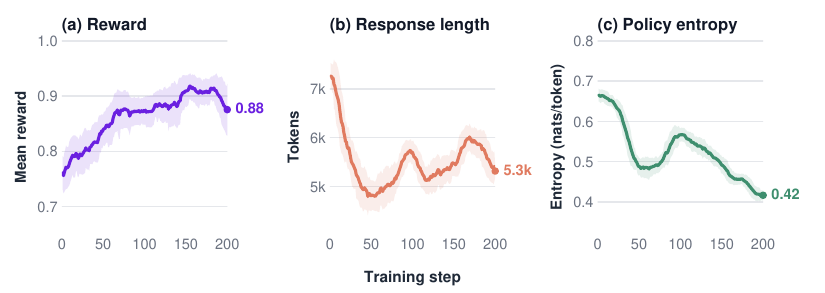}
    \caption{\textbf{GRPO training curves of WellLog-LLM-7B} (K2-Horizon-7B) up to the selected step 200: (a) mean reward, (b) mean response length, (c) policy entropy per token. Lines are 15-step centered means with $\pm1$ SD bands.}
    \label{fig:grpo_curves}
\end{figure}

DPO learns from fixed answers written by other models and so cannot reinforce the policy's own reasoning. We therefore continue each DPO checkpoint with GRPO~\citep{shao2024deepseekmath} in its Dr.~GRPO form~\citep{liu2025r1zero}, which rewards the interpretations the policy reaches through its own reasoning (Eq.~\ref{eq:grpo_reward}), so that reasoning leading to sound interpretations is reinforced and the model learns from its own errors. Its group-relative advantages need no value model, which keeps training feasible with long DFS prompts and 27B backbones. Training uses 2,815 questions with GPT-5.6 Luna (high) references and DFS-formatted Petrophys contexts built as in WellLogBench (Table~\ref{tab:grpo_config}; training curves in Figure~\ref{fig:grpo_curves}); the hidden reasoning is not scored, only the visible answer after \texttt{</think>}.

\paragraph{Reward.} Each answer receives three scores in $[0,1]$:
\begin{itemize}[paper]
    \item \emph{Scientific alignment} $J_i$: a rubric score against the reference final answer from a frozen Qwen3.5-27B judge, separate from the GPT-5 evaluator.
    \item \emph{Required-answer coverage} $C_i$: a graded score of the share $c_i$ of required reference segments covered, $C_i=1$ for $c_i\geq0.9$ and $C_i=\min(0.98,\,0.15+0.95\,c_i)$ otherwise.
    \item \emph{Response guard} $G_i$: 1 unless the answer is empty, malformed, truncated, repetitive, or leaks reasoning.
\end{itemize}
The reward and its group-relative advantage are
\begin{equation}
r_i=\min\{J_i,\,C_i,\,G_i\},\qquad A_i=r_i-\bar r .
\label{eq:grpo_reward}
\end{equation}
The minimum bounds the reward by the weakest criterion, so a deficiency in scientific content, coverage, or format cannot be offset by the others.

\paragraph{Policy update.} With answers $o_1,\dots,o_K$ sampled from $\pi_{\theta_{\mathrm{old}}}$ for question $q$, the policy maximizes the clipped objective~\citep{schulman2017ppo}
\begin{equation}
\mathcal{J}(\theta)=\mathbb{E}\Big[\tfrac{1}{K}\textstyle\sum_{i=1}^{K}\tfrac{1}{L}\sum_{t=1}^{|o_i|}\min\big(\rho_{i,t}A_i,\ \mathrm{clip}(\rho_{i,t},1-\epsilon,1+\epsilon)\,A_i\big)\Big],
\label{eq:grpo_objective}
\end{equation}
where $\rho_{i,t}=\pi_\theta(o_{i,t}\mid q,o_{i,<t})/\pi_{\theta_{\mathrm{old}}}(o_{i,t}\mid q,o_{i,<t})$ is the importance ratio, $\epsilon{=}0.2$, and $A_i$ (Eq.~\ref{eq:grpo_reward}) applies to every token of $o_i$. Following Dr.~GRPO, $A_i$ is not normalized by the group standard deviation and each answer's token sum is divided by a constant $L$, the maximum response length, instead of $|o_i|$, which removes the question-difficulty and length biases of the original estimator; no value model or KL penalty is used. Updates are computed in FP32 and rollouts in BF16, since BF16 updates let the rollout and training policies diverge, a training--inference mismatch that makes the update off-policy~\citep{yao2025offpolicy,liu2025speedkills,qi2025fp16}.

\subsection{GRCO: Inference-Time Experience Refinement}
\label{sec:grco}
Much of what separates a strong log interpretation from a weak one comes down to general petrophysical rules: which log responses justify calling a zone hydrocarbon-bearing, how to weigh logs that disagree, and when a missing log is only missing evidence rather than a negative finding. A petrophysicist can state each rule in one sentence, and each holds from well to well. GRPO learns such rules only indirectly: its reward scores whole answers, never which rule made one answer better. Group Relative Context Optimization (GRCO) learns them directly: adapting training-free GRPO~\citep{tfgrpo2025}, it freezes the GRPO weights and learns a natural-language rule library.

\paragraph{Learning the library.} The learning loop mirrors GRPO and runs on 900 training QA pairs drafted with GPT-5.6 Luna (high):
\begin{enumerate}[paper]
    \item \textbf{Rollouts.} The policy answers each question several times, and a judge scores every answer against its reference.
    \item \textbf{Contrast.} We keep only groups with both strong and weak answers; their contrast plays the role of the advantage.
    \item \textbf{Library update.} A meta model explains why the strong answers scored higher and turns this explanation into library edits, the analogue of the parameter update.
\end{enumerate}
Each backbone learns its own library from its own rollouts.

\paragraph{Using the library.} At inference, the library enters the prompt where the final interpretation is formed: the answer prompt for single-formation questions, and the Stage-2 synthesis prompt for multi-well questions and, on the two K2-Horizon backbones, also for cross-formation questions. Although learned on wells outside the benchmark, the rules raise public-split Overall by 0.9 (27B), 0.7 (7B), and 0.7 points (3.7B) over the GRPO checkpoints, mostly on single-formation questions (Sec.~\ref{sec:stage_attribution}), consistent with transfer to new wells. As plain text, every rule can also be checked by a domain expert (examples in Table~\ref{tab:grco_experience_examples}, Appendix~\ref{app:petro_grco}).

\FloatBarrier

\section{Results}
\label{sec:results}
We answer three questions in turn: how the systems rank (Section~\ref{sec:text_only_eval}), where they are strong and weak (Section~\ref{sec:performance_slices}), and what post-training changes in the WellLog-LLM variants (Section~\ref{sec:stage_attribution}).

\subsection{Overall Public Leaderboard}
\label{sec:text_only_eval}
We evaluate on the \textbf{60\% public split} (646 questions); the 429-question private split is held out for the leaderboard (Appendix~\ref{app:private_test}). Table~\ref{tab:overall_models} reports all structured-context systems. Scores are means over the public questions (configurations in Appendix~\ref{app:model_roster}); Appendix~\ref{app:full_benchmark} reports all 1,075 questions.

\begin{table}[!htp]
\caption{\textbf{WellLogBench public leaderboard} (0--100; rubrics in Sec.~\ref{sec:eval_metrics}). \textbf{Params}: reported total parameters ("---" if undisclosed). The WellLog-LLM variants use DFS, which cuts the input tokens by up to 70\%; all other models, the three backbones included, use the full structured context. The WellLog-LLM variants list their backbone in parentheses. \textit{Best per column in \textbf{bold}, second best \underline{underlined}.}}
\label{tab:overall_models}
\centering
\begingroup
\small
\setlength{\tabcolsep}{3.5pt}
\renewcommand{\arraystretch}{1.04}
\begin{tabularx}{\textwidth}{Lccrrrrr}
    \toprule
    \textbf{Model} & \textbf{Params} & \textbf{Ctx.} & \textbf{RA} & \textbf{Trust} & \textbf{Style} & \textbf{RQ} & \textbf{Overall}\\
    \midrule
    \rowcolor{closedband}\multicolumn{8}{l}{\textit{\textbf{Closed-source}}} \\
    GPT-5.6 Luna (high)~\citep{openai2026gpt56luna} & --- & Full & \textbf{70.0} & \textbf{71.4} & 64.7 & \textbf{82.7} & \textbf{71.8} \\
    Gemini 2.5 Pro~\citep{gemini2025pro} & --- & Full & 56.5 & 67.1 & \textbf{74.1} & 74.9 & 65.8 \\
    GPT-5~\citep{openai2025gpt5} & --- & Full & 59.1 & 65.1 & 60.5 & \underline{78.3} & 64.4 \\
    Gemini 3.8 Flash (high)~\citep{google2026gemini38flash} & --- & Full & 58.1 & 63.3 & 59.3 & 75.6 & 62.9 \\
    \midrule
    \rowcolor{openband}\multicolumn{8}{l}{\textit{\textbf{Open-weight}}} \\
    DeepSeek V4.1 Flash~\citep{deepseek2026v41flash} & 763B & Full & 64.4 & 66.6 & 63.7 & 77.8 & \underline{67.4} \\
    Qwen3.8-27B~\citep{qwen2026qwen38} & 27B & Full & 62.6 & 65.7 & 60.4 & 77.4 & 65.7 \\
    Kimi-K2.6~\citep{kimi2025k26} & 1T & Full & 59.6 & 65.1 & 65.4 & 75.1 & 65.0 \\
    Gemma 4 31B IT~\citep{google2025gemma4} & 31B & Full & 51.7 & 61.9 & \underline{66.5} & 69.1 & 60.2 \\
    Qwen3.5-27B~\citep{qwen2026qwen35} & 27B & Full & 50.7 & 60.5 & 61.0 & 67.5 & 58.1 \\
    K2-Horizon-7B~\citep{ifm2026k2horizon} & 7B & Full & 53.2 & 60.3 & 55.8 & 66.8 & 57.9 \\
    K2-Horizon-3.7B~\citep{ifm2026k2horizon37} & 3.7B & Full & 49.7 & 58.9 & 52.5 & 61.3 & 54.4 \\
    Qwen3 235B A22B Inst.~\citep{alibaba2025qwen3} & 235B & Full & 43.0 & 55.6 & 57.7 & 63.0 & 52.4 \\
    GPT-OSS-120B~\citep{community2025gptoss} & 117B & Full & 43.5 & 55.6 & 57.4 & 61.2 & 52.2 \\
    Qwen3 Next 80B A3B~\citep{alibaba2025qwen3next} & 80B & Full & 40.0 & 53.1 & 58.5 & 58.1 & 49.9 \\
    LLaMA-4 Scout~\citep{meta2025scout} & 109B & Full & 35.5 & 49.1 & 63.9 & 51.3 & 47.1 \\
    Qwen3-8B~\citep{alibaba2025qwen3} & 8B & Full & 37.6 & 50.4 & 53.8 & 51.0 & 46.1 \\
    LLaMA-3.3 70B Inst.~\citep{meta2024llama33} & 70B & Full & 28.1 & 45.4 & 60.1 & 46.5 & 41.6 \\
    Qwen2.5-7B Instruct~\citep{qwen2024qwen25} & 7B & Full & 27.2 & 41.3 & 48.6 & 40.0 & 36.8 \\
    LLaMA-3.1 8B Instruct~\citep{meta2024llama31} & 8B & Full & 20.8 & 35.8 & 43.7 & 34.7 & 31.2 \\
    \midrule
    \rowcolor{mylightgray}WellLog-LLM-27B (Qwen3.5-27B) & 27B & DFS & 64.6 & \underline{67.7} & 62.2 & 75.7 & 67.0 \\
    \rowcolor{mylightgray}WellLog-LLM-7B (K2-Horizon-7B) & 7B & DFS & \underline{65.3} & 67.4 & 59.5 & 75.3 & 66.6 \\
    \rowcolor{mylightgray}WellLog-LLM-3.7B (K2-Horizon-3.7B) & 3.7B & DFS & 64.6 & 65.7 & 55.8 & 72.5 & 64.6 \\
    \bottomrule
\end{tabularx}
\endgroup
\end{table}

\paragraph{Leaderboard.} GPT-5.6 Luna (high) leads at 71.8 Overall, and the WellLog-LLM variants follow the strongest open-weight model closely. \textbf{WellLog-LLM-27B (67.0) is on par with the 763B DeepSeek V4.1 Flash (67.4)} under a paired bootstrap (Table~\ref{tab:paired_significance}, Appendix~\ref{app:private_test}) with 28$\times$ fewer parameters, and WellLog-LLM-7B reaches 66.6 with 109$\times$ fewer. Both are significantly ahead of Qwen3.8-27B (65.7) and the 1T-parameter Kimi-K2.6 (65.0); WellLog-LLM-27B is also significantly ahead of the closed-source Gemini 2.5 Pro (65.8), with which WellLog-LLM-7B is on par. Even the smallest variant, WellLog-LLM-3.7B (64.6), is on par with Kimi-K2.6.

\begin{figure}[!htp]
    \centering
    \includegraphics[width=\textwidth]{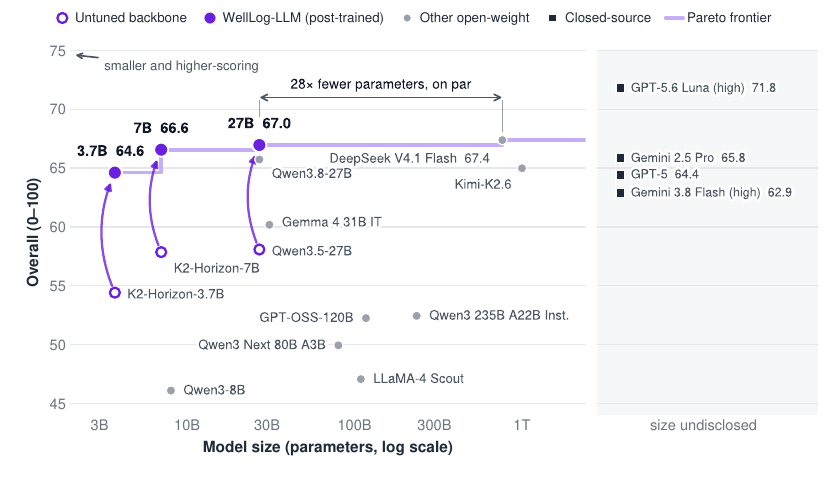}
    \caption{\textbf{Overall score against model size} (public split). Arrows lead from each untuned backbone (Qwen3.5-27B and the K2-Horizon backbones) to its WellLog-LLM variant, labeled by size; the line is the Pareto frontier, the highest score reached at each model size or below. Closed-source systems, whose sizes are undisclosed, are in the right column. Not shown: LLaMA-3.3 70B Inst., Qwen2.5-7B Instruct, and LLaMA-3.1 8B Instruct (Overall below 42).}
    \label{fig:pareto}
\end{figure}

\paragraph{Score against model size.} Figure~\ref{fig:pareto} plots Overall against model size. Its frontier marks, at each model size, the highest score reached by an open-weight system of that size or smaller. The three WellLog-LLM variants form this frontier from 3.7B to 27B parameters, and only the 763B DeepSeek V4.1 Flash extends it, by a margin that is not significant; every other open-weight system, the 1T-parameter Kimi-K2.6 included, lies below. WellLog-LLM-3.7B alone outscores four systems with 80B to 235B parameters, and WellLog-LLM-27B and WellLog-LLM-7B outscore three of the four closed-source systems. The arrows show where these gains come from: post-training lifts Qwen3.5-27B from 58.1 to 67.0, K2-Horizon-7B from 57.9 to 66.6, and K2-Horizon-3.7B from 54.4 to 64.6, each from its full-context backbone to its DFS variant, without adding parameters. Section~\ref{sec:stage_attribution} traces these gains stage by stage.

\paragraph{Response Adequacy.} The advantage lies mainly in Response Adequacy, the 40\% of Overall that measures agreement with the expert reference: the accuracy of the answer, its petrophysical claims, its conclusion, and its coverage of the reference (Sec.~\ref{sec:eval_metrics}). Here the three variants (64.6--65.3) trail only GPT-5.6 Luna (high) (70.0) and exceed Kimi-K2.6 and Gemini 2.5 Pro by 5.0--8.7 points, and WellLog-LLM-27B and WellLog-LLM-7B are second and third in Trust (67.7 and 67.4). Style remains their weakest rubric, so the variants gain through what their answers say more than through how they are written. Appendix~\ref{app:qualitative_examples} compares scored answers of the three variants, their Qwen3.5-27B backbone, and GPT-5.6 Luna (high) on the same questions.

\paragraph{Robustness.} The ranking holds on held-out questions and does not depend on the context format. On the private split, WellLog-LLM-27B (66.9) is again on par with DeepSeek V4.1 Flash (67.6), is on par with Gemini 2.5 Pro (66.1), and is significantly ahead of Kimi-K2.6 (65.7), while WellLog-LLM-7B (66.6) trails DeepSeek V4.1 Flash and is on par with the other two (Appendix~\ref{app:private_test}). Applying DFS to nine of the other models lowers their public-split Overall by about 1.0 point on average, so we report the external models with full context (Appendix~\ref{app:dfs_deltas}). The structured context itself is essential: in a separately scored study with six vision-language model (VLM) families, models reading only rendered log plots fall to 17--23 in Response Adequacy and Trust, and adding the Petrophys context restores grounding (modalities in Appendix~\ref{app:modality_reference}; results in Appendix~\ref{app:vlm_analysis}, Table~\ref{tab:vlm_modality}, Figure~\ref{fig:vlm_rubric_degradation}).

\subsection{Performance Across Basins, Categories, and Reasoning Levels}
\label{sec:performance_slices}
The ranking holds slice by slice, and the slices show where the benchmark is hard. Figure~\ref{fig:slices_heatmap} breaks the public-split Overall down by category, basin, and reasoning level for 13 systems, including the WellLog-LLM variants and their backbones; its last row averages 21 systems, adding the eight weaker systems that Table~\ref{tab:all_model_slices} (Appendix~\ref{app:all_model_slices}) also lists. Every slice separates the systems widely (36--44 points between the strongest and the weakest) and orders them almost exactly as Overall does (Spearman correlation of at least 0.95), and none is close to saturation: GPT-5.6 Luna (high) leads every slice, yet scores only 66.1 to 74.5. Three patterns hold across the 21 systems:
\begin{figure}[!t]
    \centering
    \includegraphics[width=\textwidth]{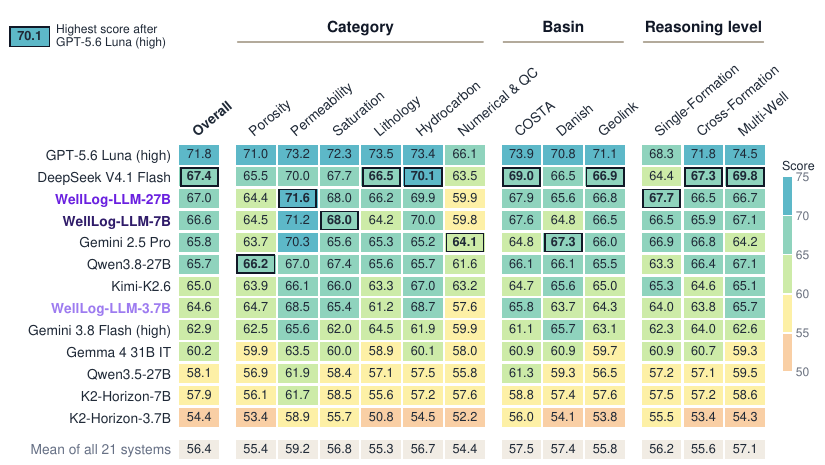}
    \caption{\textbf{Public-split Overall by category, basin, and reasoning level} for 13 systems of Table~\ref{tab:overall_models}, including the WellLog-LLM variants and their backbones, sorted by Overall; the last row averages these and the eight weaker systems of Table~\ref{tab:all_model_slices}. Cell colors group scores into 5-point bands (key at right). A dark outline marks the highest score in each column after GPT-5.6 Luna (high), which leads every column.}
    \label{fig:slices_heatmap}
\end{figure}
\begin{itemize}[paper]
    \item \textbf{Categories.} Permeability is the highest-scoring category for 14 systems and Numerical \& QC the lowest for 10 (cross-system means 59.2 and 54.4).
    \item \textbf{Basins.} Geolink is the lowest-scoring basin for 12 systems, mainly because it is the only basin where many formations mix three or more lithologies. On these, every system uses the logs as fully as elsewhere but reaches the expert's conclusions less often, so the difficulty lies in zoning and integrating the interval (lithologies by basin in Appendix~\ref{app:appendix_geology}).
    \item \textbf{Reasoning levels.} Multi-Well questions score higher than Single-Formation questions for 14 systems.
\end{itemize}
The WellLog-LLM variants share this profile and sit near its top. Apart from GPT-5.6 Luna (high), a variant has the highest score on three of the twelve slices: WellLog-LLM-27B on Permeability (71.6) and Single-Formation questions (67.7), and WellLog-LLM-7B on Saturation (68.0, just ahead of WellLog-LLM-27B). Both variants also outscore two strong comparison systems on several slices:
\begin{itemize}[paper]
    \item \textbf{Above the closed-source Gemini 2.5 Pro}: the Porosity, Permeability, Saturation, and Hydrocarbon categories; COSTA and Geolink wells; and Multi-Well questions.
    \item \textbf{Above DeepSeek V4.1 Flash}: the Permeability and Saturation categories, and Single-Formation questions.
\end{itemize}

\subsection{Post-Training Analysis}
\label{sec:stage_attribution}
\begin{figure}[!t]
    \centering
    \includegraphics[width=\textwidth]{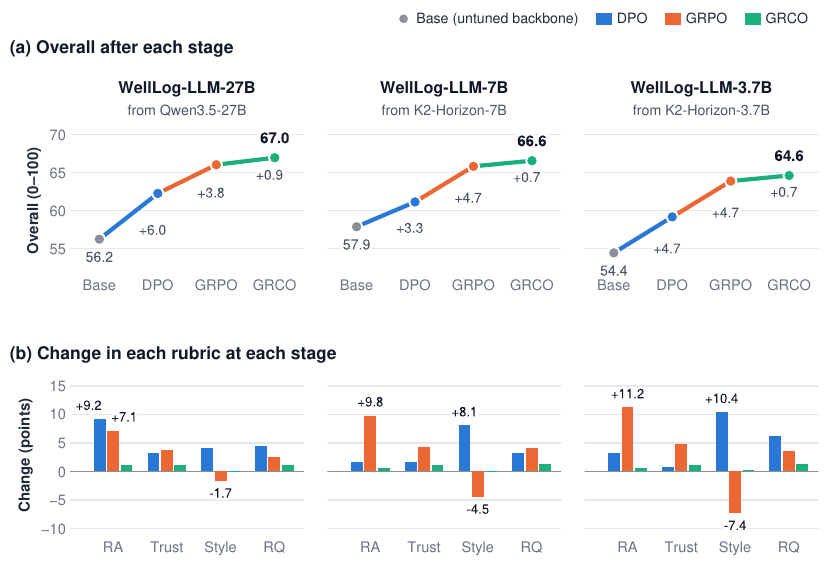}
    \caption{\textbf{Post-training analysis} (public split), one column per backbone; post-trained stages use DFS. (a) Overall after each stage, with the gain of each stage. (b) Change in each rubric score at each stage.}
    \label{fig:post_training}
\end{figure}
Post-training explains where the variants stand. Every post-trained stage uses DFS; the lineages start from the Qwen3.5-27B backbone with DFS and from the two K2-Horizon backbones with full context, so for the K2-Horizon lineages the first step also changes the context. Overall rises from 56.2 to 67.0 for Qwen3.5-27B, from 57.9 to 66.6 for K2-Horizon-7B, and from 54.4 to 64.6 for K2-Horizon-3.7B (Figure~\ref{fig:post_training}a; rubric scores for every stage in Table~\ref{tab:stage_progression}, Appendix~\ref{app:ablations}). Each stage carried forward improves all three backbones, significantly when adjacent stages are compared on the same public questions (Table~\ref{tab:stage_transitions}); Table~\ref{tab:stage_trace} traces one question through every stage. DPO and GRPO, which update the weights, supply most of the gain; GRCO adds a further 0.9, 0.7, and 0.7 points at inference time.
\begin{figure}[!t]
    \centering
    \includegraphics[width=\textwidth]{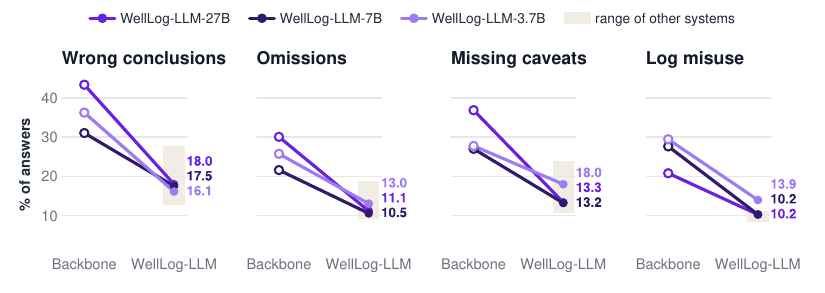}
    \caption{\textbf{Judge-coded failure rates before and after post-training} (public split). Hollow: untuned backbone (Qwen3.5-27B with DFS, K2-Horizon with full context); filled: WellLog-LLM variant. Shaded bands span GPT-5.6 Luna (high), DeepSeek V4.1 Flash, Kimi-K2.6, and Gemini 2.5 Pro.}
    \label{fig:failure_slopes}
\end{figure}

\paragraph{How the gains arise.} The two weight-updating stages play different roles in the two backbone families (Figure~\ref{fig:post_training}b):
\begin{itemize}[paper]
    \item \textbf{Qwen3.5-27B: DPO improves content first.} DPO gives the largest gain (+6.0) and raises every rubric, Response Adequacy most (RA $+9.2$, led by Coverage), while answers become about a quarter shorter (Appendix~\ref{app:ablations}). GRPO adds 3.8 points by matching the expert reference more closely (RA $+7.1$, Trust $+3.8$), at a small cost in Style ($-1.7$).
    \item \textbf{K2-Horizon: DPO improves form, GRPO then content.} On both K2-Horizon backbones, DPO mainly makes answers more concise (Style $+8.1$ and $+10.4$) while RA changes little ($+1.7$ and $+3.1$). GRPO then lifts RA by 9.8 and 11.2 points, through reference-grounded claims, accuracy, coverage, and conclusions (Tables~\ref{tab:stage_submetrics_k2h} and~\ref{tab:stage_submetrics_k2h37}), at a cost in Style ($-4.5$ and $-7.4$) as answers lengthen again. This is why WellLog-LLM-7B has the highest RA of the three variants but a lower Style than WellLog-LLM-27B.
\end{itemize}
The stages also help different questions. GRPO helps Cross-Formation and Multi-Well questions most ($+3.5$ to $+6.7$ across backbones; Appendix~\ref{app:ablations}), whereas GRCO, which changes no weights, gains mainly on Single-Formation questions ($+2.3$ to $+2.9$), where the whole rule library enters the prompt (Appendix~\ref{app:petro_grco}).

\paragraph{Fewer interpretation failures.} These gains appear as fewer interpretation errors. An answer counts as a failure on a dimension when its judge sub-score there is below 5 of 10, and Figure~\ref{fig:failure_slopes} compares each untuned backbone with its variant on four such failures. Post-training roughly halves each of them: wrong conclusions fall from 31.1--43.4\% to 16.1--18.0\%, omissions of reference elements from 21.6--30.1\% to 10.5--13.0\%, missing data-limitation caveats from 27.0--36.9\% to 13.2--18.0\%, and misuse of the logs the reference relies on from 20.8--29.5\% to 10.2--13.9\%. WellLog-LLM-27B and WellLog-LLM-7B thereby reach the range of GPT-5.6 Luna (high), DeepSeek V4.1 Flash, Kimi-K2.6, and Gemini 2.5 Pro on all four failures (shaded bands), and only GPT-5.6 Luna (high) (12.7\%) and DeepSeek V4.1 Flash (15.9\%) make fewer wrong conclusions than all three variants. Numerical errors stay near zero (0.3--0.6\%, vs.\ 0.6\% for the full-context Qwen3.5-27B), so the compact DFS context does not cost quantitative accuracy (Appendix~\ref{app:failure_modes}; judged examples in Appendices~\ref{app:qualitative_outputs} and~\ref{app:qualitative_contrasts}).

\raggedbottom 
\paragraph{Performance on unseen basins.} Finally, we ask whether the gains depend on the basins seen in training. No COSTA or Danish well appears in any post-training stage, and no benchmark well, Geolink wells included, is used for training (Appendix~\ref{app:petro_tuned_details}). All three variants nevertheless gain about as much on these two basins as on Geolink (Figure~\ref{fig:unseen_basins}; stage-by-stage basin scores in Appendix~\ref{app:ablations}): $+8.9$ to $+12.2$ points on COSTA and $+7.4$ to $+9.7$ on Danish, against $+8.9$ to $+10.5$ on Geolink. What post-training teaches thus appears to carry over to basins it never saw, although two basins are too few to establish generalization to new basins.

\par\vspace{\intextsep}\noindent\begin{minipage}{\textwidth}
    \centering
    \includegraphics[width=\textwidth]{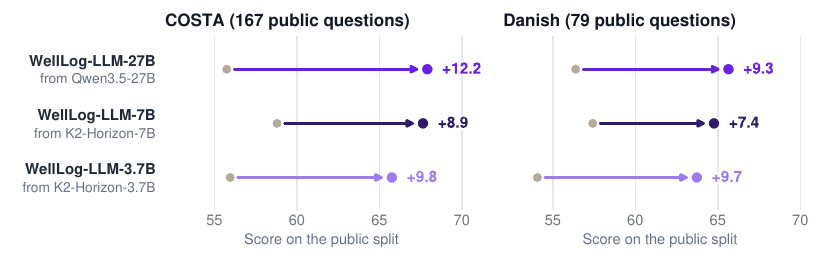}
    \captionof{figure}{\textbf{Gains on the two unseen basins} (public split). Grey: untuned backbone (Qwen3.5-27B with DFS, K2-Horizon with full context); colored: its WellLog-LLM variant, labeled with the gain in score.}
    \label{fig:unseen_basins}
\end{minipage}\par\vspace{\intextsep}

\paragraph{Qualitative examples.} Figure~\ref{fig:qualitative_example} contrasts the Qwen3.5-27B backbone and WellLog-LLM-27B on three public questions, one per reasoning level and basin. The backbone invents a fluid contact, dismisses matching invasion profiles as non-comparable, and ranks a secondary well among the two best. WellLog-LLM-27B reaches the reference's conclusion in each case. Appendix~\ref{app:qualitative_examples} documents the first two in full, with logs, references, and the answers of five systems.

\par\vspace{\intextsep}\noindent\begin{minipage}{\textwidth}
\qualcard{\itemtag{Single-Formation}\hspace{2pt}\itemtag{Hydrocarbon}\hspace{2pt}\itemtag{Geolink, well 35/11-6}}
{How do deep resistivity and bulk volume water trends help identify the depth of fluid contacts in the STATFJORD FM.\ TOP formation?}
{``[\ldots] deep resistivity and BVW trends do not define a sharp fluid-contact indicator.''}
{``Fluid contacts are identified by sharp transitions in RDEP and BVW, with the upper sand acting as the main reservoir [\ldots]''}{Invents a fluid contact}
{``No oil-water or gas-water contact can be identified because the necessary vertical gradients in SW, BVW, and RDEP are absent within the 54.4 m characterized interval.''}{No contact, as in the reference}
\par\vspace{10pt}
\qualcard{\itemtag{Cross-Formation}\hspace{2pt}\itemtag{Permeability}\hspace{2pt}\itemtag{Danish, well skjold-flank-1}}
{How do the mud filtrate invasion profiles, interpreted from resistivity log separations, compare between the TUXEN and HIDRA formations for assessing qualitative permeability?}
{``[\ldots] both the TUXEN and HIDRA formations exhibit resistive invasion profiles [\ldots]''}
{``The observed `Resistive Invasion' in both is a non-comparable metric due to the universal presence of severe borehole washout [\ldots]''}{Calls the two profiles non-comparable}
{``TUXEN exhibits [\ldots] significantly elevated log-derived permeability (median 37.45 mD versus 2.76 mD in HIDRA) [\ldots]''}{TUXEN the more permeable}
\par\vspace{10pt}
\qualcard{\itemtag{Multi-Well}\hspace{2pt}\itemtag{Hydrocarbon}\hspace{2pt}\itemtag{COSTA, four wells}}
{Evaluate the differences in integrated hydrocarbon indication, hydrocarbon type discrimination, mobility assessment from invasion profiles, and commercial pay potential across wells HW-10, HW-25, HW-29, HW-6 in the KHARAIB-2 formation.}
{``HW-29 and HW-25 are the primary targets [\ldots] HW-6 represents a viable secondary target [\ldots]''}
{``Commercial Ranking: HW-29 and HW-6 represent the most prolific zones with the thickest net pay and highest reservoir quality.''}{Ranks HW-6 above HW-25}
{``[\ldots] HW-25 and HW-29 represent the high-potential end-members, featuring the lowest SW [\ldots], extensive net pay, and high core-corrected permeability.''}{Ranks HW-29 and HW-25 first}
    \captionof{figure}{\textbf{Three questions, two answers each} (public split): the untuned Qwen3.5-27B backbone and WellLog-LLM-27B, with the expert reference. A cross marks a conclusion that the judge scores below 5 of 10, a check one that it scores 5 or higher.}
    \label{fig:qualitative_example}
\end{minipage}\par\vspace{\intextsep}

\FloatBarrier

\section{Conclusion}
We present WellLogBench, a benchmark for LLM-based well-log reasoning with 1,075 expert-reviewed QA pairs, together with the Petrophys context pipeline, a structured evaluator, and WellLog-LLM.

GPT-5.6 Luna (high) leads the public leaderboard at 71.8 Overall. Built on three open backbones through DPO $\rightarrow$ GRPO $\rightarrow$ GRCO, WellLog-LLM-27B reaches 67.0, on par with the 763B DeepSeek V4.1 Flash (67.4), and WellLog-LLM-7B reaches 66.6; both are ahead of the 1T-parameter Kimi-K2.6 (65.0), and WellLog-LLM-27B also of the closed-source Gemini 2.5 Pro (65.8). All three variants trail only GPT-5.6 Luna (high) in public-split Response Adequacy.

On the public split, each stage improves every backbone, and together the stages cut wrong conclusions and omissions by 44--63\% relative to the base model while keeping numerical errors near zero. Targeted post-training on structured petrophysical context is therefore an effective route to grounded well-log interpretation, even at 3.7B parameters.

\flushbottom 
\subsection*{Ethics Statement}

\paragraph{Data and privacy.} We use only publicly released data (Geolink, COSTA, Danish), credited with their licenses in the Acknowledgments; no proprietary or personally identifiable information is included.

\paragraph{Safety.} Subsurface interpretation carries operational and environmental risk, so benchmarked systems should remain expert-assistance tools with human oversight, not autonomous decision-makers.

\paragraph{Fair labor.} Domain experts involved in template design, review, and validation were fairly compensated.

\subsection*{Acknowledgments}
WellLogBench is built on public data, and we thank the organizations and authors who released it.
\begin{itemize}[paper]
    \item \textbf{Geolink.} We thank GEOLINK (\url{https://www.geolink-s2.com/}) for providing the North Sea well logs and lithology interpretations, released through the MalenoV repository~\citep{rutherford2017malenov}; we obtained them through the well-log imputation benchmark of \citet{gama2025imputation,gama2024_geolink_dataset}. The formation tops of these wells are the stratigraphic picks of the Norwegian Offshore Directorate, formerly the Norwegian Petroleum Directorate (\url{https://factpages.sodir.no/}). Contains data under the Norwegian licence for Open Government data (NLOD) 2.0 (\url{https://data.norge.no/nlod/en/2.0}) distributed by GEOLINK and the Norwegian Offshore Directorate.
    \item \textbf{COSTA.} We thank Jorge Costa Gomes, Sebastian Geiger, and Daniel Arnold (Heriot-Watt University) for the COSTA model~\citep{costagomes2022design,costa_model_dataset}, used under the Creative Commons Attribution 4.0 International license (CC BY 4.0).
    \item \textbf{Danish data.} We thank the Geological Survey of Denmark and Greenland (GEUS) for the released well data of the Subsurface Data Denmark portal~\citep{geus_subsurface_data_denmark} and for the standardized formation tops of Danish exploration wells, version 1.4, used under CC BY 4.0~\citep{geus_formation_tops}.
\end{itemize}
We converted and resampled these logs, derived petrophysical curves from them with Petrophys, and built the questions and reference answers on top of them.

\FloatBarrier
\bibliography{main}
\bibliographystyle{iclr2027_conference}

\clearpage
\appendix
\let\paragraph\iclrparagraph
\raggedbottom
\setlength{\intextsep}{11pt plus 2pt minus 2pt}
\setlength{\floatsep}{13pt plus 2pt minus 2pt}
\setlength{\textfloatsep}{15pt plus 2pt minus 3pt}
\setlength{\belowcaptionskip}{5pt}
\makeatletter\setlength{\@fptop}{0pt}\setlength{\@fpsep}{14pt}\setlength{\@fpbot}{0pt plus 1fil}\makeatother

\section*{Appendix Roadmap}
\noindent The supplement proceeds from benchmark provenance and evaluator validation to evaluation configurations and training details, supplementary results, auxiliary modalities, and reproducibility material.
\begin{itemize}[leftmargin=*,itemsep=0.25em,topsep=0.25em]
  \item \textbf{Limitations} (Appendix~\ref{app:limitations}): data coverage and future extensions.
  \item \textbf{Benchmark construction} (Appendices~\ref{app:appendix_geology}--\ref{app:audit_stats}): basin geology, expert annotation workflow, and QA audit statistics.
  \item \textbf{Evaluation methodology} (Appendices~\ref{app:expert_llm}--\ref{app:weighting_sensitivity}): expert--judge alignment, cross-judge robustness, and scoring-weight sensitivity.
  \item \textbf{Configurations and training} (Appendices~\ref{app:model_roster}--\ref{app:petro_tuned_details}): evaluation configurations, DFS sensitivity, the complete DPO--GRPO--GRCO recipe, and the SFT ablation.
  \item \textbf{Supplementary results} (Appendices~\ref{app:fine_grained}--\ref{app:full_benchmark}): stage and slice patterns, qualitative diagnostics, private-split stability, and full-benchmark scores.
  \item \textbf{Auxiliary modalities} (Appendices~\ref{app:modality_reference}--\ref{app:vlm_analysis}): modality reference and a visual/multimodal study.
  \item \textbf{Reproducibility artifacts} (Appendices~\ref{app:context_json_example}--\ref{app:prompt_templates}): an exported context schema, qualitative examples with a full answer, and prompt templates.
\end{itemize}
\FloatBarrier

\section{Limitations}
\label{app:limitations}
WellLogBench is built from 40 wells across three basins, so it does not cover the full range of geology, tool suites, and logging conditions seen in practice. This is largely because most well data are proprietary and not publicly available, and because expert review is costly: writing and validating reference answers requires experienced petrophysicists, which limits how many wells and questions can be curated. Some questions depend on assumptions (e.g., petrophysical parameters and cutoffs), and reasonable experts may make slightly different choices, so a single reference answer will not capture every valid perspective. A natural next step is to integrate well logs with complementary data sources: formation pressure measurements (e.g., to constrain fluid contacts and pressure regimes), seismic data (e.g., well-to-seismic ties for lateral continuity), and core and production data. A future benchmark could then evaluate whether models reconcile evidence across these sources. We expect this kind of multi-source integration to become a central part of evaluating petrophysical reasoning.

\section{Detailed Basin Information}
\label{app:appendix_geology}

To test LLM reasoning in different geological settings, \textbf{WellLogBench} draws on three public sources: the Geolink dataset (North Sea), the COSTA model (carbonate), and the Danish dataset from the Subsurface Data Denmark portal. Together they cover clastic, carbonate, and chalk settings, each with its own interpretation problems.

\subsection{Data Sources and Stratigraphy}

\paragraph{Geolink Dataset (North Sea)}
Provided by GEOLINK through the MalenoV repository~\citep{rutherford2017malenov} and obtained through the benchmark of \citet{gama2025imputation}, this subset covers wells on the Norwegian Continental Shelf, with formation tops from the stratigraphic picks of the Norwegian Offshore Directorate. It is the most varied part of the benchmark, with clastics and evaporites often interbedded.
\begin{itemize}
    \item \textbf{Stratigraphic Coverage:} The benchmark questions span the \textit{Cromer Knoll, Dunlin, Hegre, Hordaland, Nordland, Rogaland, Shetland, Vestland,} and \textit{Viking} Groups, including Brent-equivalent formations such as Etive and Ness.
    \item \textbf{Lithology:} The widest range of rock types in the benchmark: \textit{Sandstone, Shale, Limestone, Dolomite, Anhydrite, Halite (Salt), Gypsum, Coal, Conglomerate, Chert,} and intrusive/extrusive igneous rocks.
\end{itemize}

\begin{figure}[!ht]
\centering
\begin{minipage}[t]{0.495\textwidth}\centering
\includegraphics[width=\linewidth]{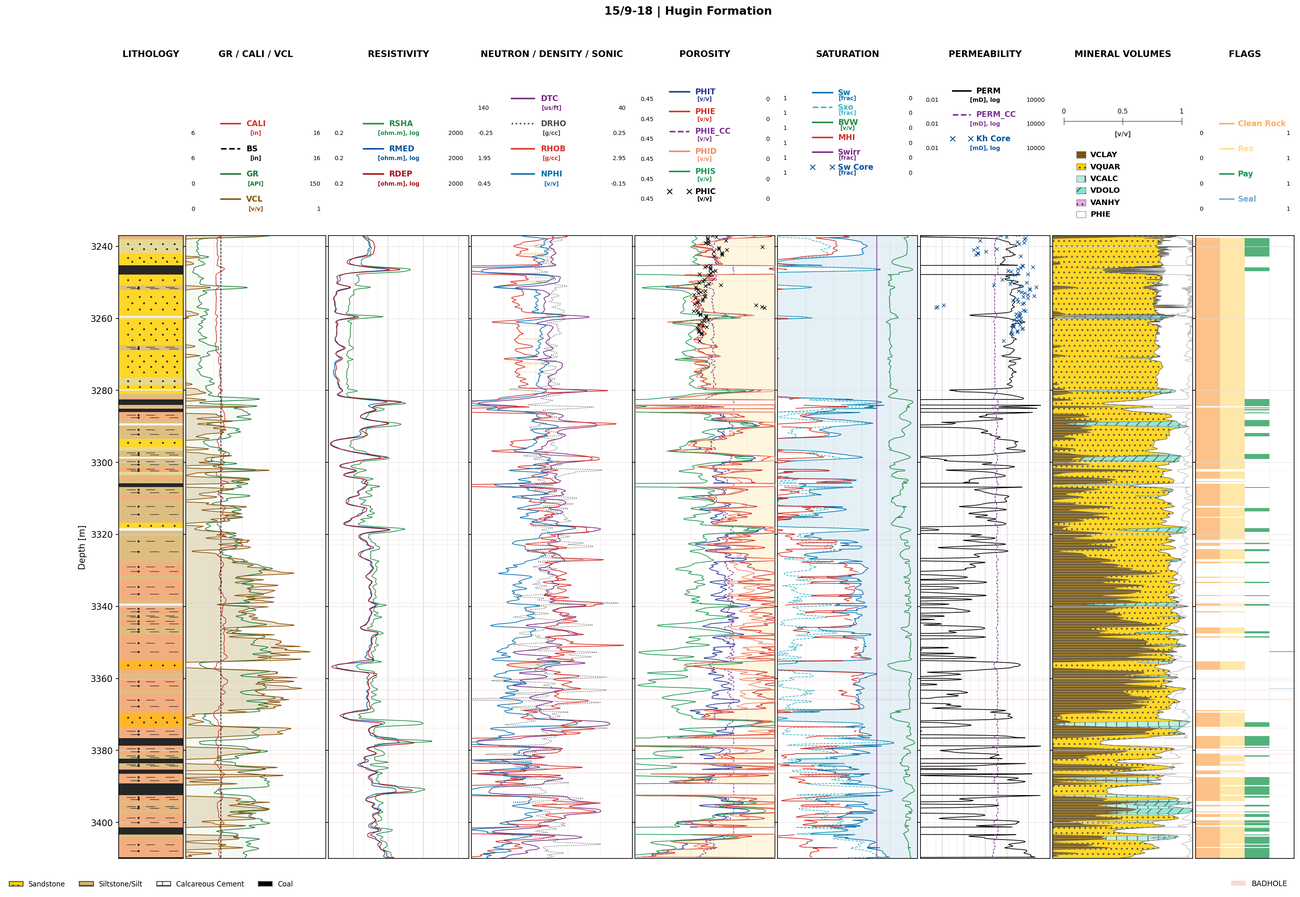}\\[1pt]
{\footnotesize (a) Hugin Fm., 15/9-18 (3237--3410\,m): sandstone with coal}
\end{minipage}\hfill
\begin{minipage}[t]{0.495\textwidth}\centering
\includegraphics[width=\linewidth]{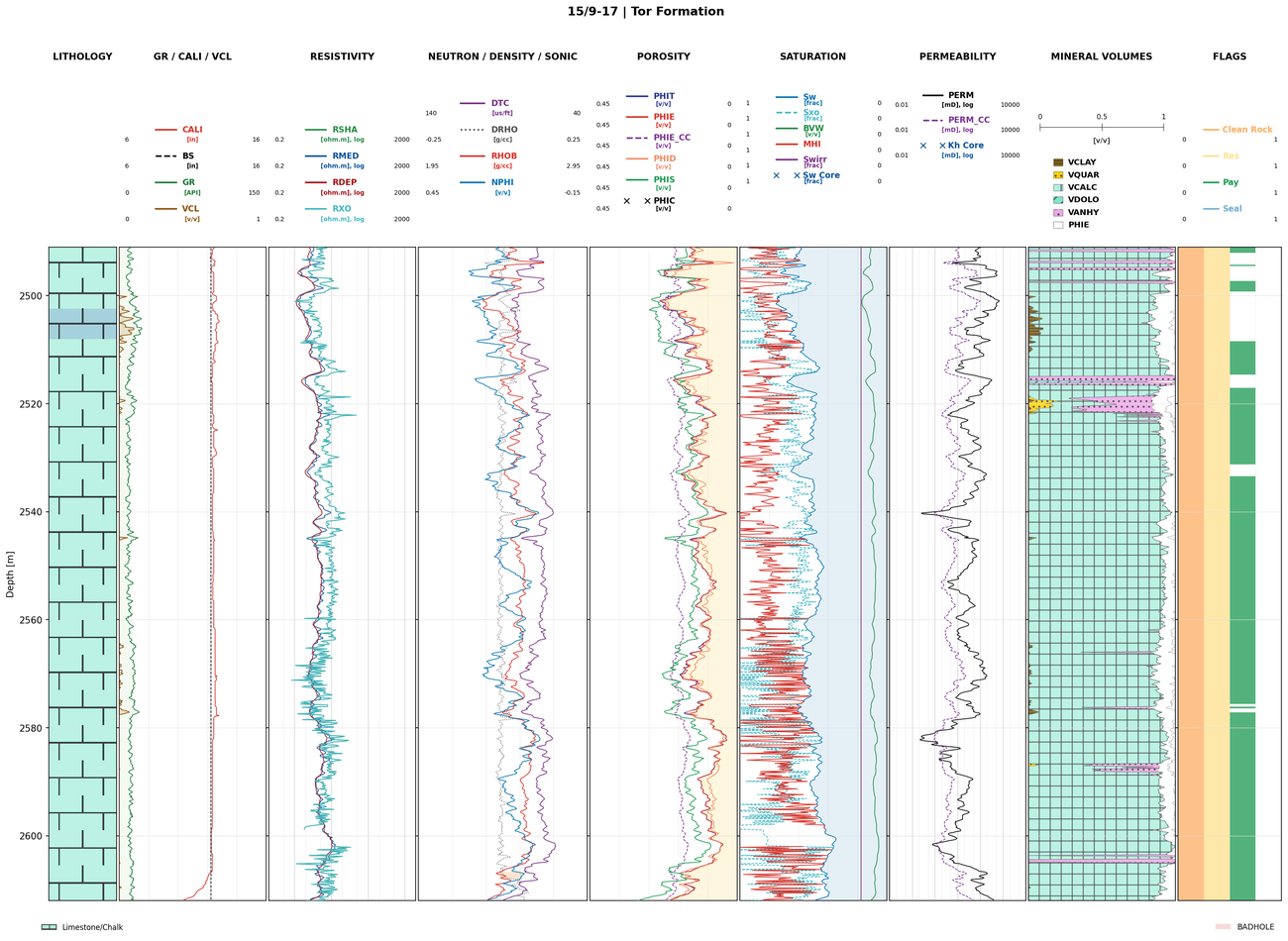}\\[1pt]
{\footnotesize (b) Tor Fm., 15/9-17 (2491--2612\,m): chalk}
\end{minipage}\\[6pt]
\begin{minipage}[t]{0.495\textwidth}\centering
\includegraphics[width=\linewidth]{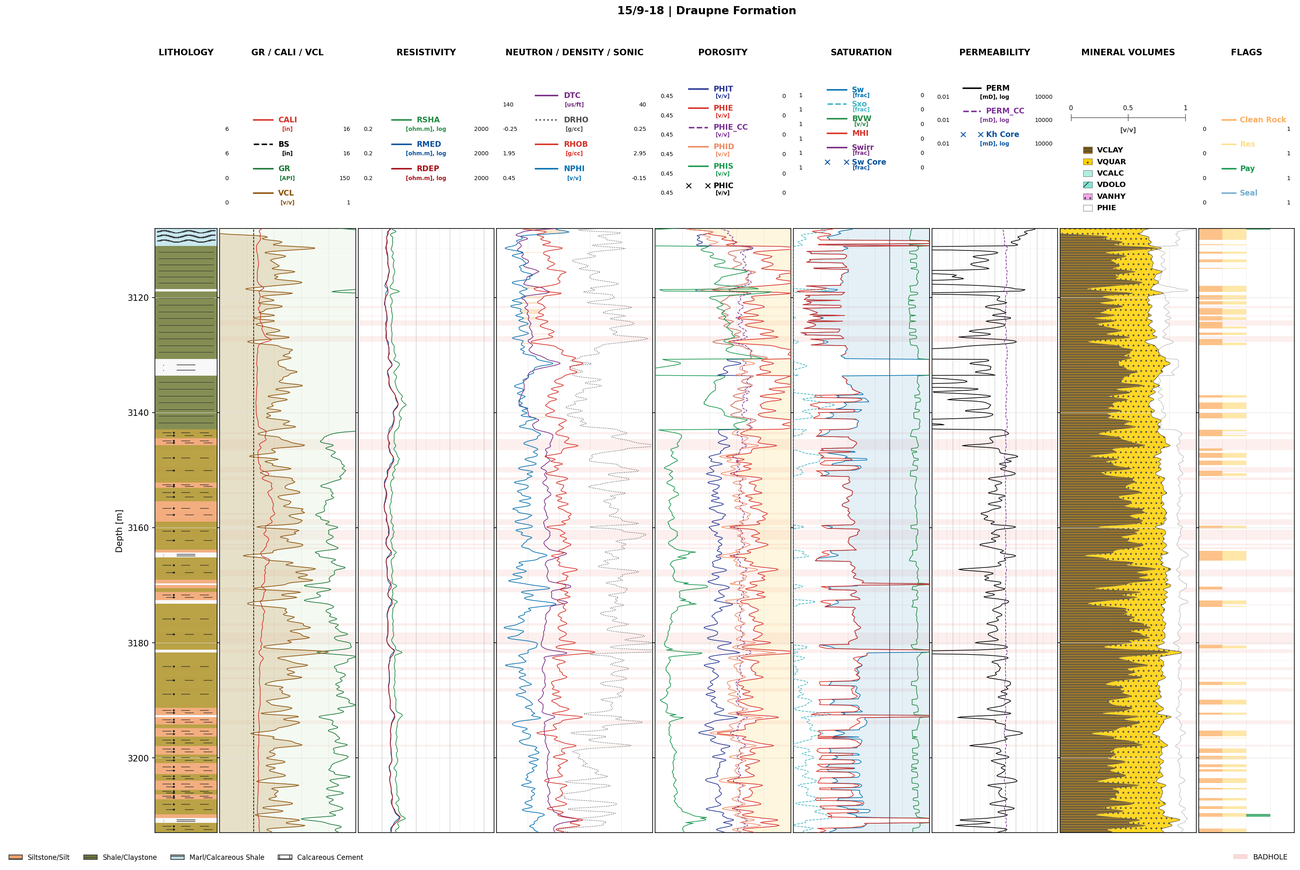}\\[1pt]
{\footnotesize (c) Draupne Fm., 15/9-18 (3108--3213\,m): shale and siltstone}
\end{minipage}\hfill
\begin{minipage}[t]{0.495\textwidth}\centering
\includegraphics[width=\linewidth]{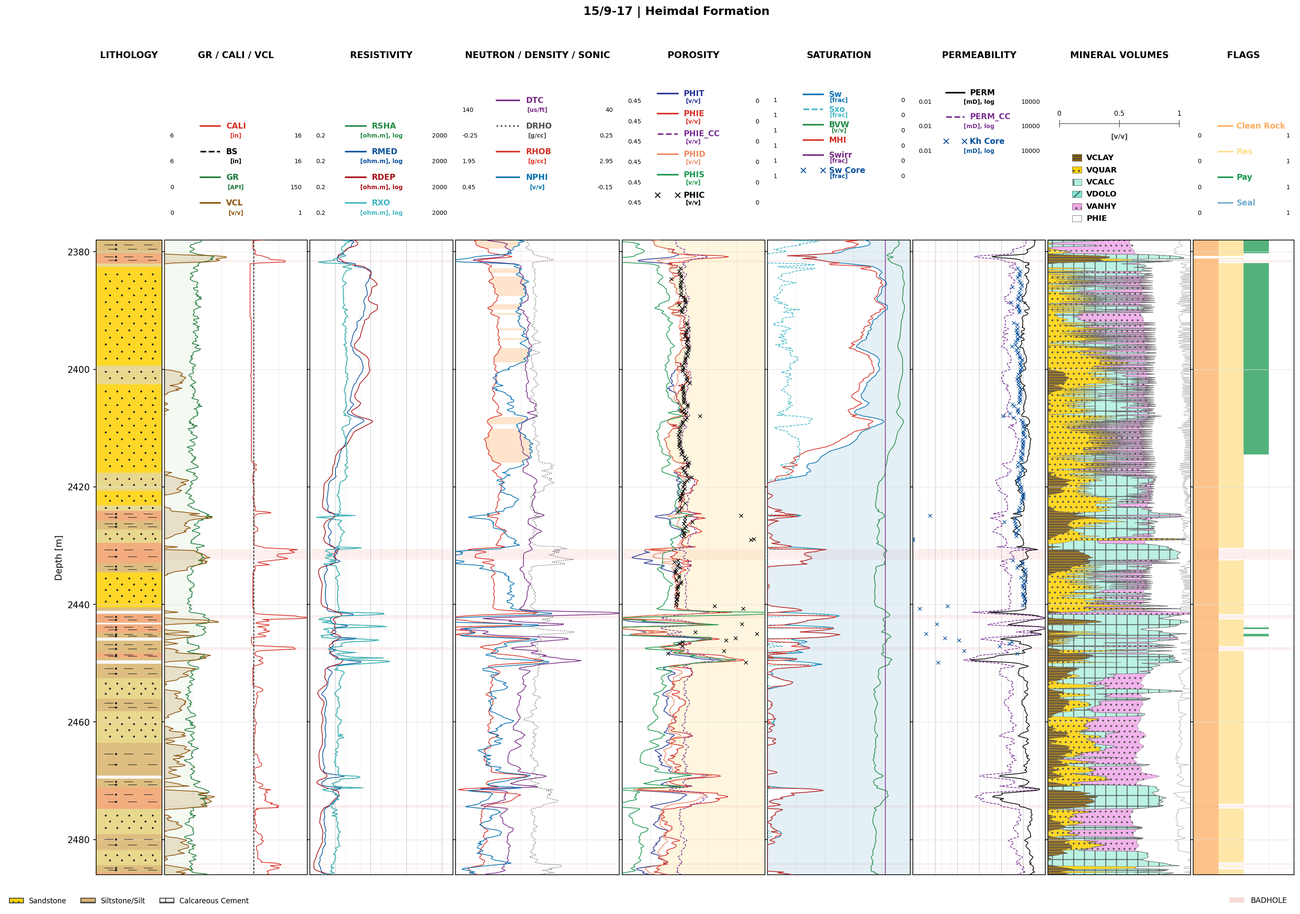}\\[1pt]
{\footnotesize (d) Heimdal Fm., 15/9-17 (2378--2486\,m): sandstone and siltstone}
\end{minipage}
\caption{\textbf{Representative Geolink well logs.} Each plot shows, from left to right, the lithology column, gamma ray/caliper/clay volume, resistivity, neutron--density--sonic, porosity, saturation, permeability, mineral volumes, and petrophysical flags; shaded bands mark bad-hole intervals. These are the curves that Petrophys summarizes into structured context.}
\label{fig:geolink_gallery}
\end{figure}

Figure~\ref{fig:geolink_gallery} shows four Geolink formations that span this lithological range, from a sandstone reservoir with coal stringers to chalk and organic-rich shale.

\paragraph{COSTA Model (Carbonate Reservoir)}
The COSTA subset~\citep{costagomes2022design,costa_model_dataset} comes from a carbonate reservoir benchmarking case study. Unlike the North Sea data, it covers a single, highly heterogeneous carbonate setting.
\begin{itemize}
    \item \textbf{Stratigraphic Coverage:} All data come from the \textit{Kharaib-2} formation, a common analog for major Middle Eastern carbonate reservoirs.
    \item \textbf{Lithology:} Mainly \textit{Limestone} and \textit{Dolomite}, with no clastic intervals. These questions test reasoning about porosity and fluid saturation in complex carbonate pore systems, which behave differently from sandstones.
\end{itemize}

\paragraph{Danish Dataset (Danish North Sea)}
Taken from the Subsurface Data Denmark portal \citep{geus_subsurface_data_denmark}, this subset covers the Danish sector of the North Sea. Formation tops come from the GEUS standardized tops, version 1.4~\citep{geus_formation_tops}. We kept only formations with stable, consistent logging curves.
\begin{itemize}
    \item \textbf{Stratigraphic Coverage:} The curated subset includes the \textit{Chalk Group, Cromer Knoll Group, Ekofisk, Herring, Hidra, Hod, Kimmeridge Clay, Rotliegend, Skagerrak, Sola, Tor, Tuxen, Vaale,} and \textit{Zechstein} formations.
    \item \textbf{Lithology:} Mostly chalks and marls: \textit{Chalk, Claystone, Marl, Salt, Basalt, Siltstone,} and \textit{Sandstone}.
\end{itemize}

\subsection{Lithological Diversity Summary}
Table \ref{app:lithology_summary} summarizes the rock types in WellLogBench. Some lithologies recur across basins (e.g., carbonates in Geolink's Shetland Group and in COSTA, and chalks in the Danish data), so a model must apply the same rock physics in different geological settings.

\begin{table}[!ht]
\caption{\textbf{Geological formations and lithologies in WellLogBench.}}
\label{app:lithology_summary}
\centering
\small
\setlength{\tabcolsep}{4pt}
\renewcommand{\arraystretch}{1.1}

\begin{tabularx}{\columnwidth}{l L L}
\toprule
\textbf{Dataset} & \textbf{Primary Formations/Groups} & \textbf{Dominant Lithologies} \\
\midrule
\textbf{Geolink} &
Viking GP, Shetland GP, Dunlin GP, Rogaland GP, Brent GP analogs &
Sandstone, Shale, Silt, Limestone, Dolomite, Anhydrite, Halite, Coal, Conglomerate, Igneous (Intrusive/Extrusive) \\ \addlinespace[3pt]
\textbf{COSTA} &
Kharaib-2 &
Limestone, Dolomite \\ \addlinespace[3pt]
\textbf{Danish} &
Ekofisk, Tor, Hod (Chalks), Kimmeridge Clay, Zechstein &
Chalk, Marl, Claystone, Salt, Basalt, Siltstone, Sandstone \\
\bottomrule
\end{tabularx}
\end{table}
\FloatBarrier


\section{Annotation Workflow and Expert Panel}

\label{app:annotation}
The expert panel was involved from the start: the question templates in the Category Map (required curves, derived quantities, example questions, and difficulty levels for each category and reasoning level; Section~\ref{sec:qa_pipeline}) were designed with the experts before generation. To construct ground-truth labels for our evaluation set, we designed an expert-facing annotation workflow that guided domain specialists through a consistent review of LLM-generated formation interpretations. Experts were presented with each QA item as a self-contained unit: the original question, the LLM’s answer, and the LLM’s reasoning (when available), along with formation metadata (e.g., well/formation context) needed to judge whether the response was geologically and petrophysically plausible. Experts also loaded the raw LAS files into industry interpretation software (Petrel and Techlog) and re-checked values, depths, and interpretations directly against the source measurements, not against the extracted context that the auditor sees.

For each QA item, experts completed a structured 17-field rubric covering multiple aspects of answer quality, grouped into four aspects: (i) \textbf{clarity and structure} (e.g., whether the response provides an interpretable statement supported by relevant tables and a coherent reasoning flow), (ii) \textbf{geological context} (e.g., whether lithological variation is handled appropriately and whether missing logs or data limitations are acknowledged), (iii) \textbf{scope and specificity} (e.g., whether interpretations are interval-specific and whether cross-interval or cross-formation comparisons are made when required), and (iv) \textbf{correctness and sensibility }(e.g., numerical value correctness, units checking, and whether interpretations are reasonable given the provided logs). When experts judged an answer as incomplete or incorrect, they were asked to provide brief corrective comments and, when necessary, a corrected response in the same format expected from the system.

\paragraph{Expert panel.} Annotation was carried out with an established third-party energy consulting firm by six senior petrophysics consultants with over 180 years of collective experience at leading operators and service companies, including SLB, Halliburton, Chevron, Shell, and BP.

\paragraph{Pilot round and auditor checklist.} Before full-scale annotation, several experts reviewed a small sample of generated QA pairs, and the recurring issues they flagged were turned into the checklist used by the GPT-5 auditor (Section~\ref{sec:qa_pipeline}). The auditor checks each drafted pair against this checklist, catching formatting errors, numerical inconsistencies with the formation statistics, and incomplete answers; a failing pair is regenerated with the auditor's revisions and checked again. The auditor is a pre-filter that lets experts concentrate on domain judgment such as geological plausibility and interpretation quality; experts then review every item in full.

\paragraph{Corrections, rejection, and effort.} Experts fixed factual errors, removed hallucinated claims, and corrected numerical values, units, lithology and fluid interpretations, uncertainty statements, and unsupported conclusions. Answers that could not be repaired were marked \emph{Can't Fix} and rejected. The final reference answer is the expert-approved answer. Reviewing one QA pair took an expert 45--60 minutes on average, and annotation, correction, and consensus review together required over 1,000 expert hours.

\paragraph{Consistency and disagreement resolution.} Each QA item was assigned to one primary expert reviewer, and all experts used the same rubric. Ambiguous or disputed items were first discussed in a dedicated expert discussion channel and then revisited in weekly meetings with all annotators and the authors; an item entered the benchmark only once the group converged on a technically valid reference answer, and recurring feedback from these discussions was fed back into the prompts, category requirements, and filtering rules. The full benchmark was not independently double-annotated item by item, so no dataset-wide inter-annotator statistic is reported; on the 50-item set that two experts scored independently, expert--expert agreement is $\mathrm{ICC(A,1)}{=}0.765$ (Appendix~\ref{app:expert_llm}).

The annotations served two purposes: they provided ground-truth labels for the benchmark, and they exposed recurring failure modes (e.g., missing-data assumptions, unit inconsistencies, or overconfident fluid calls) that we used to improve the data-generation pipeline.

\section{QA Audit Statistics}
\label{app:audit_stats}

\paragraph{Two-pass GPT-5 auditing workflow.}
Each Gemini-drafted QA pair passes through (i) \emph{Pass~1 validation} against quality and consistency criteria, (ii) on failure, \emph{regeneration} with the auditor's revisions, and (iii) \emph{re-validation} of the regenerated pair. Table~\ref{tab:audit_stats} reports the intervention rates by reasoning level.

\begin{table}[!ht]
\caption{\textbf{Share of QA pairs changed by auditing and expert review.}}
\label{tab:audit_stats}
\centering
\small
\setlength{\tabcolsep}{4pt}
\begin{adjustbox}{max width=\columnwidth}
\begin{tabular}{lccc}
\toprule
\textbf{Stage} & \textbf{Single} & \textbf{Cross} & \textbf{Multi-Well} \\
\midrule
GPT-5 auditor revision rate    & 71.8\% & 77.4\% & 76.0\% \\
Expert correction rate          & 59.2\% & 61.0\% & 59.5\% \\
Union (auditor $\cup$ expert)   & 81.4\% & 86.4\% & 85.2\% \\
\bottomrule
\end{tabular}
\end{adjustbox}
\end{table}

\paragraph{Why Gemini 2.5 Pro as drafter.} We chose Gemini 2.5 Pro as the drafter for its 1M-token context window and good long-context retrieval, which items built on very long source contexts need. To limit generator-style bias, auditing (GPT-5) and expert correction were kept separate from the generator.

\Needspace{16\baselineskip}
\section{Expert--LLM Judge Alignment}
\label{app:expert_llm}

\paragraph{Blinded expert evaluation setup.} Two senior petrophysicists independently scored 50 QA items. For each item, experts received: (a) the ground truth, (b) Answer~1 (Gemini 2.5 Pro), and (c) Answer~2 (GPT-5), with model identifiers removed and answer order randomized. Experts rated both answers on the full rubric (all sub-metrics that compose Response Adequacy, Trustworthiness, Style, and Petrophysical Reasoning Quality).

\begin{table}[!ht]
\centering
\small
\caption{\textbf{Expert vs.\ LLM-as-judge rubric scores.} A1 = Gemini 2.5 Pro; A2 = GPT-5. Expert $\Delta_{\text{A1-A2}}{=}{+}11.6$; LLM $\Delta_{\text{A1-A2}}{=}{+}9.9$ (computed from unrounded scores).}
\label{tab:expert_llm_preference}
\setlength{\tabcolsep}{8pt}
\renewcommand{\arraystretch}{1.1}
\begin{tabular}{@{}lccccc@{}}
\toprule
 & & \multicolumn{2}{c}{\textbf{Expert}} & \multicolumn{2}{c@{}}{\textbf{LLM judge}} \\
\cmidrule(lr){3-4}\cmidrule(l){5-6}
\textbf{Rubric} & \textbf{Weight} & \textbf{A1} & \textbf{A2} & \textbf{A1} & \textbf{A2} \\
\midrule
Response Adequacy        & 40\% & 71.2 & 66.7 & 71.2 & 67.0 \\
Trustworthiness          & 20\% & 76.2 & 66.5 & 74.3 & 65.9 \\
Style                    & 20\% & 81.1 & 46.8 & 80.0 & 51.7 \\
Petrophysical Reasoning Quality & 20\% & 81.7 & 76.8 & 82.2 & 77.6 \\
\midrule
\textbf{Weighted Overall} & ---  & \textbf{76.2} & \textbf{64.7} & \textbf{75.8} & \textbf{65.8} \\
\bottomrule
\end{tabular}
\end{table}

\paragraph{Rubric mapping and score construction.} The reported RA mean uses Accuracy, Petrophysical Claims by Reference, Conclusion by Reference, and Coverage. Trust combines Faithfulness, the numerical judge's Numerical Accuracy score, Data Limitations by Reference, and Log Utilization by Reference. Style averages Clarity, Conciseness, and Repetition; RQ averages the reference-free Petrophysical Claims and Petrophysical Chain-of-Thought scores. Precision, Hallucination, Completeness, Internal Consistency, and the primary judge's proposed \emph{Overall Score} are released as diagnostics but do not enter the four reported group means. The Overall score is then computed from the four group means with 40/20/20/20 weights.

\paragraph{Absolute agreement via ICC.}
Because judge validation requires agreement in the absolute score values, not only rank association, we report a two-way absolute-agreement single-measure intraclass correlation~\citep{mcgraw1996icc}, $\mathrm{ICC(A,1)}$. Across 50 QA pairs, two answers, and 13 shared sub-metrics, expert and LLM-as-judge ratings achieve $\mathrm{ICC(A,1)}{=}0.721$, indicating good agreement under the guidelines of \citet{cicchetti1994guidelines} ($0.60$--$0.74$). Agreement is slightly higher for Answer~1/Gemini 2.5 Pro ($\mathrm{ICC(A,1)}{=}0.697$) than for Answer~2/GPT-5 ($\mathrm{ICC(A,1)}{=}0.683$).

\paragraph{Expert--expert agreement.} Because the two experts scored the items independently, their agreement is an empirical ceiling for judge agreement. Expert--expert agreement is $\mathrm{ICC(A,1)}{=}0.765$ across the shared sub-metrics, only 0.044 above expert--judge agreement ($0.721$). The metrics on which the judge agrees less with experts are also hard for experts: expert--expert $\mathrm{ICC(A,1)}$ is $0.639$ for Accuracy, $0.507$ for Coverage, and $0.473$ for Petrophysical Claims by Reference, compared with $0.762$ for Numerical Accuracy and $0.710$ for Faithfulness.

\paragraph{Overall preference agreement.}
Experts and the LLM-as-judge agree on the overall preference direction (Gemini 2.5 Pro $>$ GPT-5) and on its approximate magnitude (Table~\ref{tab:expert_llm_preference}).

\begin{table}[!ht]
\caption{\textbf{Expert--judge Pearson correlations per metric}, separately for A1 (Gemini 2.5 Pro) and A2 (GPT-5).}
\label{tab:expert_llm_pearson}
\centering
\small
\setlength{\tabcolsep}{4pt}
\renewcommand{\arraystretch}{1.05}
\begin{tabularx}{\textwidth}{@{}l>{\raggedright\arraybackslash}Xcc@{\hspace{14pt}}l>{\raggedright\arraybackslash}Xcc@{}}
\toprule
\textbf{Rubric} & \textbf{Metric} & $\boldsymbol{r_{A1}}$ & $\boldsymbol{r_{A2}}$ & \textbf{Rubric} & \textbf{Metric} & $\boldsymbol{r_{A1}}$ & $\boldsymbol{r_{A2}}$ \\
\midrule
\multirow{4}{*}{Resp.\ Adeq.} & Accuracy              & 0.549 & 0.553 & \multirow{4}{*}{Trust.} & Faithfulness            & 0.763 & 0.412 \\
                              & Petro.\ Claims (Ref.) & 0.800 & 0.355 &                         & Numerical Accuracy      & 0.897 & 0.752 \\
                              & Conclusion (Ref.)     & 0.606 & 0.551 &                         & Data Limitations (Ref.) & 0.512 & 0.419 \\
                              & Coverage              & 0.561 & 0.420 &                         & Log Utilization (Ref.)  & 0.567 & 0.415 \\
\cmidrule(r{8pt}){1-4}\cmidrule(l){5-8}
\multirow{3}{*}{Style}        & Clarity               & 0.423 & 0.311 & \multirow{2}{*}{Petro.\ RQ} & Claims (Ref.-free)  & 0.656 & 0.347 \\
                              & Conciseness           & 0.471 & 0.505 &                         & CoT (Ref.-free)         & 0.428 & 0.431 \\
                              & Repetition            & 0.408 & 0.266 &                         &                         &       &       \\
\bottomrule
\end{tabularx}
\end{table}

\paragraph{Per-metric Pearson correlations.}
Pearson correlations are reported as a secondary association measure. Across all shared rubric scores, expert--LLM correlation is $r{=}0.723$ for Answer~1/Gemini 2.5 Pro and $r{=}0.689$ for Answer~2/GPT-5. Table~\ref{tab:expert_llm_pearson} reports per-metric correlations.

\paragraph{Discussion.}
The ICC results show good absolute agreement between expert and LLM-as-judge ratings, which supports using the automated judge to compare models. Pearson correlations are highest on technical, evidence-based dimensions for Gemini 2.5 Pro, including Numerical Accuracy ($r{=}0.897$), Petrophysical Claims by Reference ($r{=}0.800$), and Faithfulness ($r{=}0.763$). Agreement is weaker on the more subjective style criteria and on some GPT-5 petrophysical reasoning metrics. We therefore rely on the LLM judge for aggregate trends and technical scoring, and report sub-metrics separately so readers can inspect or re-weight dimensions with different levels of expert--judge agreement.
\FloatBarrier

\section{Cross-Judge Robustness}
\label{app:cross_judge}

\paragraph{Setup.} Our default protocol uses GPT-5 as the primary judge and Qwen3 Next 80B A3B as the numerical judge. We scored the same 11 models with three other judges in place of GPT-5: Qwen3 235B A22B Inst., Gemma 4 31B IT, and Qwen3.5-27B. The numerical judge remains the same (Qwen3 Next 80B A3B) in these ablations. Table~\ref{tab:cross_judge_corr} reports per-rubric Pearson and Spearman agreement with GPT-5; Table~\ref{tab:cross_judge_rank} reports the resulting model rankings.

\FloatBarrier

\begin{table}[!ht]
\caption{\textbf{Cross-judge agreement with GPT-5} by rubric for the 11 models scored by every judge.}
\label{tab:cross_judge_corr}
\centering
\small
\setlength{\tabcolsep}{4pt}
\renewcommand{\arraystretch}{1.08}
\begin{tabularx}{\textwidth}{@{}L*{4}{>{\centering\arraybackslash}p{0.14\textwidth}}@{}}
\toprule
\textbf{Judge} & \textbf{Resp.\ Adeq.} & \textbf{Trust} & \textbf{Style} & \textbf{Reasoning Q.} \\
\midrule
\multicolumn{5}{@{}l}{\itshape Pearson $r$} \\
\quad Qwen3 235B A22B Inst. & 0.977 & 0.942 & 0.848 & 0.922 \\
\quad Gemma 4 31B IT        & 0.964 & 0.954 & 0.838 & 0.911 \\
\quad Qwen3.5-27B           & 0.989 & 0.979 & 0.859 & 0.934 \\
\addlinespace[3pt]
\multicolumn{5}{@{}l}{\itshape Spearman $\rho$} \\
\quad Qwen3 235B A22B Inst. & 0.976 & 0.916 & 0.661 & 0.879 \\
\quad Gemma 4 31B IT        & 0.964 & 0.892 & 0.653 & 0.868 \\
\quad Qwen3.5-27B           & 0.988 & 0.914 & 0.670 & 0.890 \\
\bottomrule
\end{tabularx}
\end{table}

\begin{table}[!ht]
\caption{\textbf{Model ranking by judge} for the 11 models scored by every judge; rank shifts relative to GPT-5 are in parentheses. Top-3 placements are identical across all judges; model-rank Spearman $\rho{\geq}0.96$ across judges; the maximum rank shift is 2 positions.}
\label{tab:cross_judge_rank}
\centering
\small
\setlength{\tabcolsep}{4pt}
\renewcommand{\arraystretch}{1.05}
\begin{tabularx}{\textwidth}{@{}L>{\centering\arraybackslash}p{0.13\textwidth}*{3}{r@{\hspace{3pt}}>{\raggedright\arraybackslash}p{0.07\textwidth}}@{}}
\toprule
\textbf{Model} & \textbf{\makecell{GPT-5\\(reference)}} & \multicolumn{2}{c}{\textbf{\makecell{Qwen3 235B\\A22B Inst.}}} & \multicolumn{2}{c}{\textbf{\makecell{Gemma 4\\31B IT}}} & \multicolumn{2}{c@{}}{\textbf{\makecell{Qwen3.5-\\27B}}} \\
\midrule
GPT-5.6 Luna (high)    & 1 & 1 & \textcolor{black!40}{(0)} & 1 & \textcolor{black!40}{(0)} & 1 & \textcolor{black!40}{(0)} \\
Gemini 2.5 Pro         & 2 & 2 & \textcolor{black!40}{(0)} & 2 & \textcolor{black!40}{(0)} & 2 & \textcolor{black!40}{(0)} \\
Kimi-K2.6              & 3 & 3 & \textcolor{black!40}{(0)} & 3 & \textcolor{black!40}{(0)} & 3 & \textcolor{black!40}{(0)} \\
GPT-5                  & 4 & 5 & (+1) & 4 & \textcolor{black!40}{(0)} & 4 & \textcolor{black!40}{(0)} \\
Gemma 4 31B IT         & 5 & 4 & ($-$1) & 6 & (+1) & 5 & \textcolor{black!40}{(0)} \\
Qwen3.5-27B            & 6 & 6 & \textcolor{black!40}{(0)} & 5 & ($-$1) & 6 & \textcolor{black!40}{(0)} \\
Qwen3 235B A22B Inst.  & 7 & 7 & \textcolor{black!40}{(0)} & 7 & \textcolor{black!40}{(0)} & 7 & \textcolor{black!40}{(0)} \\
GPT-OSS-120B           & 8 & 8 & \textcolor{black!40}{(0)} & 8 & \textcolor{black!40}{(0)} & 8 & \textcolor{black!40}{(0)} \\
LLaMA-4 Scout          & 9 & 9 & \textcolor{black!40}{(0)} & 10 & (+1) & 10 & (+1) \\
Qwen3-8B               & 10 & 11 & (+1) & 11 & (+1) & 9 & ($-$1) \\
LLaMA-3.3 70B Inst.    & 11 & 10 & ($-$1) & 9 & ($-$2) & 11 & \textcolor{black!40}{(0)} \\
\bottomrule
\end{tabularx}
\end{table}

\paragraph{Discussion.} Rankings were stable across the tested judges across these 11 models: the top-3 placements never change and model-rank correlation is $\rho{\geq}0.96$ (0.964--0.991). The only systematically weaker rubric is Style, consistent with the limitation discussed in Appendix~\ref{app:expert_llm}.
\FloatBarrier


\section{Weighting Sensitivity Analysis}
\label{app:weighting_sensitivity}

\begin{figure}[!ht]
  \centering
  \includegraphics[width=\textwidth]{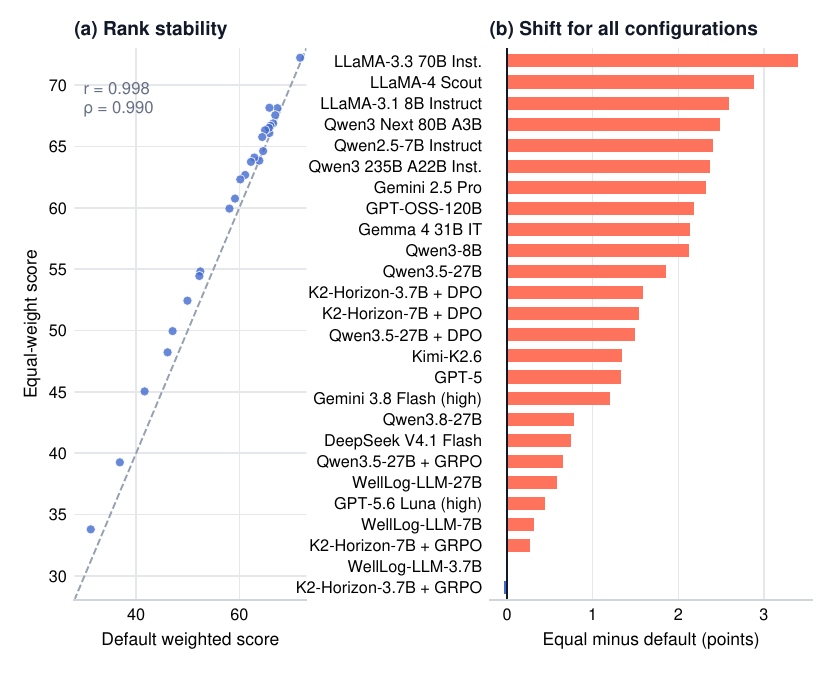}
  \caption{\textbf{Sensitivity to rubric weights on the public split.}
  (a) Default 40/20/20/20 Overall versus equal 25/25/25/25 aggregation for the
  26 structured-context configurations (Table~\ref{tab:overall_models} without the
  two K2-Horizon backbones, plus the DPO and GRPO stages of the three backbones).  The
  dashed line is equality.
  (b) Equal-weight minus default Overall for all 26 configurations; all but the
  K2-Horizon-3.7B GRPO stage and WellLog-LLM-3.7B, which change by less than
  0.1 point, shift upward.}
  \label{fig:appendix_weighting_sensitivity}
\end{figure}

The Overall score assigns 40\% to Response Adequacy (RA) and 20\%
each to Trustworthiness, Style, and Petrophysical Reasoning Quality (RQ).
Figure~\ref{fig:appendix_weighting_sensitivity} recomputes, on the public split, 26
structured-context configurations (the systems in
Table~\ref{tab:overall_models} other than the two K2-Horizon backbones, plus the
DPO and GRPO stages of the three backbones) with equal 25\% weights. The two aggregations are almost identical at the model level
(Pearson $r{=}0.998$, Spearman $\rho{=}0.990$).  Equal weighting mainly raises systems whose Style and RQ
are stronger than their RA.  The largest rank change is that of Gemini 2.5 Pro, whose Style is the highest of any system: it rises from sixth to second (68.2), just above
DeepSeek V4.1 Flash (68.1) and above WellLog-LLM-27B (67.5) and WellLog-LLM-7B (66.9);
the rest of the order is nearly unchanged.

We retain the default weighting because answering the requested scientific
question correctly and completely is the primary benchmark objective.  Since
all four component scores are released, other weightings are easy to
recompute.

\section{Evaluation Configurations}
\label{app:model_roster}

Table~\ref{tab:model_roster} separates model family, context condition, and
post-training stage.  ``Full'' denotes the full structured context and ``DFS'' the
query-conditioned compact context of Section~\ref{sec:dynamic_selection}.
Table~\ref{tab:overall_models} reports external systems and the untuned Qwen
backbone with full context, and all three WellLog-LLM variants with DFS; every
post-trained stage uses DFS. K2-Horizon-7B and K2-Horizon-3.7B are evaluated with full context only, as the starting points of their lineages.  DFS configurations of the external models
appear in the sensitivity study of Appendix~\ref{app:dfs_deltas}, and the three backbones anchor the lineage analyses of Appendix~\ref{app:ablations}. In total, the
text leaderboard scores 38 configurations: 19 models with full context, including the two K2-Horizon backbones, nine of them again with DFS, and ten
post-trained stages (SFT, DPO, GRPO, and GRCO on Qwen3.5-27B; DPO, GRPO, and
GRCO on each K2-Horizon backbone).  The VLM study (Appendix~\ref{app:vlm_analysis}) evaluates six VLMs in
two input settings and is scored separately.

\begin{table}[!ht]
\caption{\textbf{Structured-context evaluation roster} (38 configurations).
\ding{51} marks an evaluated context condition.  The post-trained stages of
all three backbones use DFS only (Table~\ref{tab:stage_progression}); $^\dagger$SFT is an
ablation and is not carried forward.}
\label{tab:model_roster}
\centering
\footnotesize
\setlength{\tabcolsep}{4pt}
\renewcommand{\arraystretch}{1.0}
\begin{tabular}{@{}lrcc@{\hspace{14pt}}lrcc@{}}
\toprule
\textbf{Model family} & \textbf{Params} & \textbf{Full} & \textbf{DFS} &
\textbf{Model family} & \textbf{Params} & \textbf{Full} & \textbf{DFS} \\
\cmidrule(r{8pt}){1-4}\cmidrule(l){5-8}
GPT-5.6 Luna (high)     & ---  & \ding{51} & ---       & Qwen3 235B A22B Inst. & 235B & \ding{51} & \ding{51} \\
GPT-5                   & ---  & \ding{51} & ---       & GPT-OSS-120B          & 117B & \ding{51} & \ding{51} \\
Gemini 2.5 Pro          & ---  & \ding{51} & ---       & Qwen3 Next 80B A3B    & 80B  & \ding{51} & \ding{51} \\
Gemini 3.8 Flash (high) & ---  & \ding{51} & ---       & LLaMA-4 Scout         & 109B & \ding{51} & \ding{51} \\
DeepSeek V4.1 Flash     & 763B & \ding{51} & ---       & Qwen3-8B              & 8B   & \ding{51} & \ding{51} \\
Kimi-K2.6               & 1T   & \ding{51} & ---       & LLaMA-3.3 70B Inst.   & 70B  & \ding{51} & \ding{51} \\
Qwen3.8-27B             & 27B  & \ding{51} & ---       & Qwen2.5-7B Instruct   & 7B   & \ding{51} & \ding{51} \\
Gemma 4 31B IT          & 31B  & \ding{51} & ---       & LLaMA-3.1 8B Instruct & 8B   & \ding{51} & \ding{51} \\
Qwen3.5-27B             & 27B  & \ding{51} & \ding{51} & K2-Horizon-7B & 7B & \ding{51} & --- \\
                        &      &           &           & K2-Horizon-3.7B & 3.7B & \ding{51} & --- \\
\midrule
\multicolumn{8}{@{}l}{\textit{Post-trained Qwen3.5-27B (27B, DFS):} + SFT$^\dagger$, + DPO, + GRPO, + GRCO (WellLog-LLM-27B)} \\
\multicolumn{8}{@{}l}{\textit{Post-trained K2-Horizon-7B (7B, DFS):} + DPO, + GRPO, + GRCO (WellLog-LLM-7B)} \\
\multicolumn{8}{@{}l}{\textit{Post-trained K2-Horizon-3.7B (3.7B, DFS):} + DPO, + GRPO, + GRCO (WellLog-LLM-3.7B)} \\
\midrule
\multicolumn{8}{@{}l}{\textbf{Configurations:} 19 Full + 9 DFS + 10 post-trained $=$ 38} \\
\bottomrule
\end{tabular}
\end{table}

\section{DFS Sensitivity for Other Models}
\label{app:dfs_deltas}

\begin{figure}[!ht]
  \centering
  \includegraphics[width=\textwidth]{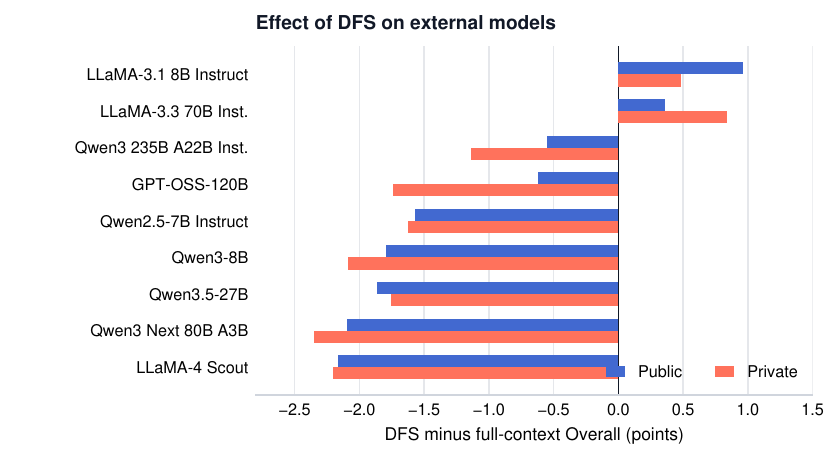}
  \caption{\textbf{Effect of DFS on nine models.} Bars show each model family's DFS Overall minus its full-context Overall, formed before rounding. Negative values favor full context.}
  \label{fig:appendix_context_sensitivity}
\end{figure}

Nine model families (the Qwen3.5-27B backbone and eight external models) were
also evaluated with DFS context instead of the full structured context.  We compare their Overall scores in the two settings. Across the nine families, DFS minus
full-context Overall averages $-1.04$ points on the public split and $-1.29$
points on the private split.  Seven
families decline on both splits, while LLaMA-3.3 70B Inst.\ and LLaMA-3.1 8B Instruct show small
gains. Table~\ref{tab:context_sensitivity} gives the displayed scores;
Figure~\ref{fig:appendix_context_sensitivity} visualizes the same aggregate
differences.

\begin{table}[!ht]
\caption{\textbf{Full-context versus DFS Overall scores for nine models.} $\Delta$ is DFS minus Full on the 0--100 scale, computed from unrounded scores.}
\label{tab:context_sensitivity}
\centering
\small
\setlength{\tabcolsep}{3.5pt}
\renewcommand{\arraystretch}{1.10}
\begin{tabular}{@{}lrrr rrr@{}}
\toprule
& \multicolumn{3}{c}{\textbf{Public}} & \multicolumn{3}{c}{\textbf{Private}} \\
\cmidrule(lr){2-4}\cmidrule(l){5-7}
\textbf{Model} & \textbf{Full} & \textbf{DFS} & $\boldsymbol{\Delta}$
& \textbf{Full} & \textbf{DFS} & $\boldsymbol{\Delta}$ \\
\midrule
Qwen3.5-27B & 58.1 & 56.2 & $-$1.9 & 58.2 & 56.5 & $-$1.8 \\%
Qwen3 235B A22B Inst. & 52.4 & 51.9 & $-$0.6 & 53.0 & 51.8 & $-$1.1 \\%
GPT-OSS-120B & 52.2 & 51.6 & $-$0.6 & 52.8 & 51.1 & $-$1.7 \\%
Qwen3 Next 80B A3B & 49.9 & 47.8 & $-$2.1 & 49.9 & 47.5 & $-$2.4 \\%
LLaMA-4 Scout & 47.1 & 44.9 & $-$2.2 & 46.7 & 44.5 & $-$2.2 \\%
Qwen3-8B & 46.1 & 44.3 & $-$1.8 & 45.5 & 43.4 & $-$2.1 \\%
LLaMA-3.3 70B Inst. & 41.6 & 42.0 & +0.4 & 40.4 & 41.2 & +0.8 \\%
Qwen2.5-7B Instruct & 36.8 & 35.3 & $-$1.6 & 36.8 & 35.2 & $-$1.6 \\%
LLaMA-3.1 8B Instruct & 31.2 & 32.2 & +1.0 & 30.9 & 31.3 & +0.5\\
\bottomrule
\end{tabular}
\end{table}

Combined with the reduction of up to 70\% in answer-context tokens
(Figure~\ref{fig:dfs_compression}), DFS therefore trades about one Overall
point for a much smaller context even for models that were never trained on
DFS-formatted evidence.  We therefore report the external models with full context in Table~\ref{tab:overall_models}.

\FloatBarrier

\section{WellLog-LLM Post-Training Details}
\label{app:petro_tuned_details}

This section expands the three lineages in Section~\ref{sec:petro_tuned}.  For
each backbone, DPO and GRPO successively update the base model's weights;
GRCO freezes the released GRPO checkpoint and adds a learned natural-language
experience library to the prompt at inference.  SFT was evaluated as a first
stage for Qwen3.5-27B but is not part of the final lineage.
All training data for SFT, DPO, GRPO, and GRCO are built under the DFS
setting, and for cross-formation and multi-well questions every training
prompt is a Stage-1 prompt covering a single formation or well
(Section~\ref{sec:multiwell_processing}).  No stage learns from Stage-2
synthesis prompts; Stage 2 runs only at inference, where GRCO adds its rules
to the multi-well synthesis prompt and, on the two K2-Horizon backbones, also
to the cross-formation synthesis prompt.  Table
\ref{tab:post_training_recipe} gives the complete stage order for all three
backbones and separates training artifacts from inference-time state.

\begin{table}[!ht]
\caption{\textbf{WellLog-LLM post-training recipe.}  Counts refer to the data
used by each stage, not the 1,075-item evaluation benchmark.  Where the
backbones differ, 27B denotes Qwen3.5-27B (WellLog-LLM-27B), 7B denotes
K2-Horizon-7B (WellLog-LLM-7B), and 3.7B denotes K2-Horizon-3.7B (WellLog-LLM-3.7B).}
\label{tab:post_training_recipe}
\centering
\small
\setlength{\tabcolsep}{3pt}
\renewcommand{\arraystretch}{1.13}
\begin{tabularx}{\textwidth}{@{}>{\raggedright\arraybackslash}p{0.10\textwidth}>{\raggedright\arraybackslash}p{0.31\textwidth}>{\raggedright\arraybackslash}p{0.17\textwidth}L@{}}
\toprule
\textbf{Stage} & \textbf{Supervision/data} & \textbf{Initialization} & \textbf{Output} \\
\midrule
SFT$^\dagger$ & $\sim$30k drafted QA pool; 10k subset (27B only) & Qwen3.5-27B & Evaluated, not carried forward (public-split Overall 51.1) \\
DPO & $\sim$15k chosen--rejected pairs (all backbones) & Base backbone & 27B: step-424 LoRA checkpoint; 7B: step-300 and 3.7B: step-400 full fine-tune \\
GRPO & 2,815 QA pairs with GPT-5.6 Luna (high) references (all backbones) & DPO checkpoint & 27B: step-440, 7B: step-200, 3.7B: step-320 policy \\
GRCO & 900 prompts with GPT-5.6 Luna (high) references (300 per reasoning level) & Frozen GRPO policy & One experience library per backbone, in the prompt; no weight update \\
\bottomrule
\end{tabularx}
\end{table}

\subsection{SFT (Qwen3.5-27B)}
\label{app:petro_sft}

SFT lowers Overall from 56.2 to 51.1 on the public split
(Table~\ref{tab:stage_progression}), with Trust and Style falling most, so
its checkpoint is not carried forward and DPO starts from the base model.
This matches reports that SFT can erode the abilities of reasoning-tuned
models while preference and RL objectives preserve
them~\citep{chu2025sft,huan2025math}.  The SFT stage was meant to teach
domain vocabulary, answer structure, and the use of DFS-formatted
petrophysical evidence.  Its pool contains approximately 30,000 DFS-formatted
(context, question, answer) triples, balanced as 10,000 Single-Formation,
10,000 Cross-Formation, and 10,000 Multi-Well examples, where each
Cross-Formation and Multi-Well example is a Stage-1 prompt covering one
formation or well.  Kimi-K2.6 drafts
the target answers.  The Qwen run uses a 10,000-example subset,
assistant-only loss, packing disabled, and keep-end truncation at 65,536
tokens.  Optimization uses 10 epochs, cosine decay from a $10^{-4}$ learning
rate with 0.03 warmup, BF16, gradient checkpointing, and LoRA~\citep{hu2022lora} with
$r{=}16$, $\alpha{=}32$, and dropout 0.05 on the attention and MLP projection
modules.  The distributed run uses 16 eight-accelerator nodes with sequence
parallelism and ZeRO-3 CPU offload.  SFT was not repeated for the K2-Horizon backbones.

\subsection{DPO}
\label{app:petro_dpo}

DPO starts directly from each base checkpoint.  Both answers in a pair respond
to the same DFS-formatted input, which for Cross-Formation and Multi-Well
items is a Stage-1 prompt covering one formation or well: the chosen answer
comes from Kimi-K2.6 and the rejected answer from Qwen3-8B.  Each pair
therefore contrasts a stronger and a weaker model on identical evidence, the
setting in which preference tuning on weak data yields strong
gains~\citep{geng2025delta_learning}.  The pairs are drawn from wells outside
WellLogBench, one percent of them is held out for validation, and pairs longer
than 65,536 tokens are dropped rather than truncated, so no chosen answer
loses its conclusion.  The preference corpus contains approximately 15,000
pairs, 5,000 per reasoning level, drawn from items disjoint from the SFT
corpus, and all three backbones train on it.  Table~\ref{tab:dpo_config} lists the three runs.

\paragraph{Qwen3.5-27B.}  The objective is the sigmoid DPO loss with $\beta{=}0.1$ plus a small
negative log-likelihood term on the chosen answer (the RPO term of iterative reasoning preference optimization, weight $\lambda{=}0.1$;~\citealp{pang2024iterative}).  Plain DPO can widen the
preference margin while lowering the likelihood of both answers; the added
term keeps chosen answers likely, and the chosen-answer log-likelihood
rises throughout training.  Training uses LoRA~\citep{hu2022lora} on all
linear layers.  The schedule spans two epochs (886 steps), and the selected checkpoint is step 424, about one pass over the data.

\paragraph{K2-Horizon-7B and K2-Horizon-3.7B.} With summed log-probabilities, as used for Qwen3.5-27B, the loss saturated within about 15 steps: chosen answers
are roughly three times longer than rejected ones, so the summed log-ratio
separates a pair by length alone.  We therefore average each answer's
log-ratio over its tokens (length-normalized DPO) and raise $\beta$ to 5.
Without an anchor, this objective lowered the likelihood of both answers,
the displacement the RPO term is meant to prevent, so its weight is raised
to $\lambda{=}1.0$.  All weights are fine-tuned.  The selected K2-Horizon-7B checkpoint is step 300.  K2-Horizon-3.7B uses the same pairs and settings
unchanged, and its selected checkpoint is step 400.

\begin{table}[!ht]
\caption{\textbf{DPO settings for the three backbones.}  K2-Horizon-3.7B uses the K2-Horizon-7B settings.}
\label{tab:dpo_config}
\centering
\small
\setlength{\tabcolsep}{4pt}
\renewcommand{\arraystretch}{1.08}
\begin{tabularx}{\textwidth}{@{}>{\raggedright\arraybackslash}p{0.19\textwidth}>{\raggedright\arraybackslash}p{0.33\textwidth}L@{}}
\toprule
\textbf{Setting} & \textbf{Qwen3.5-27B} & \textbf{K2-Horizon-7B and K2-Horizon-3.7B} \\
\midrule
Training pairs & $\sim$15k (5k per reasoning level) & $\sim$15k (the same pairs) \\
Objective & Sigmoid DPO, summed log-ratios, $\beta{=}0.1$ & Sigmoid DPO, per-token mean log-ratios, $\beta{=}5$ \\
RPO weight $\lambda$ & 0.1 & 1.0 \\
Trained weights & LoRA ($r{=}8$, $\alpha{=}32$, dropout 0.05), all linear layers & All weights \\
Learning rate & $10^{-5}$, 5\% warm-up, cosine to $10^{-6}$ & $5{\times}10^{-7}$, 5\% warm-up, cosine to $5{\times}10^{-8}$ \\
Batch & 32 pairs (micro-batch 2) & 32 pairs (micro-batch 1) \\
Schedule & 2 epochs (886 steps); checkpoint 424 & Checkpoint 300 (7B) and checkpoint 400 (3.7B) \\
Precision & BF16 & BF16 with FP32 master weights \\
Parallelism & 16 GPUs, tensor parallel 8 & Tensor parallel 4 \\
\midrule
Shared & \multicolumn{2}{>{\raggedright\arraybackslash}p{\dimexpr0.81\textwidth-2\tabcolsep\relax}@{}}{Adam ($\beta_1{=}0.9$, $\beta_2{=}0.95$), weight decay 0.1, gradient clipping 1.0; maximum length 65,536 tokens (longer pairs dropped); 1\% held out; sequence parallelism, full activation recomputation, FlashAttention} \\
\bottomrule
\end{tabularx}
\end{table}

\subsection{GRPO Configuration}
\label{app:petro_drgrpo}

GRPO starts from each DPO checkpoint and uses the reward of Eq.~\ref{eq:grpo_reward}. The judge is a frozen Qwen3.5-27B (thinking disabled, temperature 0), separate from the GPT-5 evaluator, and sees the question, the reference final answer, and the visible candidate answer; hidden reasoning and the long source context are excluded.  All three backbones train on the same 2,815
QA pairs, which use DFS-formatted Petrophys contexts built exactly as for
WellLogBench, from wells outside the benchmark; GPT-5.6 Luna (high) wrote
their reference answers.  For multi-well and
cross-formation questions, each training prompt covers a single well or
formation and its reference is a self-contained single-unit analysis, so GRPO
rewards the Stage-1 analyses; the Stage-2 synthesis is performed at
inference.

\paragraph{Coverage term.} The judge estimates the fraction of required
ground-truth answer segments that the candidate answer covers.  $C_i$ turns
this fraction into a reward term with three simple rules.  (i) An answer that
covers at least 90\% of the required segments receives $C_i=1$, so it is not
penalized for small omissions; this tolerance absorbs paraphrasing and the
judge's own uncertainty when matching segments.  (ii) Below 90\%, $C_i=\min(0.98,\ 0.15+0.95\times\mathrm{coverage})$, so partially complete answers remain distinguishable within a group; the offset of 0.15 keeps a weak but non-zero learning signal for answers that cover very little. (iii) The cap of 0.98 keeps an incomplete answer below a complete one with the same judge score.  Because the reward takes the
minimum of the three terms, $C_i$ acts only as a ceiling: it can lower the
reward of an answer that omits required content but never raise it above the
judge score.

\paragraph{Response guard.} $G_i=1$ unless a deterministic check fails; if
several fail, the lowest cap applies.  Caps are ordered by severity: answers
that are unusable receive little or no reward, while answers that are usable
but badly formatted keep part of their score.  The caps are 0 for an empty answer;
0.08 for a missing answer boundary; 0.15 for trailing planning, repetition, or garbled chat text; 0.20 for visible planning or reasoning about the task; 0.35 for echoed prompt or template text; 0.40 for truncation or output serialized as code or data; and 0.55 for multiple answer boundaries or non-metric depth
units.

\begin{figure}[!ht]
  \centering
  \includegraphics[width=\textwidth]{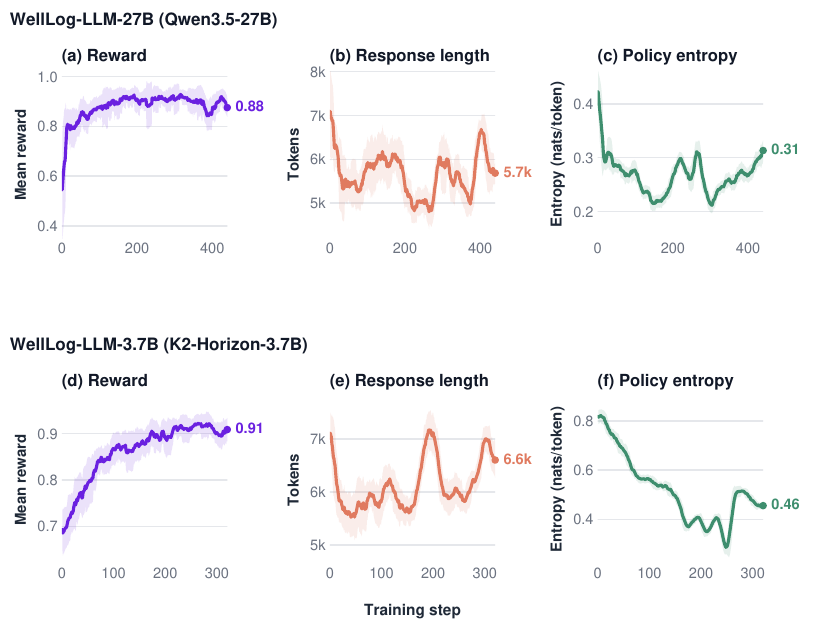}
  \caption{\textbf{GRPO training curves of WellLog-LLM-27B and WellLog-LLM-3.7B} up to their selected checkpoints (steps 440 and 320): mean reward per step, mean response length, and policy entropy per
  generated token.  Lines are 15-step centered means with $\pm1$ SD bands, labeled with their last value; the text compares means over the first and last 20 steps.  The 27B run
  samples at temperature 1.1 with top-$p$ 0.95 and the K2-Horizon runs at temperature 1.0 with
  top-$p$ 1.0, so entropy values are comparable only within a run.  Figure~\ref{fig:grpo_curves}
  shows WellLog-LLM-7B.}
  \label{fig:grpo_curves_other}
\end{figure}

\paragraph{Optimization.} Table~\ref{tab:grpo_config} lists the three runs. Each step applies one update of Eq.~\ref{eq:grpo_objective}, with no critic, KL term, or entropy bonus. The runs differ mainly in batch shape.  The 27B run samples four answers for each of four prompts per
step, whereas the two K2-Horizon runs sample eight answers for each of 16
prompts per step, with a higher learning rate and a longer response budget.
Figures~\ref{fig:grpo_curves} and~\ref{fig:grpo_curves_other} show the three runs. From the first 20 steps to the last 20, the K2-Horizon-7B run's mean reward rises from 0.78 to 0.90, its mean response (including hidden reasoning) shortens from about 6,670 to 5,590 tokens, and its policy entropy falls from 0.66 to 0.42 nats per generated token. Over the same steps, the Qwen3.5-27B run's mean reward rises from
0.70 to 0.90, its mean response (including hidden reasoning) shortens from about 6,630 to 5,720 tokens, and
its policy entropy falls from 0.35 to 0.30 nats per generated token.  The
K2-Horizon-3.7B run's mean reward rises from 0.71 to 0.90, its mean response
lengthens from about 6,440 to 6,830 tokens, and its policy entropy falls from
0.81 to 0.46 nats per generated token.  We estimate entropy as the mean negative
log-likelihood of the sampled tokens under the trainer policy, because the
trainer's own entropy metric uses the aggregation of the loss and therefore scales with response length.

\paragraph{Numerical precision.} In GRPO the rollouts are sampled by an
inference engine (vLLM), whereas the gradient is computed by the trainer, and
the policy-gradient estimate assumes that both evaluate the same policy.  In
practice the two implementations assign slightly different probabilities to
the same tokens even with identical weights, so the update becomes silently
off-policy; this training--inference mismatch can destabilize RL fine-tuning
or make it collapse~\citep{yao2025offpolicy,liu2025speedkills}, and
\citet{qi2025fp16} trace it to the rounding error of BF16 arithmetic.  In our
runs, with BF16 updates the policy that vLLM samples from and the policy being
optimized drift apart.  We therefore keep the policy and reference weights and
the optimizer update in FP32, while vLLM samples the rollouts in BF16.
With FP32 updates, the logged per-token probability gap
between the trainer and vLLM stays small throughout training: its mean is
0.009, 0.004, and 0.005 for the 27B, 7B, and 3.7B runs, and the KL divergence
between the trainer and rollout policies stays below 0.008, so no
importance-sampling correction is applied.

\begin{table}[!ht]
\caption{\textbf{GRPO settings for the three backbones.}  All runs use the
reward in Eq.~\ref{eq:grpo_reward} and the same 2,815 training pairs.}
\label{tab:grpo_config}
\centering
\small
\setlength{\tabcolsep}{4pt}
\renewcommand{\arraystretch}{1.08}
\begin{tabularx}{\textwidth}{@{}>{\raggedright\arraybackslash}p{0.17\textwidth}>{\raggedright\arraybackslash}p{0.25\textwidth}>{\raggedright\arraybackslash}p{0.25\textwidth}L@{}}
\toprule
\textbf{Setting} & \textbf{Qwen3.5-27B} & \textbf{K2-Horizon-7B} & \textbf{K2-Horizon-3.7B} \\
\midrule
Input context & \multicolumn{3}{>{\raggedright\arraybackslash}p{\dimexpr0.83\textwidth-2\tabcolsep\relax}@{}}{The question with its DFS-formatted Petrophys context (the key paths chosen by DFS, Section~\ref{sec:dynamic_selection}), built exactly as for WellLogBench from wells outside the benchmark; cross-formation and multi-well prompts are Stage-1 prompts covering one formation or well; only the visible answer after \texttt{</think>} is rewarded} \\
Initialization & DPO checkpoint 424 & DPO checkpoint 300 & DPO checkpoint 400 \\
Steps & 440 & 200 & 320 \\
Prompts per step $\times$ rollouts & $4\times4$ (16 rollouts) & $16\times8$ (128 rollouts) & $16\times8$ (128 rollouts) \\
Prompts / rollouts seen & 1,760 / 7,040 & 3,200 / 25,600 & 5,120 / 40,960 \\
Learning rate & $10^{-6}$, constant, no warm-up & $2.4{\times}10^{-6}$, constant, no warm-up & $2.4{\times}10^{-6}$, constant, no warm-up \\
Rollout sampling & Temperature 1.1, top-$p$ 0.95 & Temperature 1.0, top-$p$ 1.0, high reasoning effort & As K2-Horizon-7B \\
Maximum response & 8,192 tokens & 10,240 tokens & 10,240 tokens \\
Sharding & FSDP (32-way shards) & FSDP over all 128 GPUs & FSDP over all 128 GPUs \\
\midrule
Shared & \multicolumn{3}{>{\raggedright\arraybackslash}p{\dimexpr0.83\textwidth-2\tabcolsep\relax}@{}}{Dr.~GRPO~\citep{liu2025r1zero}: no standard-deviation normalization, \texttt{seq-mean-token-sum-norm} loss; PPO clip $\epsilon_{\text{low}}{=}\epsilon_{\text{high}}{=}0.2$ with dual clip $c{=}3$; one epoch and one update per step; no KL loss or KL reward; entropy bonus 0; AdamW ($\beta{=}(0.9, 0.999)$, weight decay 0.01), gradient clipping 1.0; FP32 policy weights and optimizer update, BF16 vLLM rollouts; maximum prompt 57,344 tokens; vLLM rollouts with tensor parallelism 8; Ulysses sequence parallelism 8; 16 nodes with eight AMD MI210 GPUs each} \\
\bottomrule
\end{tabularx}
\end{table}

\subsection{GRCO Experience Refinement}
\label{app:petro_grco}

\begin{figure}[!ht]
  \centering
  \includegraphics[width=\textwidth]{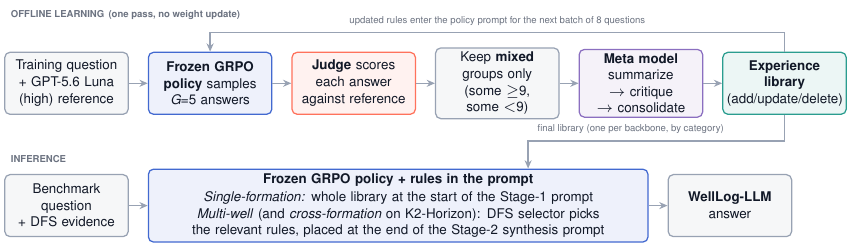}
  \caption{\textbf{GRCO learning loop and inference.}  \emph{Top:} offline
  learning; mixed groups are turned into library edits that condition the
  next batch.  \emph{Bottom:} inference, where the final library is added to
  the prompt of the unchanged policy.}
  \label{fig:grco_loop}
\end{figure}

GRCO adapts training-free GRPO~\citep{tfgrpo2025} to well-log
interpretation.  The GRPO weights stay frozen.  What is learned instead is
a library of natural-language \emph{experiences}: short, self-contained rules
that are placed in the policy prompt.  The two ingredients of GRPO carry over
directly.  The contrast between stronger and weaker answers to the same
question plays the role of the group-relative advantage, and an edit to the
library plays the role of a parameter update.
Figure~\ref{fig:grco_loop} shows the procedure, and
Table~\ref{tab:grco_config} lists every setting.

\begin{table}[!ht]
\caption{\textbf{GRCO settings} (one library per backbone, organized by question category; no
weight updates).}
\label{tab:grco_config}
\centering
\small
\setlength{\tabcolsep}{4pt}
\renewcommand{\arraystretch}{1.08}
\begin{tabularx}{\textwidth}{@{}>{\raggedright\arraybackslash}p{0.13\textwidth}L@{}}
\toprule
\textbf{Component} & \textbf{Setting} \\
\midrule
Policy & Frozen GRPO checkpoint of each backbone (27B: step 440; 7B: step 200; 3.7B: step 320); temperature 0.7; only the answer after \texttt{</think>} is scored \\
Data & 900 DFS-formatted prompts from wells outside WellLogBench (300 per reasoning level; cross-formation and multi-well prompts are Stage-1 prompts covering one formation or well); GPT-5.6 Luna (high) references \\
Judge, meta & Qwen3 235B A22B Inst.\ (temperature 0.1 / 0); reward = mean of six 1--10 criteria \\
Loop & One pass; 8 prompts per batch; $G{=}5$ answers per prompt; mixed groups at threshold 9.0 \\
Edits & ${\leq}1$ per learnable group; batch consolidated into ADD / UPDATE / DELETE / NONE \\
Library & ${\leq}100$ rules per category; one library per backbone, learned from its own rollouts; never truncated \\
Inference & Single-formation: whole library in the answer prompt; multi-well: up to 20 category rules chosen by the DFS selector (reused to select rules), appended to the Stage-2 synthesis prompt; cross-formation: the same for the two K2-Horizon variants, no rules for WellLog-LLM-27B \\
\bottomrule
\end{tabularx}
\end{table}

\paragraph{Design choices.}
Only \emph{mixed} groups, with at least one correct and one incorrect answer,
are used.  If all answers in a group are correct, or all are wrong, nothing
separates a good strategy from a poor one, just as a GRPO group with
identical rewards has zero advantage; the correctness threshold sits near the
typical training reward, so most groups split into stronger and weaker
answers.  Each learnable group may propose only one edit, which ties every
change to a single contrast, and a batch-level consolidation step merges or
resolves overlapping edits before the library changes.  The learning judge
differs from the benchmark evaluator, so the library is not fitted to the
evaluator's preferences (the two judges rank systems consistently;
Appendix~\ref{app:cross_judge}), and references come from the strongest
system on the leaderboard, giving a target above the policy's own level.

\paragraph{Three meta steps.}
The meta model first \emph{summarizes} each answer (approach, claims,
errors, strengths), then \emph{critiques} the group, comparing correct and
incorrect attempts with the reference and the current library and proposing
one new or revised rule, and finally \emph{consolidates} the batch's
proposals into add, update, or delete operations.  Rules must be
self-contained strategies rather than question-specific calculations.  The
prompts are in Appendix~\ref{app:grco_prompts}.

\paragraph{Using the library at inference.}
Rules are placed where the final interpretation is formed.
Single-formation questions receive the whole library before the interval
evidence, so the rule that corrects a wrong conclusion is always present.
For multi-well questions, the Stage-1 calls are unchanged, and a short list of
single-principle rules for the question's category, chosen from the library by
the DFS selector (at most 20), is appended to the end of the Stage-2 synthesis
prompt, keeping the comparison focused.  The two K2-Horizon variants add rules
to the cross-formation synthesis in the same way; WellLog-LLM-27B adds none there.  GRCO changes
cross-formation and multi-well scores much less than single-formation scores
(Table~\ref{tab:stage_transitions}).
Table~\ref{tab:grco_experience_examples} shows representative rules.

\phantomsection\label{app:grco_experience_examples}

\begin{table}[!ht]
\caption{\textbf{Representative experience-library rules} (abridged).
Entries are general guidance distilled from rollout contrasts on training
wells, not stored benchmark answers.}
\label{tab:grco_experience_examples}
\centering
\small
\setlength{\tabcolsep}{3pt}
\renewcommand{\arraystretch}{1.12}
\begin{tabularx}{\textwidth}{@{}p{0.20\textwidth}L@{}}
\toprule
\textbf{Experience family} & \textbf{Rule} \\
\midrule
Depth and units & Preserve stratigraphic order and prefer units attached to interval labels when global metadata conflicts. \\
Derived-log validity & Before using MHI, SW, FZI, or crossover flags, verify that required source logs and substitutions are valid. \\
Fluid typing & Combine neutron--density separation with RDEP and SW; treat a missing diagnostic as non-detection, not proof of absence. \\
Pay-zone reasoning & Prioritize depth-specific pay/movable-HC flags, then verify co-located VSH, PHIT, SW, and PERM evidence instead of relying on interval means. \\
Evidence discipline & Follow supplied computations when they conflict with generic heuristics, and distinguish data insufficiency from confirmed absence. \\
\bottomrule
\end{tabularx}
\end{table}
\FloatBarrier

\section{Supplementary Public-Split Results}
\label{app:fine_grained}

\subsection{Performance Slices for All Models}
\label{app:all_model_slices}

Figure~\ref{fig:slices_heatmap} in the main text shows these slices for 13 systems. Table~\ref{tab:all_model_slices} lists them for 19 systems, 16 external baselines and the three WellLog-LLM variants; the two K2-Horizon backbones appear in the lineage figures of Appendix~\ref{app:ablations}. Values are public-split Overall means.

\begin{table}[!ht]
\caption{\textbf{Public-split Overall by category, basin, and reasoning level} for 19 systems of Table~\ref{tab:overall_models}: 16 external baselines and the three WellLog-LLM variants. Best per column in \textbf{bold}; all three WellLog-LLM variants use DFS, all other systems full context.}
\label{tab:all_model_slices}
\centering
\footnotesize
\setlength{\tabcolsep}{1.9pt}
\renewcommand{\arraystretch}{1.0}
\begin{tabular*}{\textwidth}{@{\extracolsep{\fill}}lcccccccccccc@{}}
\toprule
 & \multicolumn{6}{c}{\textbf{Category}} & \multicolumn{3}{c}{\textbf{Basin}} & \multicolumn{3}{c@{}}{\textbf{Reasoning level}} \\
\cmidrule(lr){2-7}\cmidrule(lr){8-10}\cmidrule(l){11-13}
\textbf{Model} & Por. & Perm. & Sat. & Lith. & HC & Num. & COSTA & Danish & Geolink & Single & Cross & Multi \\
\midrule
GPT-5.6 Luna (high) & \textbf{71.0} & \textbf{73.2} & \textbf{72.3} & \textbf{73.5} & \textbf{73.4} & \textbf{66.1} & \textbf{73.9} & \textbf{70.8} & \textbf{71.1} & \textbf{68.3} & \textbf{71.8} & \textbf{74.5} \\%
DeepSeek V4.1 Flash & 65.5 & 70.0 & 67.7 & 66.5 & 70.1 & 63.5 & 69.0 & 66.5 & 66.9 & 64.4 & 67.3 & 69.8 \\%
Gemini 2.5 Pro & 63.7 & 70.3 & 65.6 & 65.3 & 65.2 & 64.1 & 64.8 & 67.3 & 66.0 & 66.9 & 66.8 & 64.2 \\%
Qwen3.8-27B & 66.2 & 67.0 & 67.4 & 65.6 & 65.7 & 61.6 & 66.1 & 66.1 & 65.5 & 63.3 & 66.4 & 67.1 \\%
Kimi-K2.6 & 63.9 & 66.1 & 66.0 & 63.3 & 67.0 & 63.2 & 64.7 & 65.6 & 65.0 & 65.3 & 64.6 & 65.1 \\%
Gemini 3.8 Flash (high) & 62.5 & 65.6 & 62.0 & 64.5 & 61.9 & 59.9 & 61.1 & 65.7 & 63.1 & 62.3 & 64.0 & 62.6 \\%
Gemma 4 31B IT & 59.9 & 63.5 & 60.0 & 58.9 & 60.1 & 58.0 & 60.9 & 60.9 & 59.7 & 60.9 & 60.7 & 59.3 \\%
Qwen3.5-27B & 56.9 & 61.9 & 58.4 & 57.1 & 57.5 & 55.8 & 61.3 & 59.3 & 56.5 & 57.2 & 57.1 & 59.5 \\%
Qwen3 235B A22B Inst. & 52.0 & 54.2 & 53.7 & 50.1 & 51.9 & 52.6 & 54.6 & 54.7 & 51.1 & 55.3 & 47.0 & 54.0 \\%
GPT-OSS-120B & 52.6 & 53.4 & 52.1 & 51.3 & 50.9 & 53.4 & 53.9 & 55.7 & 50.9 & 52.5 & 51.4 & 52.7 \\%
Qwen3 Next 80B A3B & 49.9 & 53.0 & 50.3 & 46.4 & 49.6 & 50.3 & 53.0 & 50.3 & 48.6 & 51.1 & 45.4 & 52.3 \\%
LLaMA-4 Scout & 45.5 & 48.5 & 47.4 & 44.8 & 47.2 & 49.2 & 47.2 & 49.3 & 46.6 & 46.3 & 47.6 & 47.3 \\%
Qwen3-8B & 45.3 & 46.4 & 45.8 & 46.2 & 46.4 & 46.5 & 45.9 & 49.2 & 45.5 & 46.7 & 44.9 & 46.5 \\%
LLaMA-3.3 70B Inst. & 40.2 & 44.5 & 40.7 & 41.5 & 39.5 & 43.4 & 44.4 & 43.9 & 40.0 & 40.5 & 41.8 & 42.4 \\%
Qwen2.5-7B Instruct & 34.1 & 41.3 & 36.5 & 37.0 & 35.0 & 36.5 & 36.7 & 40.8 & 36.1 & 37.1 & 35.5 & 37.6 \\%
LLaMA-3.1 8B Instruct & 31.4 & 32.7 & 30.4 & 32.2 & 29.8 & 30.5 & 33.9 & 32.7 & 29.8 & 31.0 & 29.3 & 32.8 \\%
\midrule
\rowcolor{mylightgray}WellLog-LLM-27B & 64.4 & 71.6 & 68.0 & 66.2 & 69.9 & 59.9 & 67.9 & 65.6 & 66.8 & 67.7 & 66.5 & 66.7 \\%
\rowcolor{mylightgray}WellLog-LLM-7B & 64.5 & 71.2 & 68.0 & 64.2 & 70.0 & 59.8 & 67.6 & 64.8 & 66.5 & 66.5 & 65.9 & 67.1 \\%
\rowcolor{mylightgray}WellLog-LLM-3.7B & 64.7 & 68.5 & 65.4 & 61.2 & 68.7 & 57.6 & 65.8 & 63.7 & 64.3 & 64.0 & 63.8 & 65.7\\
\bottomrule
\end{tabular*}
\end{table}
\subsection{Stage Patterns in the Three Lineages}
\label{app:ablations}

Table~\ref{tab:stage_progression} gives the rubric scores behind
Figure~\ref{fig:post_training}a (Section~\ref{sec:stage_attribution}).

\begin{table}[!ht]
\centering
\footnotesize
\setlength{\belowcaptionskip}{6pt}
\caption{\textbf{Stage attribution} (public split) for the three backbones; post-trained stages use DFS. $\Delta$: unrounded Overall change from the preceding stage. $^\dagger$An ablation for Qwen3.5-27B, not carried forward; DPO starts from the base model.}
\label{tab:stage_progression}
\setlength{\tabcolsep}{6pt}
\begin{tabular}{@{}l rrrrrr@{}}
\toprule
\textbf{Stage} & \textbf{RA} & \textbf{Trust} & \textbf{Style} & \textbf{RQ} & \textbf{Overall} & $\boldsymbol{\Delta}$ \\
\midrule
\multicolumn{7}{@{}l}{\textit{Qwen3.5-27B $\rightarrow$ WellLog-LLM-27B}} \\
Base (DFS) & 47.1 & 59.4 & 60.0 & 67.5 & 56.2 & --- \\
\quad + SFT$^\dagger$ & 47.5 & 46.9 & 51.9 & 61.8 & 51.1 & $-5.1$ \\
\quad + DPO & 56.3 & 62.6 & 64.1 & 72.0 & 62.2 & $+6.0$ \\
\quad + GRPO & 63.4 & 66.5 & 62.4 & 74.5 & 66.0 & $+3.8$ \\
\rowcolor{mylightgray}\quad + GRCO & 64.6 & 67.7 & 62.2 & 75.7 & 67.0 & $+0.9$ \\
\midrule
\multicolumn{7}{@{}l}{\textit{K2-Horizon-7B $\rightarrow$ WellLog-LLM-7B}} \\
Base (full context) & 53.2 & 60.3 & 55.8 & 66.8 & 57.9 & --- \\
\quad + DPO & 55.0 & 61.9 & 63.8 & 70.1 & 61.1 & $+3.3$ \\
\quad + GRPO & 64.7 & 66.2 & 59.3 & 74.1 & 65.8 & $+4.7$ \\
\rowcolor{mylightgray}\quad + GRCO & 65.3 & 67.4 & 59.5 & 75.3 & 66.6 & $+0.7$ \\
\midrule
\multicolumn{7}{@{}l}{\textit{K2-Horizon-3.7B $\rightarrow$ WellLog-LLM-3.7B}} \\
Base (full context) & 49.7 & 58.9 & 52.5 & 61.3 & 54.4 & --- \\
\quad + DPO & 52.8 & 59.8 & 62.9 & 67.5 & 59.2 & $+4.7$ \\
\quad + GRPO & 64.0 & 64.7 & 55.6 & 71.2 & 63.9 & $+4.7$ \\
\rowcolor{mylightgray}\quad + GRCO & 64.6 & 65.7 & 55.8 & 72.5 & 64.6 & $+0.7$ \\
\bottomrule
\end{tabular}
\end{table}

\begin{figure}[!ht]
  \centering
  \includegraphics[width=\textwidth]{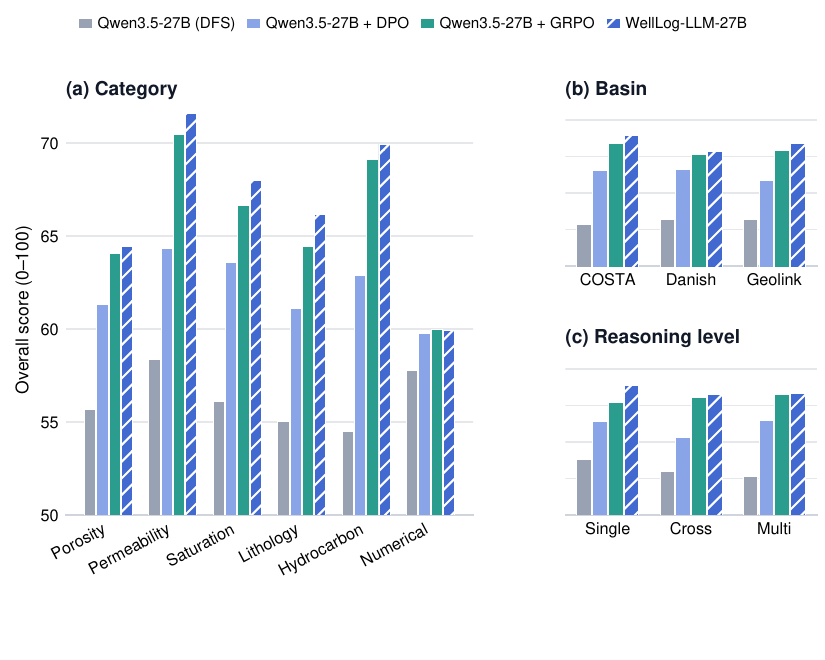}
  \caption{\textbf{Qwen3.5-27B lineage on public-split slices.}  Bars show
  question-deduplicated Overall by category, basin, and reasoning level.  All
  four checkpoints use DFS.  Hatched
  bars mark WellLog-LLM-27B.  All panels use the same 50--72 displayed
  range on the 0--100 metric.}
  \label{fig:appendix_stage_slices}
\end{figure}

\begin{figure}[!ht]
  \centering
  \includegraphics[width=\textwidth]{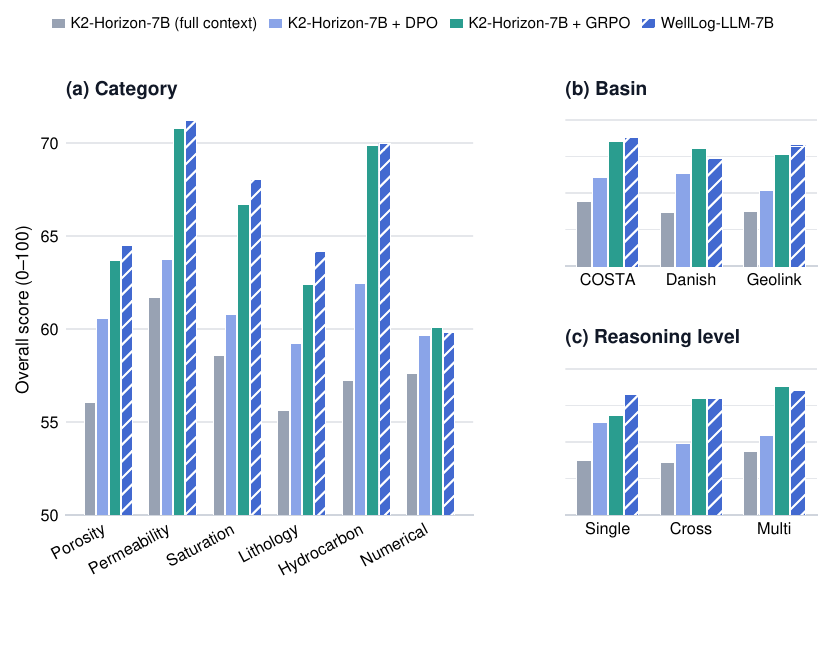}
  \caption{\textbf{K2-Horizon-7B lineage on public-split slices.}  Same layout
  and displayed range as Figure~\ref{fig:appendix_stage_slices}; hatched bars
  mark WellLog-LLM-7B.}
  \label{fig:appendix_stage_slices_k2h}
\end{figure}

\begin{figure}[!ht]
  \centering
  \includegraphics[width=\textwidth]{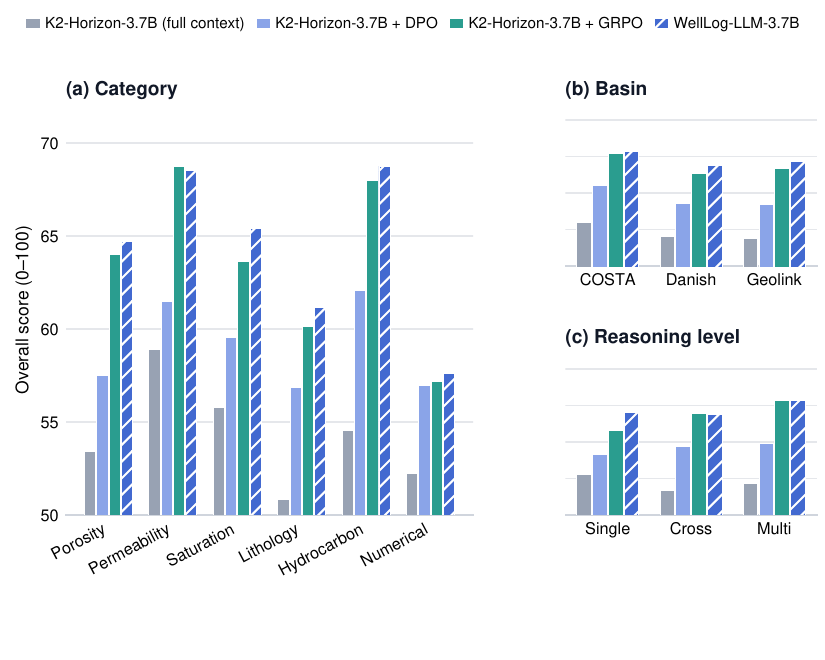}
  \caption{\textbf{K2-Horizon-3.7B lineage on public-split slices.}  Same layout
  and displayed range as Figure~\ref{fig:appendix_stage_slices}; hatched bars
  mark WellLog-LLM-3.7B.}
  \label{fig:appendix_stage_slices_k2h37}
\end{figure}

Figures~\ref{fig:appendix_stage_slices}, \ref{fig:appendix_stage_slices_k2h},
and~\ref{fig:appendix_stage_slices_k2h37} expand the three lineages across all six categories, three basins, and three
reasoning levels.  Table~\ref{tab:appendix_stage_scores} gives the four
aggregate rubric groups and the corresponding private Overall for the same
checkpoints.

\begin{table}[!ht]
\caption{\textbf{Lineage aggregates.}  Public component scores
and Overall are shown with private Overall. Post-trained rows use DFS, the Qwen3.5-27B backbone DFS, and the K2-Horizon backbones full context;
shading marks post-trained checkpoints.}
\label{tab:appendix_stage_scores}
\centering
\small
\setlength{\tabcolsep}{3.5pt}
\renewcommand{\arraystretch}{1.12}
\begin{tabular}{@{}lrrrrrr@{}}
\toprule
\textbf{Checkpoint} & \textbf{RA} & \textbf{Trust} & \textbf{Style} & \textbf{RQ} & \textbf{Pub.} & \textbf{Priv.} \\
\midrule
Qwen3.5-27B (DFS) & 47.1 & 59.4 & 60.0 & 67.5 & 56.2 & 56.5 \\%
\rowcolor{mylightgray}Qwen3.5-27B + DPO & 56.3 & 62.6 & 64.1 & 72.0 & 62.2 & 62.9 \\%
\rowcolor{mylightgray}Qwen3.5-27B + GRPO & 63.4 & 66.5 & 62.4 & 74.5 & 66.0 & 66.0 \\%
\rowcolor{mylightgray}WellLog-LLM-27B & 64.6 & 67.7 & 62.2 & 75.7 & 67.0 & 66.9\\
\midrule
K2-Horizon-7B (full context) & 53.2 & 60.3 & 55.8 & 66.8 & 57.9 & 56.6 \\%
\rowcolor{mylightgray}K2-Horizon-7B + DPO & 55.0 & 61.9 & 63.8 & 70.1 & 61.1 & 60.3 \\%
\rowcolor{mylightgray}K2-Horizon-7B + GRPO & 64.7 & 66.2 & 59.3 & 74.1 & 65.8 & 65.6 \\%
\rowcolor{mylightgray}WellLog-LLM-7B & 65.3 & 67.4 & 59.5 & 75.3 & 66.6 & 66.6\\
\midrule
K2-Horizon-3.7B (full context) & 49.7 & 58.9 & 52.5 & 61.3 & 54.4 & 54.0 \\%
\rowcolor{mylightgray}K2-Horizon-3.7B + DPO & 52.8 & 59.8 & 62.9 & 67.5 & 59.2 & 58.5 \\%
\rowcolor{mylightgray}K2-Horizon-3.7B + GRPO & 64.0 & 64.7 & 55.6 & 71.2 & 63.9 & 64.3 \\%
\rowcolor{mylightgray}WellLog-LLM-3.7B & 64.6 & 65.7 & 55.8 & 72.5 & 64.6 & 64.7\\
\bottomrule
\end{tabular}
\end{table}

The Qwen3.5-27B sequence is 56.2 $\rightarrow$ 62.2 $\rightarrow$ 66.0
$\rightarrow$ 67.0 on the public split and 56.5 $\rightarrow$ 62.9
$\rightarrow$ 66.0 $\rightarrow$ 66.9 on the private split; the K2-Horizon-7B
sequence is 57.9 $\rightarrow$ 61.1 $\rightarrow$ 65.8 $\rightarrow$ 66.6 and
56.6 $\rightarrow$ 60.3 $\rightarrow$ 65.6 $\rightarrow$ 66.6; and the
K2-Horizon-3.7B sequence is 54.4 $\rightarrow$ 59.2 $\rightarrow$ 63.9
$\rightarrow$ 64.6 and 54.0 $\rightarrow$ 58.5 $\rightarrow$ 64.3 $\rightarrow$
64.7.  All checkpoints use DFS, so the sequences reflect post-training rather
than a change of context.  The lineages divide the work differently.  For
Qwen3.5-27B, DPO gives the largest change in RA ($+9.2$), Style, and RQ, and
GRPO adds a further $+7.1$ RA and the largest Trust gain ($+3.8$) at a small
Style cost.  For K2-Horizon-7B, DPO mainly lifts Style ($+8.1$) and RQ, while
GRPO supplies most of the RA gain ($+9.8$) at a larger Style cost ($-4.5$).
K2-Horizon-3.7B follows the K2-Horizon-7B pattern: DPO mainly lifts Style
($+10.4$) and RQ ($+6.2$), while GRPO supplies most of the RA gain ($+11.2$)
at a Style cost ($-7.4$).  GRCO adds 0.5 to 1.3 points to RA,
Trust, and RQ in all three lineages and leaves Style nearly unchanged.

\paragraph{Paired item-level transitions.}  The stage table reports
aggregates over each checkpoint's own valid responses.
Table~\ref{tab:stage_transitions} instead pairs adjacent checkpoints on the
public items both answered, starting from the untuned backbones as in
Table~\ref{tab:stage_progression}.  All nine transitions remain positive on
shared items, with 95\% bootstrap intervals (10{,}000 resamples) above zero.
For Qwen3.5-27B the base-to-DPO step is the largest and most one-sided: more
than half of the items improve by at least five points and about one in ten
declines.  For K2-Horizon-7B, GRPO contributes more than DPO ($+4.7$ vs.\
$+3.3$), and about one item in four declines by five points or more at the
DPO step.  For K2-Horizon-3.7B, DPO and GRPO contribute about equally ($+4.8$ and $+4.7$),
and each improves about half of the items by at least five points.  GRCO is the smallest step in
every lineage and leaves 52--63\% of the items within five points, so its gain
is a net effect rather than a uniform improvement.  The gains also land on
different reasoning levels: GRPO helps Cross-Formation and Multi-Well items most
($+5.3$ and $+3.5$ for Qwen3.5-27B; $+6.1$ and $+6.7$ for K2-Horizon-7B;
$+4.6$ and $+6.0$ for K2-Horizon-3.7B), whereas GRCO helps Single-Formation items ($+2.3$, $+2.9$, and $+2.5$) and
moves Cross-Formation and Multi-Well items by less than 0.6 points
(Appendix~\ref{app:petro_grco}).
\begin{table}[!ht]
\caption{\textbf{Paired stage transitions on shared public items.} $\Delta$ is the mean per-item change in Overall (0--100) on the items both checkpoints answered, with a 95\% bootstrap interval; improved/flat/worse use a $\pm$5-point band. The last three columns give the mean change by reasoning level.}
\label{tab:stage_transitions}
\centering
\small
\setlength{\tabcolsep}{3pt}
\renewcommand{\arraystretch}{1.1}
\begin{tabular*}{\textwidth}{@{\extracolsep{\fill}}lccccccc@{}}
\toprule
 & & \multicolumn{3}{c}{\textbf{Items (\%)}} & \multicolumn{3}{c@{}}{\textbf{$\Delta$ by reasoning level}} \\
\cmidrule(lr){3-5}\cmidrule(l){6-8}
\textbf{Transition} & \textbf{$\Delta$ Overall [95\% CI]} & \textbf{Improved} & \textbf{Flat} & \textbf{Worse} & \textbf{Single} & \textbf{Cross} & \textbf{Multi} \\
\midrule
\multicolumn{8}{@{}l}{\itshape Qwen3.5-27B lineage} \\
Backbone $\rightarrow$ DPO & +6.1 [+5.3, +6.9] & 54.1 & 35.9 & 10.1 & +5.3 & +4.7 & +7.6 \\%
DPO $\rightarrow$ GRPO & +3.7 [+2.9, +4.6] & 44.4 & 35.8 & 19.8 & +2.5 & +5.3 & +3.5 \\%
GRPO $\rightarrow$ GRCO & +0.9 [+0.4, +1.5] & 21.7 & 63.2 & 15.2 & +2.3 & +0.4 & +0.2\\
\midrule
\multicolumn{8}{@{}l}{\itshape K2-Horizon-7B lineage} \\
Backbone $\rightarrow$ DPO & +3.3 [+2.4, +4.2] & 42.2 & 33.9 & 23.9 & +5.2 & +2.7 & +2.2 \\%
DPO $\rightarrow$ GRPO & +4.7 [+3.8, +5.6] & 51.5 & 31.0 & 17.5 & +0.9 & +6.1 & +6.7 \\%
GRPO $\rightarrow$ GRCO & +0.7 [+0.1, +1.3] & 27.7 & 52.6 & 19.7 & +2.9 & +0.0 & $-$0.5\\
\midrule
\multicolumn{8}{@{}l}{\itshape K2-Horizon-3.7B lineage} \\
Backbone $\rightarrow$ DPO & +4.8 [+4.0, +5.6] & 49.8 & 31.4 & 18.8 & +2.9 & +6.0 & +5.4 \\%
DPO $\rightarrow$ GRPO & +4.7 [+3.9, +5.5] & 49.3 & 35.0 & 15.7 & +3.2 & +4.6 & +6.0 \\%
GRPO $\rightarrow$ GRCO & +0.7 [+0.1, +1.4] & 26.2 & 51.9 & 22.0 & +2.5 & $-$0.1 & $-$0.0\\
\bottomrule
\end{tabular*}
\end{table}

\paragraph{Stage signatures by judge dimension.}
Tables~\ref{tab:stage_submetrics}, \ref{tab:stage_submetrics_k2h},
and~\ref{tab:stage_submetrics_k2h37} decompose the lineages into the judge's sub-metrics (0--10, higher is better).
In the Qwen lineage, DPO lifts almost every dimension, led by Coverage
($+1.01$), reference-grounded conclusions and petrophysical claims, and
Accuracy, while shortening answers by about a quarter; it barely changes
data-limitation handling.  GRPO's largest gain is data-limitation handling
($+0.98$), followed by reference-grounded claims and Accuracy, while
Precision, Clarity, and Conciseness dip slightly and answers lengthen again.
GRCO's changes are small, and its largest is again data-limitation handling
($+0.29$).  In the K2-Horizon-7B lineage, DPO acts mostly on form: Conciseness
($+1.20$), Precision, and Internal consistency rise, answers shrink by
about 45\%, and data-limitation handling falls ($-0.58$).  GRPO then
restores and extends the content dimensions, with data-limitation handling
($+1.09$), reference-grounded claims, Accuracy, Coverage, and conclusions
each rising by about 0.9 or more, while answers lengthen and Conciseness falls.
GRCO's largest gain is data-limitation handling ($+0.28$).  The
K2-Horizon-3.7B lineage follows the same pattern.  DPO acts mostly on form:
Clarity ($+1.10$), Conciseness, and Internal consistency rise, answers shrink
by about 40\%, and data-limitation handling falls ($-0.68$).  GRPO then lifts
the content dimensions, with reference-grounded claims ($+1.21$), conclusions,
data-limitation handling, Coverage, and Accuracy each rising by more than 1.0,
while answers lengthen and Conciseness falls; GRCO's largest gain is Internal
consistency ($+0.22$). In all three lineages, GRPO does most to separate missing evidence from negative findings, and GRCO adds to it.

\begin{table}[!ht]
\caption{\textbf{Judge sub-metric means across the Qwen3.5-27B lineage} (public split, 0--10). Columns give the DFS backbone, the change at each stage, and WellLog-LLM-27B; the largest gain per stage is in \textbf{bold}. $^{\dagger}$The judge's Hallucination score, where higher means fewer unsupported specifics.}
\label{tab:stage_submetrics}
\centering
\footnotesize
\setlength{\tabcolsep}{4pt}
\renewcommand{\arraystretch}{1.08}
\begin{tabular*}{\textwidth}{@{\extracolsep{\fill}}lccccc@{}}
\toprule
\textbf{Sub-metric} & \textbf{\makecell{Qwen3.5-27B\\(DFS)}} & \textbf{$\Delta$ DPO} & \textbf{$\Delta$ GRPO} & \textbf{$\Delta$ GRCO} & \textbf{WellLog-LLM-27B} \\
\midrule
Accuracy & 4.27 & +0.85 & +0.78 & +0.14 & 6.05 \\%
Coverage & 5.31 & \textbf{+1.01} & +0.53 & +0.07 & 6.92 \\%
Conclusion (ref.) & 5.32 & +0.89 & +0.63 & +0.17 & 7.01 \\%
Petro.\ claims (ref.) & 3.94 & +0.92 & +0.91 & +0.10 & 5.88 \\%
Precision & 3.80 & +0.37 & $-$0.24 & +0.08 & 4.01 \\%
Faithfulness & 3.19 & +0.47 & +0.41 & +0.14 & 4.21 \\%
Unsupported detail$^{\dagger}$ & 2.65 & +0.41 & +0.17 & +0.12 & 3.34 \\%
Data limitations (ref.) & 5.06 & +0.17 & \textbf{+0.98} & \textbf{+0.29} & 6.50 \\%
Log utilization (ref.) & 5.83 & +0.52 & +0.14 & +0.06 & 6.55 \\%
Internal consistency & 7.09 & +0.34 & +0.23 & +0.01 & 7.67 \\%
Clarity & 7.30 & +0.38 & $-$0.15 & +0.01 & 7.53 \\%
Conciseness & 2.99 & +0.38 & $-$0.50 & +0.02 & 2.90 \\%
Numerical accuracy & 9.68 & +0.13 & $-$0.00 & $-$0.01 & 9.80 \\%
\midrule
Median answer length (words) & 1,685 & $-$462 & +262 & +8 & 1,493\\
\bottomrule
\end{tabular*}
\end{table}

\begin{table}[!ht]
\caption{\textbf{Judge sub-metric means, K2-Horizon-7B lineage} (format of Table~\ref{tab:stage_submetrics}).}
\label{tab:stage_submetrics_k2h}
\centering
\footnotesize
\setlength{\tabcolsep}{4pt}
\renewcommand{\arraystretch}{1.08}
\begin{tabular*}{\textwidth}{@{\extracolsep{\fill}}lccccc@{}}
\toprule
\textbf{Sub-metric} & \textbf{\makecell{K2-Horizon-7B\\(full context)}} & \textbf{$\Delta$ DPO} & \textbf{$\Delta$ GRPO} & \textbf{$\Delta$ GRCO} & \textbf{WellLog-LLM-7B} \\
\midrule
Accuracy & 4.80 & +0.20 & +0.98 & +0.03 & 6.01 \\%
Coverage & 6.03 & +0.09 & +0.95 & +0.05 & 7.13 \\%
Conclusion (ref.) & 5.88 & +0.20 & +0.94 & +0.05 & 7.06 \\%
Petro.\ claims (ref.) & 4.58 & +0.20 & +1.04 & +0.08 & 5.91 \\%
Precision & 3.31 & +0.94 & $-$0.46 & +0.03 & 3.82 \\%
Faithfulness & 3.20 & +0.49 & +0.37 & +0.13 & 4.19 \\%
Unsupported detail$^{\dagger}$ & 2.49 & +0.51 & +0.19 & +0.12 & 3.32 \\%
Data limitations (ref.) & 5.67 & $-$0.58 & \textbf{+1.09} & \textbf{+0.28} & 6.46 \\%
Log utilization (ref.) & 5.52 & +0.66 & +0.20 & +0.10 & 6.47 \\%
Internal consistency & 6.50 & +0.69 & +0.05 & +0.12 & 7.35 \\%
Clarity & 7.01 & +0.57 & $-$0.12 & $-$0.01 & 7.45 \\%
Conciseness & 2.20 & \textbf{+1.20} & $-$0.93 & +0.05 & 2.51 \\%
Numerical accuracy & 9.73 & +0.11 & +0.04 & $-$0.03 & 9.85 \\%
\midrule
Median answer length (words) & 2,304 & $-$1,035 & +950 & $-$26 & 2,193\\
\bottomrule
\end{tabular*}
\end{table}

\begin{table}[!ht]
\caption{\textbf{Judge sub-metric means, K2-Horizon-3.7B lineage} (format of Table~\ref{tab:stage_submetrics}).}
\label{tab:stage_submetrics_k2h37}
\centering
\footnotesize
\setlength{\tabcolsep}{4pt}
\renewcommand{\arraystretch}{1.08}
\begin{tabular*}{\textwidth}{@{\extracolsep{\fill}}lccccc@{}}
\toprule
\textbf{Sub-metric} & \textbf{\makecell{K2-Horizon-3.7B\\(full context)}} & \textbf{$\Delta$ DPO} & \textbf{$\Delta$ GRPO} & \textbf{$\Delta$ GRCO} & \textbf{WellLog-LLM-3.7B} \\
\midrule
Accuracy & 4.45 & +0.35 & +1.05 & +0.05 & 5.89 \\%
Coverage & 5.68 & +0.20 & +1.09 & +0.06 & 7.02 \\%
Conclusion (ref.) & 5.55 & +0.26 & +1.13 & +0.06 & 7.00 \\%
Petro.\ claims (ref.) & 4.19 & +0.45 & \textbf{+1.21} & +0.06 & 5.92 \\%
Precision & 3.19 & +0.86 & $-$0.70 & +0.10 & 3.45 \\%
Faithfulness & 2.97 & +0.52 & +0.37 & +0.19 & 4.05 \\%
Unsupported detail$^{\dagger}$ & 2.30 & +0.56 & +0.17 & +0.09 & 3.12 \\%
Data limitations (ref.) & 5.58 & $-$0.68 & +1.15 & +0.18 & 6.24 \\%
Log utilization (ref.) & 5.34 & +0.47 & +0.30 & +0.03 & 6.13 \\%
Internal consistency & 5.86 & +1.01 & $-$0.35 & \textbf{+0.22} & 6.75 \\%
Clarity & 6.37 & \textbf{+1.10} & $-$0.48 & +0.04 & 7.02 \\%
Conciseness & 2.19 & +1.08 & $-$1.19 & +0.11 & 2.20 \\%
Numerical accuracy & 9.69 & +0.04 & +0.12 & +0.01 & 9.86 \\%
\midrule
Median answer length (words) & 2,032 & $-$814 & +1,440 & +38 & 2,696\\
\bottomrule
\end{tabular*}
\end{table}

\paragraph{One question traced through the lineage.}
Table~\ref{tab:stage_trace} follows, among the public items, the item with the largest monotonic gain across the four Qwen3.5-27B checkpoints (96 items rise at every stage) and the item with the largest GRCO
regression.  In the traced item, the backbone, DPO, and GRPO all assert a
coarsening-upward sequence in the Hermod Mb., whereas the reference finds a
uniform clean sandstone whose lithology cannot support a grain-size trend;
only GRCO matches the reference.  The regression shows the cost of the
missing-evidence rule: GRCO declines to identify the Drake Fm.\ zones whose
resistivity ordering GRPO had reported correctly.  Figure~\ref{fig:trace_logs}
shows the logs behind the traced item.  In the K2-Horizon-7B lineage, 96 items rise at every stage; the largest monotonic
gain is a single-formation analysis of water saturation and bulk volume water (BVW) trends for
fluid contacts in the Skagerrak Fm.\ in 16/2-6
(33.7 $\rightarrow$ 37.8 $\rightarrow$ 61.8 $\rightarrow$ 74.6), and the
largest GRCO regression is a numerical permeability--porosity regression for
the Rotliegend in elna-1 (74.7 $\rightarrow$ 47.7).  In the K2-Horizon-3.7B
lineage, 110 items rise at every stage; the largest
monotonic gain is a cross-formation comparison of resistivity separation between
the Cromer Knoll and Skagerrak formations in ida-1 (37.0 $\rightarrow$ 75.6 $\rightarrow$ 79.2
$\rightarrow$ 82.7), and the largest GRCO regression is a single-formation
analysis of flow units and flow barriers from the permeability distribution of
the Heimdal Fm.\ in 15/9-17 (71.2 $\rightarrow$ 41.0).

\begin{table}[!ht]
\centering
\begin{minipage}[t]{0.64\textwidth}
\vspace{0pt}
\caption{\textbf{Stage-by-stage qualitative trace.} Overall (0--100) per checkpoint; notes paraphrase the released GPT-5 judge explanations. Items are chosen by fixed rules.}
\label{tab:stage_trace}
\footnotesize
\setlength{\tabcolsep}{3pt}
\renewcommand{\arraystretch}{1.05}
\begin{tabularx}{\linewidth}{@{}l>{\centering\arraybackslash}p{0.12\linewidth}L@{}}
\toprule
\textbf{Stage} & \textbf{Overall} & \textbf{Judge-noted behavior} \\
\midrule
\csname @@input\endcsname charts/appendix_stage_trace.tex \\
\bottomrule
\end{tabularx}
\end{minipage}\hfill
\begin{minipage}[t]{0.33\textwidth}
\vspace{0pt}
\centering
\includegraphics[width=\linewidth]{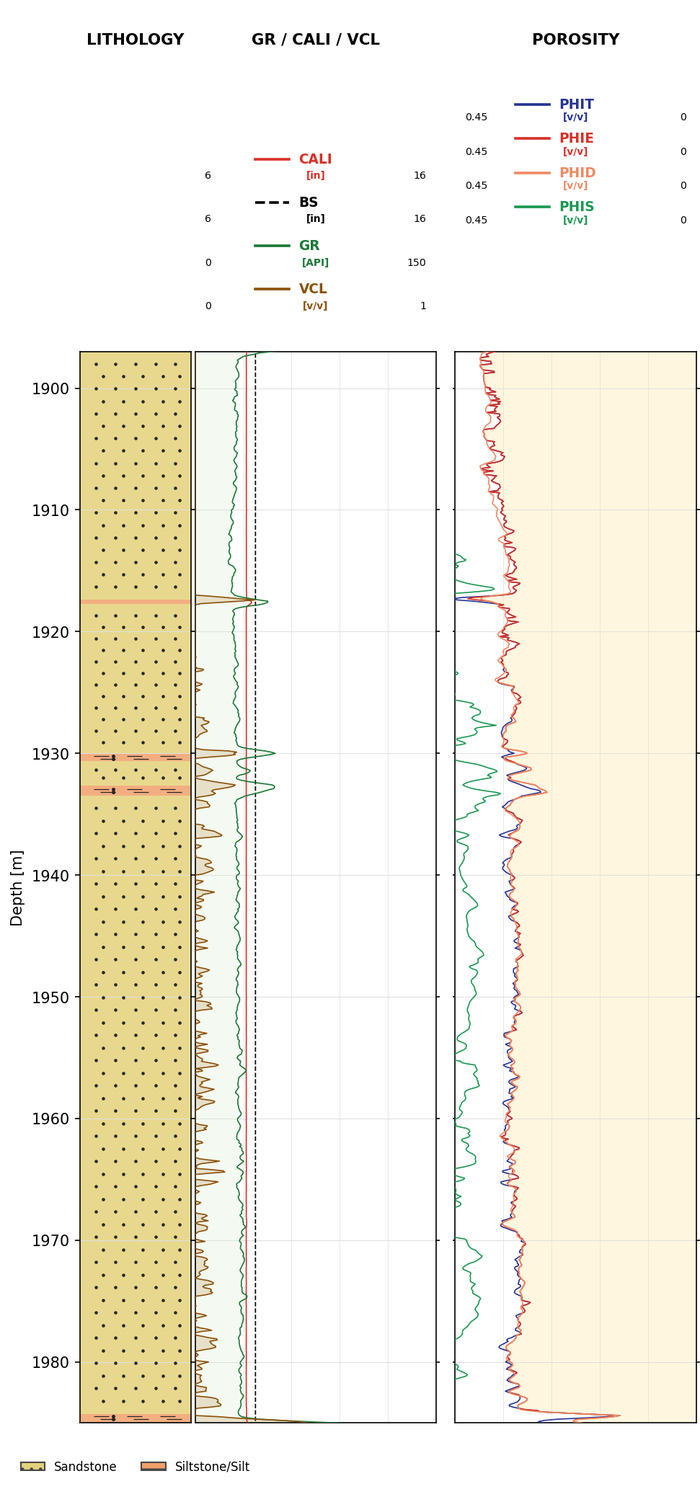}
\captionof{figure}{\textbf{Logs for the traced question} of Table~\ref{tab:stage_trace}: Hermod Mb., 25/11-19~S, 1897--1985\,m.}
\label{fig:trace_logs}
\end{minipage}
\end{table}
\FloatBarrier
\subsection{Qualitative Response and Judge Analysis}
\label{app:qualitative_outputs}

\begin{figure}[!ht]
  \centering
  \includegraphics[width=0.92\textwidth]{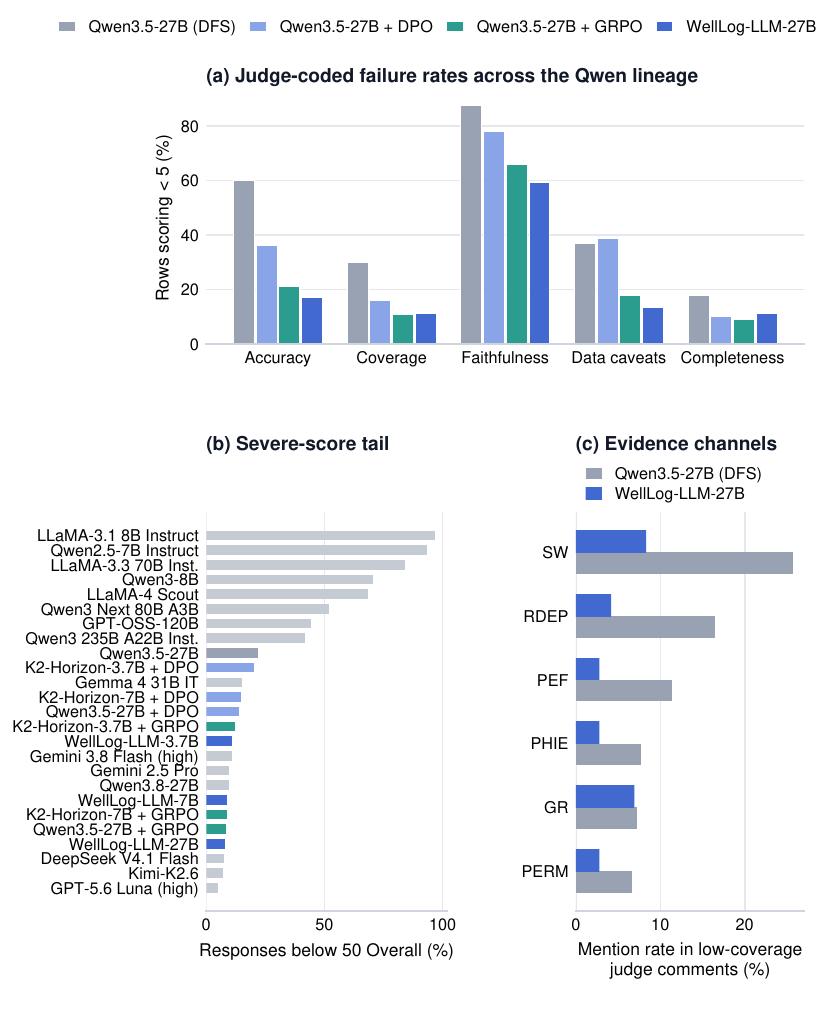}
  \caption{\textbf{Qualitative diagnostics from judge outputs} (public split).  (a) Fraction of Qwen-lineage responses below 5/10 on five
  reference-based judge fields.  (b) Fraction of responses below 50 Overall
  for 25 configurations (the 19 systems of Table~\ref{tab:all_model_slices} and the DPO and GRPO stages of the three lineages), sorted by rate; post-trained stages use the stage colors of panel (a).  (c) Exact log-mnemonic mentions in low-Coverage judge
  explanations for Qwen3.5-27B (DFS) and WellLog-LLM-27B.  Panels (a) and (c) use the DFS Qwen3.5-27B lineage.}
  \label{fig:appendix_qualitative_diagnostics}
\end{figure}

The public-split qualitative analysis uses candidate answers, ground truths,
17 primary-judge scores, 16 corresponding score explanations,
numerical-judge reasoning, and the four reported rubric aggregates after an
exact question-level join to the 646-question public split.  Private-split items
are excluded throughout.
Figure~\ref{fig:appendix_qualitative_diagnostics} summarizes three diagnostics computed directly from those fields; they describe judge outputs, and the examples in this section are chosen by fixed rules to illustrate behavior.  A ``failure'' is a judge
subscore below 5 on its native 0--10 scale.  The evidence-channel panel searches the free-text
Coverage explanations for exact log mnemonics among rows with Coverage below
5 and reports the six most frequent base-model mentions from a predefined set
of 11 common log channels.  All lineage checkpoints use DFS.

On the public split, the severe-score tail contracts from 27.8\% for the untuned Qwen3.5-27B (DFS)
backbone to 13.9\% after DPO, 8.4\% after GRPO, and 8.0\% with GRCO;
from 24.1\% for K2-Horizon-7B (full context) to 14.6\%, 8.7\%, and 8.8\%; and from
33.3\% for K2-Horizon-3.7B (full context) to 20.3\% after DPO, 12.1\% after GRPO, and 11.0\% with
GRCO.  Conversely, the share at or above 70 Overall rises from 8.5\% to 25.3\%,
39.5\%, and 44.6\% in the Qwen lineage, from 12.4\% to 20.3\%, 40.4\%, and
43.3\% in the K2-Horizon-7B lineage, and from 6.8\% to 15.2\%, 31.6\%, and 35.4\% in the
K2-Horizon-3.7B lineage.  In the Qwen lineage, Accuracy and
Faithfulness failure rates decline at every stage, while Coverage and
Completeness failures fall through GRPO and change little or rise slightly with GRCO.
Data-caveat failures barely move at DPO (36.9\% $\to$ 38.7\%) but fall
sharply at GRPO (17.6\%) and again with GRCO (13.3\%), consistent with the
data-limitation gains in Table~\ref{tab:stage_submetrics}.  Table~\ref{tab:appendix_qualitative_cases} gives one corrected answer at each reasoning level.

\begin{table}[!ht]
\caption{\textbf{Public qualitative evidence at the three reasoning levels.}
Each row is the highest-Overall valid WellLog-LLM-27B response within one public
reasoning level.  Scores are
Overall on the 0--100 scale for the untuned Qwen3.5-27B base with DFS and
WellLog-LLM-27B.  Summaries preserve both the corrected behavior and
residual limitations identified by the released GPT-5 judge explanations.
}
\label{tab:appendix_qualitative_cases}
\centering
\small
\setlength{\tabcolsep}{3pt}
\renewcommand{\arraystretch}{1.13}
\begin{tabularx}{\textwidth}{@{}>{\raggedright\arraybackslash}p{0.27\textwidth}>{\centering\arraybackslash}p{0.13\textwidth}L@{}}
\toprule
\textbf{Case} & \textbf{Base $\rightarrow$ final} & \textbf{Observed change} \\
\midrule
Single: Drake permeability model with flow units (34/10-35) & 76.7 $\rightarrow$ 88.1 & The final answer builds the Coates-Denoo permeability model, reports the reference statistics (about 390 mD, PHIE 0.121, VCL 0.574, SW 0.249), classifies the interval as Mega-Pores (FZI about 12.3) with the best quality at the base, and states that the model lacks core calibration and that 54.5\% bad hole affects porosity. The base answer reached the same conclusion but invented invasion and bad-hole sub-intervals and called RXO missing. The judge flags added SP, mineral, and RW details. \\%
Cross: lithology and mineralogy from Aasgard to Hordaland (16/2-6) & 49.3 $\rightarrow$ 86.5 & The final answer separates the Tor and Hod carbonates (low GR, high PEF; anhydrite in Tor, dolomite in Hod) from the clay-rich Sele and Hordaland seals, rates Aasgard as marginal, and describes the carbonate-to-clastic transition up-section. The base answer reversed this trend and denied the anhydrite and dolomite. The judge flags unreferenced SWIRR, Rw, and temperature details. \\%
Multi: Kharaib-2 porosity and pore systems, HW-24 vs. HW-29 & 60.0 $\rightarrow$ 89.3 & The final answer finds a thick, connected limestone reservoir with higher permeability in HW-29 and a more compartmentalized HW-24 that becomes wetter downward, and states that the pore types cannot be determined from these logs. The base answer reached the same ranking but used meters instead of feet and invented saturation and density values. The judge flags a few added details such as the fluid density.\\
\bottomrule
\end{tabularx}
\end{table}

\FloatBarrier
\subsection{Failure Modes Across Models}
\label{app:failure_modes}

Table~\ref{tab:failure_modes} extends the lineage diagnostics to the 19 systems of Table~\ref{tab:all_model_slices}; the failure rates of the two K2-Horizon backbones appear in Figure~\ref{fig:failure_slopes}.  A failure is a judge
sub-score below 5 on its native 0--10 scale: \emph{wrong conclusion}
(Conclusion by Reference), \emph{omission} (Coverage), \emph{unsupported detail}
(Hallucination), \emph{no caveats} (Data Limitations by Reference),
\emph{numeric error} (the separate numerical judge), \emph{log misuse} (Log
Utilization by Reference), \emph{inconsistent} (Internal Consistency), and
\emph{weak chain} (reference-free Petrophysics Chain of Thought); \emph{severe}
is Overall below 50.

\begin{table}[!ht]
\caption{\textbf{Judge-coded failure rates (\% of public-split responses)} for the 19 systems of Table~\ref{tab:all_model_slices}. Darker cells indicate higher rates. All three WellLog-LLM variants use DFS; all other systems use full context.}
\label{tab:failure_modes}
\centering
\footnotesize
\setlength{\tabcolsep}{2.2pt}
\renewcommand{\arraystretch}{1.1}
\begin{tabular*}{\textwidth}{@{\extracolsep{\fill}}lccccccccc@{}}
\toprule
\textbf{Model} & \textbf{Severe} & \textbf{\makecell{Wrong\\concl.}} & \textbf{Omission} & \textbf{\makecell{Unsupp.\\detail}} & \textbf{\makecell{No\\caveats}} & \textbf{\makecell{Numeric\\error}} & \textbf{\makecell{Log\\misuse}} & \textbf{\makecell{Incon-\\sistent}} & \textbf{\makecell{Weak\\chain}} \\
\midrule
GPT-5.6 Luna (high) & \cellcolor{red!2}5.0 & \cellcolor{red!5}12.7 & \cellcolor{red!3}9.0 & \cellcolor{red!28}73.2 & \cellcolor{red!4}10.5 & \cellcolor{red!0}0.3 & \cellcolor{red!3}8.4 & \cellcolor{red!0}0.2 & \cellcolor{red!0}0.3 \\%
DeepSeek V4.1 Flash & \cellcolor{red!3}7.4 & \cellcolor{red!6}15.9 & \cellcolor{red!4}9.4 & \cellcolor{red!33}88.1 & \cellcolor{red!5}13.0 & \cellcolor{red!0}0.2 & \cellcolor{red!4}9.6 & \cellcolor{red!1}3.6 & \cellcolor{red!0}0.3 \\%
Gemini 2.5 Pro & \cellcolor{red!4}9.8 & \cellcolor{red!11}27.7 & \cellcolor{red!7}18.7 & \cellcolor{red!26}68.0 & \cellcolor{red!9}24.0 & \cellcolor{red!0}0.8 & \cellcolor{red!4}11.1 & \cellcolor{red!1}2.2 & \cellcolor{red!0}0.6 \\%
Qwen3.8-27B & \cellcolor{red!4}9.4 & \cellcolor{red!7}17.7 & \cellcolor{red!4}11.1 & \cellcolor{red!34}90.4 & \cellcolor{red!6}15.7 & \cellcolor{red!0}0.5 & \cellcolor{red!6}15.2 & \cellcolor{red!0}1.1 & \cellcolor{red!0}1.1 \\%
Kimi-K2.6 & \cellcolor{red!3}7.1 & \cellcolor{red!8}21.8 & \cellcolor{red!5}12.2 & \cellcolor{red!34}89.2 & \cellcolor{red!7}19.5 & \cellcolor{red!0}0.3 & \cellcolor{red!4}9.6 & \cellcolor{red!2}4.8 & \cellcolor{red!0}0.3 \\%
Gemini 3.8 Flash (high) & \cellcolor{red!4}11.0 & \cellcolor{red!11}28.8 & \cellcolor{red!4}10.4 & \cellcolor{red!36}95.4 & \cellcolor{red!9}22.6 & \cellcolor{red!0}0.3 & \cellcolor{red!6}15.0 & \cellcolor{red!1}3.7 & \cellcolor{red!0}0.0 \\%
Gemma 4 31B IT & \cellcolor{red!6}15.3 & \cellcolor{red!12}32.2 & \cellcolor{red!10}26.2 & \cellcolor{red!34}90.1 & \cellcolor{red!11}28.3 & \cellcolor{red!0}0.2 & \cellcolor{red!6}15.0 & \cellcolor{red!3}7.1 & \cellcolor{red!1}2.2 \\%
Qwen3.5-27B & \cellcolor{red!8}21.7 & \cellcolor{red!13}35.5 & \cellcolor{red!9}24.2 & \cellcolor{red!36}95.8 & \cellcolor{red!11}30.1 & \cellcolor{red!0}0.6 & \cellcolor{red!6}16.3 & \cellcolor{red!3}8.2 & \cellcolor{red!1}2.5 \\%
Qwen3 235B A22B Inst. & \cellcolor{red!16}41.9 & \cellcolor{red!18}47.9 & \cellcolor{red!15}40.0 & \cellcolor{red!37}98.4 & \cellcolor{red!18}46.8 & \cellcolor{red!1}2.1 & \cellcolor{red!12}31.9 & \cellcolor{red!9}23.7 & \cellcolor{red!3}7.4 \\%
GPT-OSS-120B & \cellcolor{red!17}44.3 & \cellcolor{red!19}50.6 & \cellcolor{red!13}33.7 & \cellcolor{red!37}98.1 & \cellcolor{red!20}52.3 & \cellcolor{red!0}0.6 & \cellcolor{red!12}31.2 & \cellcolor{red!12}30.6 & \cellcolor{red!2}5.9 \\%
Qwen3 Next 80B A3B & \cellcolor{red!20}51.9 & \cellcolor{red!21}55.7 & \cellcolor{red!19}49.1 & \cellcolor{red!38}99.2 & \cellcolor{red!22}56.7 & \cellcolor{red!1}1.9 & \cellcolor{red!16}40.9 & \cellcolor{red!14}37.3 & \cellcolor{red!4}10.1 \\%
LLaMA-4 Scout & \cellcolor{red!26}68.3 & \cellcolor{red!29}75.1 & \cellcolor{red!33}85.6 & \cellcolor{red!35}92.3 & \cellcolor{red!31}80.8 & \cellcolor{red!1}2.9 & \cellcolor{red!24}63.0 & \cellcolor{red!10}25.5 & \cellcolor{red!17}44.6 \\%
Qwen3-8B & \cellcolor{red!27}70.4 & \cellcolor{red!23}61.3 & \cellcolor{red!24}61.9 & \cellcolor{red!38}99.4 & \cellcolor{red!27}70.7 & \cellcolor{red!0}0.8 & \cellcolor{red!22}57.9 & \cellcolor{red!23}61.0 & \cellcolor{red!9}24.9 \\%
LLaMA-3.3 70B Inst. & \cellcolor{red!32}83.9 & \cellcolor{red!34}89.5 & \cellcolor{red!36}94.9 & \cellcolor{red!36}94.4 & \cellcolor{red!29}75.4 & \cellcolor{red!5}12.7 & \cellcolor{red!26}68.7 & \cellcolor{red!9}24.0 & \cellcolor{red!23}61.3 \\%
Qwen2.5-7B Instruct & \cellcolor{red!35}93.2 & \cellcolor{red!33}86.7 & \cellcolor{red!35}91.8 & \cellcolor{red!38}99.5 & \cellcolor{red!35}91.6 & \cellcolor{red!2}6.0 & \cellcolor{red!29}76.3 & \cellcolor{red!29}76.2 & \cellcolor{red!28}73.8 \\%
LLaMA-3.1 8B Instruct & \cellcolor{red!37}96.9 & \cellcolor{red!36}95.0 & \cellcolor{red!37}98.3 & \cellcolor{red!38}98.9 & \cellcolor{red!36}93.7 & \cellcolor{red!7}18.6 & \cellcolor{red!34}88.2 & \cellcolor{red!22}58.5 & \cellcolor{red!35}92.3 \\%
\midrule
WellLog-LLM-27B & \cellcolor{red!3}8.0 & \cellcolor{red!7}18.0 & \cellcolor{red!4}11.1 & \cellcolor{red!32}84.4 & \cellcolor{red!5}13.3 & \cellcolor{red!0}0.3 & \cellcolor{red!4}10.2 & \cellcolor{red!2}4.5 & \cellcolor{red!0}0.5 \\%
WellLog-LLM-7B & \cellcolor{red!3}8.8 & \cellcolor{red!7}17.5 & \cellcolor{red!4}10.5 & \cellcolor{red!32}84.4 & \cellcolor{red!5}13.2 & \cellcolor{red!0}0.6 & \cellcolor{red!4}10.2 & \cellcolor{red!2}5.7 & \cellcolor{red!1}1.5 \\%
WellLog-LLM-3.7B & \cellcolor{red!4}11.0 & \cellcolor{red!6}16.1 & \cellcolor{red!5}13.0 & \cellcolor{red!34}89.5 & \cellcolor{red!7}18.0 & \cellcolor{red!0}0.3 & \cellcolor{red!5}13.9 & \cellcolor{red!5}13.2 & \cellcolor{red!1}1.7\\
\bottomrule
\end{tabular*}
\end{table}

On the public split, every failure mode rises with leaderboard position: across the 16 full-context systems, its rate has Spearman
$\rho{\geq}0.92$ with rank, except unsupported detail ($\rho{=}0.82$) and
numeric error ($\rho{=}0.81$).  Unsupported detail is frequent for every system (68--100\%) and is most informative as a relative measure.  Relative to their untuned backbones, the three variants cut wrong conclusions by 44--59\%
(WellLog-LLM-27B 43.4\% $\to$ 18.0\%; WellLog-LLM-7B 31.1\% $\to$ 17.5\%;
WellLog-LLM-3.7B 36.3\% $\to$ 16.1\%) and omissions by about half or more (30.1\% $\to$ 11.1\%;
21.6\% $\to$ 10.5\%; 25.7\% $\to$ 13.0\%), and reduce missing caveats
(36.9\% $\to$ 13.3\%; 27.0\% $\to$ 13.2\%; 27.8\% $\to$ 18.0\%) and log misuse
(20.8\% $\to$ 10.2\%; 27.6\% $\to$ 10.2\%; 29.5\% $\to$ 13.9\%).
WellLog-LLM-27B and -7B fail less often than Kimi-K2.6 and Gemini 2.5 Pro
on wrong conclusions, omissions, and missing caveats, and WellLog-LLM-3.7B
does on wrong conclusions and missing caveats; DeepSeek V4.1 Flash has rates
similar to the two larger variants (15.9\%, 9.4\%, and 13.0\%).  The remaining
gap to GPT-5.6 Luna (high) is concentrated in wrong conclusions (16.1--18.0\%
vs.\ 12.7\%) and missing caveats (13.2--18.0\% vs.\ 10.5\%).  Numeric errors
from the separate numerical judge are rare for the seven strongest systems ($\leq$0.8\%).

\paragraph{Where WellLog-LLM still fails.}  WellLog-LLM-27B has 52 severe
failures (8.0\% of 646 public items), concentrated in Single-Formation items
(14.1\%; Cross-Formation 5.4\%, Multi-Well 5.1\%), with Numerical \& QC the most
frequent category (23 of 52).  They are interpretive rather than arithmetic:
96.2\% carry a wrong-conclusion score and 96.2\% an omission score, whereas
3.8\% involve a numeric error and 19.2\% an internal inconsistency.
WellLog-LLM-7B has 57 (8.8\%; Single-Formation 14.1\%, Cross-Formation 7.1\%,
Multi-Well 5.8\%), most often in Numerical \& QC (24), Lithology (9), and Porosity (9); 91.2\%
carry a wrong-conclusion score, 80.7\% an omission score, 7.0\% a numeric
error, and 21.1\% an internal inconsistency.  WellLog-LLM-3.7B has 71
(11.0\%; Single-Formation 16.6\%, Cross-Formation 9.8\%, Multi-Well 7.4\%),
most often in Numerical \& QC (29) and Lithology (16); 91.5\% carry a
wrong-conclusion score, 91.5\% an omission score, 2.8\% a numeric error, and
36.6\% an internal inconsistency.

\subsection{Cross-Model Qualitative Contrasts}
\label{app:qualitative_contrasts}

\begin{table}[!ht]
\caption{\textbf{Cross-model qualitative contrasts on the public split.} Scores are Overall (0--100) for WellLog-LLM-27B / GPT-5.6 Luna (high) / mean of the 19 systems of Table~\ref{tab:all_model_slices}. Items are chosen by fixed rules.}
\label{tab:qualitative_contrasts}
\centering
\small
\setlength{\tabcolsep}{3pt}
\renewcommand{\arraystretch}{1.13}
\begin{tabularx}{\textwidth}{@{}>{\raggedright\arraybackslash}p{0.25\textwidth}>{\centering\arraybackslash}p{0.17\textwidth}L@{}}
\toprule
\textbf{Case} & \textbf{\makecell{WL-27B /\\Luna / mean}} & \textbf{Judge-noted difference} \\
\midrule
Largest WellLog-LLM-27B advantage over GPT-5.6 Luna (high). Single-formation: hydrocarbon-bearing zones in the Vestland Gp. (25/10-9) & 76.7 / 45.3 / 45.4 & WellLog-LLM-27B concludes, as the reference does, that the formation is predominantly water-bearing: the clean sandstone is wet, the low-SW shale responses are not pay, and there is no fluid contact. GPT-5.6 Luna (high) reports matching interval statistics but upgrades thin intervals to pay and names a gas target. The judge flags unreferenced pay flags and cutoffs in both answers. \\%
Largest WellLog-LLM-27B deficit. Multi-well: porosity and pore systems in the Kharaib-2 (HW-30, HW-32, HW-5, HW-7) & 60.0 / 96.0 / 59.3 & Both answers rank HW-30 and HW-32 highest, HW-7 intermediate, and HW-5 poorest, as the reference does. GPT-5.6 Luna (high) also states, as the reference does, that the logs cannot separate moldic, vuggy, or fracture porosity. WellLog-LLM-27B assigns pore types the reference says cannot be proven and adds pay flags, SW, and permeability values that are not in the reference. \\%
Hardest item (lowest mean over the 19 systems). Single-formation: Rwa percentiles by rock type in the Fensfjord Fm. (35/11-7) & 36.3 / 34.0 / 32.2 & The reference computes apparent water resistivity (Rwa) from RDEP and PHIE\_CC and reports P10/P50/P90 for each rock type (0.035/0.046/0.134\,ohm.m in sand). WellLog-LLM-27B and GPT-5.6 Luna (high) report none of these values.\\
\bottomrule
\end{tabularx}
\end{table}

Table~\ref{tab:qualitative_contrasts} compares WellLog-LLM-27B with the leaderboard
leader on three public items chosen by fixed rules: WellLog-LLM-27B's largest
advantage over GPT-5.6 Luna (high), its largest deficit, and the item with the
lowest mean Overall across the 19 systems of
Table~\ref{tab:all_model_slices}.  Summaries paraphrase the released
GPT-5 judge explanations.

\FloatBarrier

\section{Private Test Set Results}
\label{app:private_test}

The private split contains 429 questions disjoint from the 646-question
public split.  Table~\ref{tab:private_overall_models} uses the scoring and context conventions of Table~\ref{tab:overall_models}: external systems and the untuned Qwen backbone receive full context, and the post-trained rows, grouped at the bottom, use DFS. Unlike Table~\ref{tab:overall_models}, it also lists the DPO and GRPO stages and omits the two K2-Horizon backbones, whose private scores are in Table~\ref{tab:appendix_stage_scores}.

\begin{table}[!ht]
\caption{\textbf{Private-split structured-context performance} (0--100;
higher is better).  Overall $=0.4$ RA $+0.2$ Trust $+0.2$ Style $+0.2$ RQ.
Best values are bold; shaded stage rows use DFS.}
\label{tab:private_overall_models}
\centering
\footnotesize
\setlength{\tabcolsep}{3.8pt}
\renewcommand{\arraystretch}{1.0}
\begin{tabularx}{\textwidth}{@{}Lcrrrrr@{}}
\toprule
\textbf{Model} & \textbf{Params} & \textbf{RA} & \textbf{Trust} & \textbf{Style} & \textbf{RQ} & \textbf{Overall} \\
\midrule
GPT-5.6 Luna (high) & --- & \textbf{68.6} & \textbf{71.1} & 64.2 & \textbf{81.9} & \textbf{70.9} \\%
DeepSeek V4.1 Flash & 763B & 64.4 & 66.8 & 64.0 & 78.1 & 67.6 \\%
Gemini 2.5 Pro & --- & 56.9 & 68.0 & \textbf{73.7} & 75.2 & 66.1 \\%
Qwen3.8-27B & 27B & 61.5 & 65.0 & 59.7 & 76.5 & 64.8 \\%
Kimi-K2.6 & 1T & 60.3 & 65.8 & 65.6 & 76.2 & 65.7 \\%
GPT-5 & --- & 58.9 & 64.9 & 60.3 & 79.3 & 64.5 \\%
Gemini 3.8 Flash (high) & --- & 58.0 & 63.5 & 59.3 & 75.9 & 62.9 \\%
Gemma 4 31B IT & 31B & 51.2 & 62.5 & 66.3 & 69.3 & 60.1 \\%
Qwen3.5-27B & 27B & 50.7 & 60.8 & 61.3 & 67.6 & 58.2 \\%
Qwen3 235B A22B Inst. & 235B & 43.6 & 55.9 & 58.0 & 63.8 & 53.0 \\%
GPT-OSS-120B & 117B & 44.5 & 55.7 & 57.5 & 61.8 & 52.8 \\%
Qwen3 Next 80B A3B & 80B & 39.7 & 53.0 & 58.2 & 58.6 & 49.9 \\%
LLaMA-4 Scout & 109B & 34.9 & 49.1 & 63.6 & 50.7 & 46.7 \\%
Qwen3-8B & 8B & 36.8 & 50.5 & 53.0 & 50.4 & 45.5 \\%
LLaMA-3.3 70B Inst. & 70B & 26.4 & 44.4 & 58.8 & 46.0 & 40.4 \\%
Qwen2.5-7B Instruct & 7B & 27.1 & 40.7 & 48.5 & 40.5 & 36.8 \\%
LLaMA-3.1 8B Instruct & 8B & 20.3 & 35.4 & 43.8 & 34.4 & 30.9 \\%
\addlinespace[2pt]%
\rowcolor{mylightgray}Qwen3.5-27B + DPO & 27B & 57.2 & 62.8 & 64.4 & 72.8 & 62.9 \\%
\rowcolor{mylightgray}Qwen3.5-27B + GRPO & 27B & 63.6 & 66.6 & 61.7 & 74.5 & 66.0 \\%
\rowcolor{mylightgray}WellLog-LLM-27B & 27B & 64.4 & 68.2 & 61.6 & 75.6 & 66.9 \\%
\addlinespace[2pt]%
\rowcolor{mylightgray}K2-Horizon-7B + DPO & 7B & 54.0 & 61.5 & 63.3 & 68.9 & 60.3 \\%
\rowcolor{mylightgray}K2-Horizon-7B + GRPO & 7B & 64.1 & 66.2 & 58.9 & 74.5 & 65.6 \\%
\rowcolor{mylightgray}WellLog-LLM-7B & 7B & 65.3 & 67.5 & 59.5 & 75.3 & 66.6 \\%
\addlinespace[2pt]%
\rowcolor{mylightgray}K2-Horizon-3.7B + DPO & 3.7B & 51.8 & 59.9 & 62.8 & 66.4 & 58.5 \\%
\rowcolor{mylightgray}K2-Horizon-3.7B + GRPO & 3.7B & 64.3 & 65.7 & 55.7 & 71.7 & 64.3 \\%
\rowcolor{mylightgray}WellLog-LLM-3.7B & 3.7B & 64.3 & 66.6 & 55.7 & 72.5 & 64.7\\
\bottomrule
\end{tabularx}
\end{table}

\begin{figure}[!ht]
  \centering
  \includegraphics[width=\textwidth]{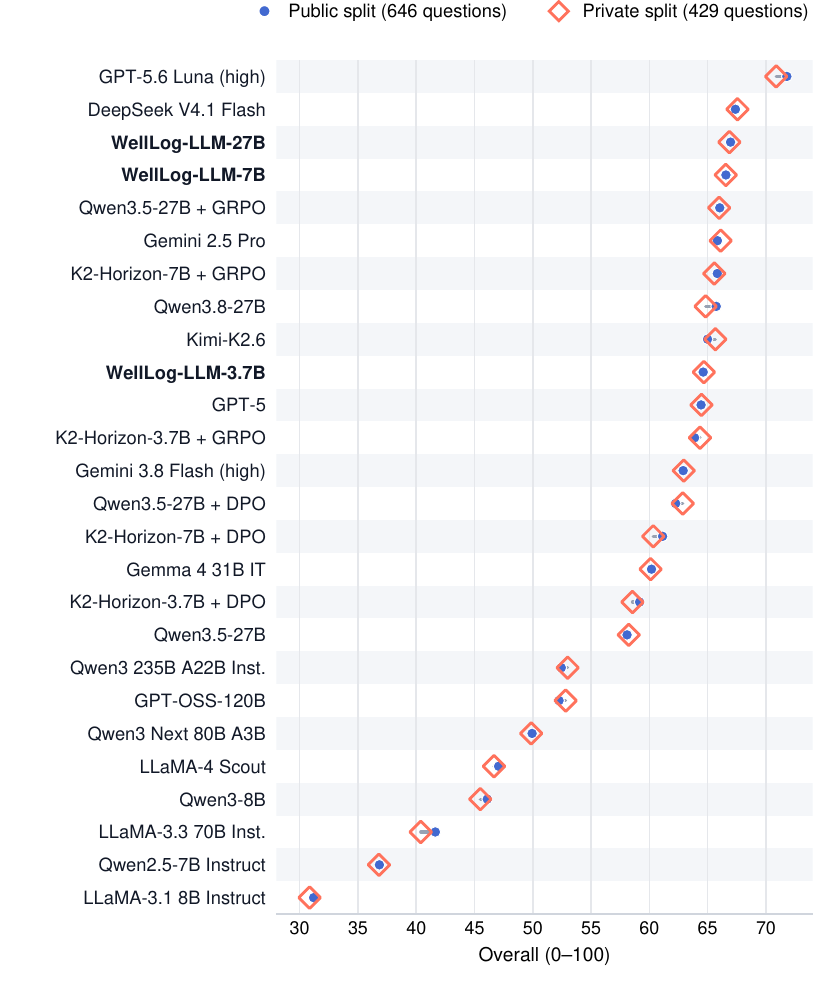}
  \caption{\textbf{Public/private stability of the structured-context configurations.} Each line connects the public and private Overall of the same configuration.}
  \label{fig:appendix_split_stability}
\end{figure}

Across the 26 configurations in Table~\ref{tab:private_overall_models} and Figure~\ref{fig:appendix_split_stability}, the
public-to-private mean absolute Overall change is 0.39 points, the maximum
absolute change is 1.25 points, and rank order is nearly identical
($\rho{=}0.997$).  The top three are unchanged: GPT-5.6 Luna (high) (70.9),
DeepSeek V4.1 Flash (67.6), and WellLog-LLM-27B (66.9, compared with 67.0
publicly).  WellLog-LLM-7B scores 66.6 on both splits.  Within the 64--67
cluster below it, Gemini 2.5 Pro (66.1)
moves above the Qwen3.5-27B GRPO stage, and
Kimi-K2.6 (65.7) above the K2-Horizon-7B GRPO stage and Qwen3.8-27B;
WellLog-LLM-3.7B scores 64.7 (64.6 publicly), and from there down the order is
unchanged.  The DPO stages score 62.9 (Qwen3.5-27B), 60.3
(K2-Horizon-7B), and 58.5 (K2-Horizon-3.7B).

\paragraph{Paired significance tests.}
Table~\ref{tab:paired_significance} tests the closest comparisons with a
paired bootstrap over questions: for each question both systems answered, we
take the difference in Overall and resample questions with replacement
(10,000 resamples) to obtain a 95\% interval for the mean difference.
Two systems are called on par when this interval includes zero.
WellLog-LLM-27B is on par with DeepSeek V4.1 Flash on both splits, whereas
WellLog-LLM-7B trails it by 0.8 points on the public split and by 1.0 points on
the private split.  On the public split, WellLog-LLM-27B leads Gemini 2.5 Pro,
Qwen3.8-27B, and Kimi-K2.6, and WellLog-LLM-7B leads Qwen3.8-27B and Kimi-K2.6
and is on par with Gemini 2.5 Pro.  On the private split,
WellLog-LLM-27B leads Qwen3.8-27B and Kimi-K2.6 and is on par with Gemini 2.5 Pro,
and WellLog-LLM-7B leads Qwen3.8-27B and is on par with Gemini 2.5 Pro and
Kimi-K2.6.  WellLog-LLM-3.7B is on par with Kimi-K2.6 on both splits.  The 27B and 7B variants are on par on both splits, and WellLog-LLM-7B leads the 3.7B variant.  On
Response Adequacy alone, WellLog-LLM-27B and -7B lead Gemini 2.5 Pro,
Qwen3.8-27B, and Kimi-K2.6 on both splits by 2.2 to 8.7 points, with every
interval excluding zero, and are on par with DeepSeek V4.1 Flash on both splits.

\begin{table}[!ht]
\caption{\textbf{Paired bootstrap comparisons} (Overall, 0--100).  $\Delta$: first minus
second system on shared questions, with a 95\% interval from 10,000 resamples;
better / worse: share of questions on which the first system scores higher / lower.}
\label{tab:paired_significance}
\centering
\footnotesize
\setlength{\tabcolsep}{5pt}
\renewcommand{\arraystretch}{0.96}
\begin{tabular}{@{}llrcc@{}}
\toprule
\textbf{Comparison} & \textbf{Split} & $\boldsymbol{\Delta}$ & \textbf{95\% interval} & \textbf{Better / worse (\%)} \\
\midrule
WellLog-LLM-27B vs.\ DeepSeek V4.1 Flash & Public  & $-0.42$ & $[-1.23,\,+0.36]$ & 47.5 / 52.0 \\
                                         & Private & $-0.66$ & $[-1.70,\,+0.38]$ & 47.7 / 52.1 \\
WellLog-LLM-27B vs.\ Gemini 2.5 Pro      & Public  & $+1.13$ & $[+0.22,\,+2.04]$ & 54.6 / 45.2 \\
                                         & Private & $+0.73$ & $[-0.38,\,+1.84]$ & 51.2 / 48.6 \\
WellLog-LLM-27B vs.\ Qwen3.8-27B         & Public  & $+1.38$ & $[+0.53,\,+2.22]$ & 54.8 / 44.3 \\
                                         & Private & $+2.24$ & $[+1.09,\,+3.39]$ & 58.8 / 41.0 \\
WellLog-LLM-27B vs.\ Kimi-K2.6           & Public  & $+1.98$ & $[+1.23,\,+2.71]$ & 58.2 / 41.6 \\
                                         & Private & $+1.24$ & $[+0.26,\,+2.22]$ & 56.3 / 43.7 \\
\midrule
WellLog-LLM-7B vs.\ DeepSeek V4.1 Flash  & Public  & $-0.82$ & $[-1.59,\,-0.05]$ & 47.2 / 52.5 \\
                                         & Private & $-1.00$ & $[-1.96,\,-0.03]$ & 47.6 / 52.2 \\
WellLog-LLM-7B vs.\ Gemini 2.5 Pro       & Public  & $+0.73$ & $[-0.20,\,+1.65]$ & 51.2 / 48.8 \\
                                         & Private & $+0.44$ & $[-0.72,\,+1.61]$ & 52.0 / 47.8 \\
WellLog-LLM-7B vs.\ Qwen3.8-27B          & Public  & $+1.01$ & $[+0.16,\,+1.86]$ & 53.8 / 46.2 \\
                                         & Private & $+2.12$ & $[+1.01,\,+3.26]$ & 60.1 / 39.4 \\
WellLog-LLM-7B vs.\ Kimi-K2.6            & Public  & $+1.58$ & $[+0.76,\,+2.37]$ & 57.4 / 42.6 \\
                                         & Private & $+0.89$ & $[-0.10,\,+1.90]$ & 53.8 / 45.9 \\
\midrule
WellLog-LLM-3.7B vs.\ Kimi-K2.6          & Public  & $-0.37$ & $[-1.21,\,+0.46]$ & 49.1 / 50.5 \\
                                         & Private & $-0.99$ & $[-2.06,\,+0.09]$ & 45.2 / 54.5 \\
\midrule
WellLog-LLM-27B vs.\ WellLog-LLM-7B      & Public  & $+0.40$ & $[-0.32,\,+1.14]$ & 51.9 / 47.4 \\
                                         & Private & $+0.28$ & $[-0.63,\,+1.22]$ & 50.5 / 49.1 \\
WellLog-LLM-7B vs.\ WellLog-LLM-3.7B     & Public  & $+1.95$ & $[+1.27,\,+2.63]$ & 59.8 / 40.2 \\
                                         & Private & $+1.88$ & $[+1.02,\,+2.74]$ & 61.1 / 38.5 \\
\bottomrule
\end{tabular}
\end{table}

\FloatBarrier

\section{Full-Benchmark Results}
\label{app:full_benchmark}

Table~\ref{tab:full_overall_models} reports all 1,075 questions, the public and
private splits together, with the rows and context settings of
Table~\ref{tab:overall_models}.  The systems rank in the same order as on the
public split, and every Overall score is within 0.5 points of its public value.
The paired bootstrap of Table~\ref{tab:paired_significance} gives the same
verdicts as on the public split.  WellLog-LLM-27B is on par with DeepSeek V4.1
Flash ($-0.51$, 95\% interval $[-1.14,\,+0.10]$) and significantly ahead of
Gemini 2.5 Pro ($+0.97$, $[+0.27,\,+1.67]$), with which WellLog-LLM-7B is on
par ($+0.61$, $[-0.09,\,+1.32]$).  Both are significantly ahead of Kimi-K2.6
($+1.68$, $[+1.09,\,+2.28]$ and $+1.30$, $[+0.67,\,+1.93]$), and
WellLog-LLM-3.7B is on par with it ($-0.62$, $[-1.30,\,+0.04]$).

\begin{table}[!ht]
\caption{\textbf{WellLogBench full-benchmark results}: all 1,075 questions
(0--100).  Rows, context settings, and rubrics as in
Table~\ref{tab:overall_models}.  \textit{Best per column in \textbf{bold},
second best \underline{underlined}.}}
\label{tab:full_overall_models}
\centering
\begingroup
\footnotesize
\setlength{\tabcolsep}{3.8pt}
\renewcommand{\arraystretch}{1.0}
\begin{tabularx}{\textwidth}{Lccrrrrr}
\toprule
\textbf{Model} & \textbf{Params} & \textbf{Ctx.} & \textbf{RA} & \textbf{Trust} & \textbf{Style} & \textbf{RQ} & \textbf{Overall}\\
\midrule
\rowcolor{closedband}\multicolumn{8}{l}{\textit{\textbf{Closed-source}}} \\
GPT-5.6 Luna (high) & --- & Full & \textbf{69.5} & \textbf{71.3} & 64.5 & \textbf{82.4} & \textbf{71.4} \\%
Gemini 2.5 Pro & --- & Full & 56.7 & 67.4 & \textbf{73.9} & 75.0 & 65.9 \\%
GPT-5 & --- & Full & 59.0 & 65.0 & 60.4 & \underline{78.7} & 64.4 \\%
Gemini 3.8 Flash (high) & --- & Full & 58.1 & 63.4 & 59.3 & 75.8 & 62.9 \\%
\midrule%
\rowcolor{openband}\multicolumn{8}{l}{\textit{\textbf{Open-weight}}} \\%
DeepSeek V4.1 Flash & 763B & Full & 64.4 & 66.7 & 63.8 & 77.9 & \underline{67.4} \\%
Qwen3.8-27B & 27B & Full & 62.2 & 65.4 & 60.1 & 77.0 & 65.4 \\%
Kimi-K2.6 & 1T & Full & 59.9 & 65.4 & 65.5 & 75.6 & 65.3 \\%
Gemma 4 31B IT & 31B & Full & 51.5 & 62.2 & \underline{66.5} & 69.2 & 60.1 \\%
Qwen3.5-27B & 27B & Full & 50.7 & 60.6 & 61.1 & 67.5 & 58.1 \\%
K2-Horizon-7B & 7B & Full & 52.7 & 60.2 & 55.3 & 66.0 & 57.4 \\%
K2-Horizon-3.7B & 3.7B & Full & 49.3 & 59.0 & 52.4 & 61.3 & 54.2 \\%
Qwen3 235B A22B Inst. & 235B & Full & 43.2 & 55.7 & 57.8 & 63.3 & 52.7 \\%
GPT-OSS-120B & 117B & Full & 43.9 & 55.7 & 57.4 & 61.5 & 52.5 \\%
Qwen3 Next 80B A3B & 80B & Full & 39.9 & 53.1 & 58.4 & 58.3 & 49.9 \\%
LLaMA-4 Scout & 109B & Full & 35.3 & 49.1 & 63.7 & 51.1 & 46.9 \\%
Qwen3-8B & 8B & Full & 37.3 & 50.5 & 53.5 & 50.8 & 45.9 \\%
LLaMA-3.3 70B Inst. & 70B & Full & 27.4 & 45.0 & 59.6 & 46.3 & 41.1 \\%
Qwen2.5-7B Instruct & 7B & Full & 27.2 & 41.1 & 48.5 & 40.2 & 36.8 \\%
LLaMA-3.1 8B Instruct & 8B & Full & 20.6 & 35.7 & 43.8 & 34.6 & 31.1 \\%
\midrule%
\rowcolor{mylightgray}WellLog-LLM-27B (Qwen3.5-27B) & 27B & DFS & 64.6 & \underline{67.9} & 62.0 & 75.7 & 66.9 \\%
\rowcolor{mylightgray}WellLog-LLM-7B (K2-Horizon-7B) & 7B & DFS & \underline{65.3} & 67.4 & 59.5 & 75.3 & 66.6 \\%
\rowcolor{mylightgray}WellLog-LLM-3.7B (K2-Horizon-3.7B) & 3.7B & DFS & 64.5 & 66.1 & 55.7 & 72.5 & 64.6%
\\
\bottomrule
\end{tabularx}
\endgroup
\end{table}

\FloatBarrier

\section{Modality Definitions}
\label{app:modality_reference}
\begin{figure}[!ht]
    \centering
    \includegraphics[width=\columnwidth]{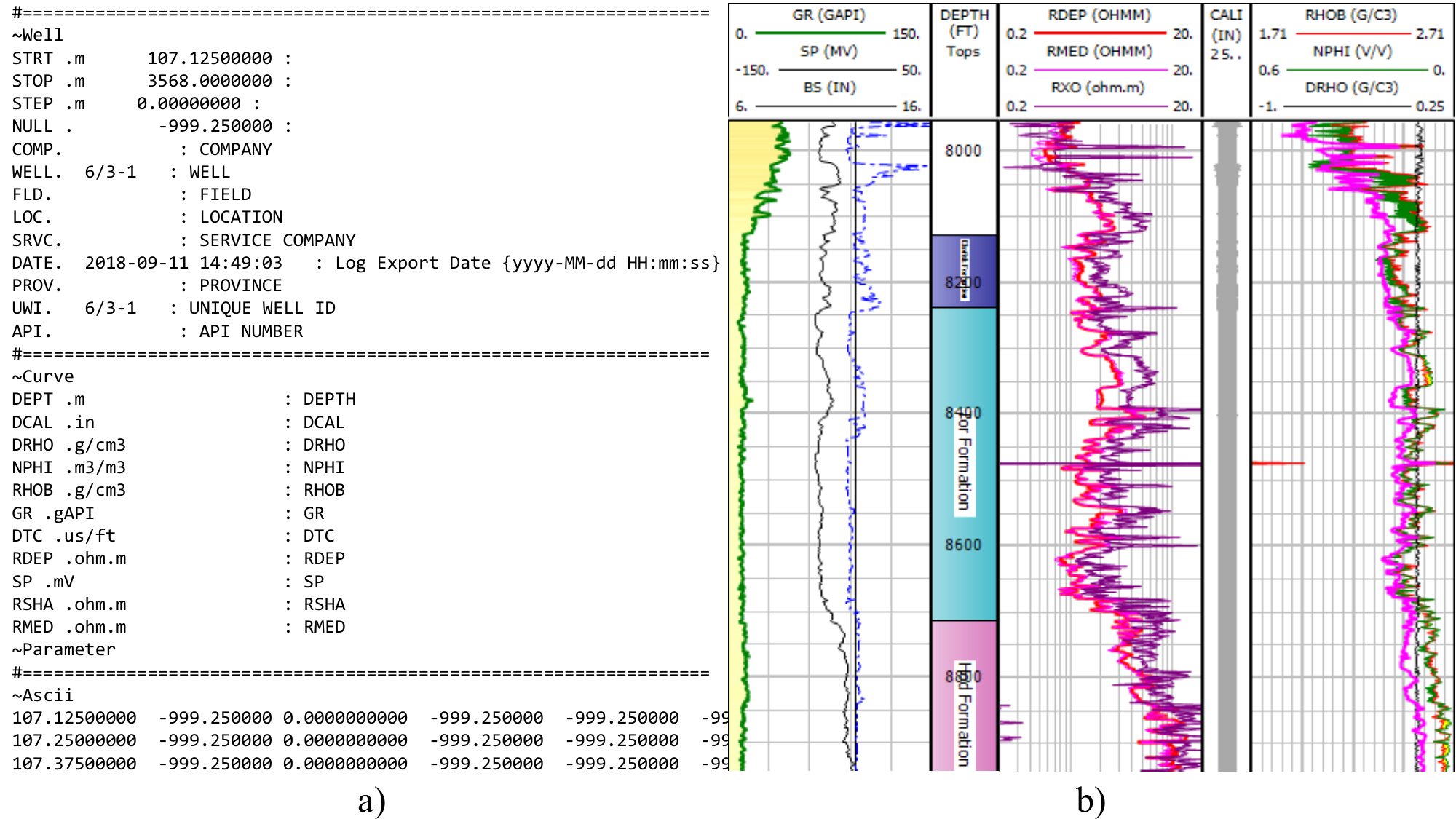}
    \caption{\textbf{Well-log data formats.} (a) LAS file structure showing header sections and depth-indexed ASCII data section; (b) CPI display for a well showing a multi-track layout across the 8000--8950~ft depth interval with three formation boundaries.}
    \label{fig:modality}
\end{figure}
LAS (Log ASCII Standard) files (Figure \ref{fig:modality}-a) are the industry-standard format for digital well log storage, consisting of structured header sections followed by an ASCII (American Standard Code for Information Interchange) Log Data section containing space-delimited numerical measurements that describe depth-indexed petrophysical properties across thousands of meters, recorded every 0.125--0.15 m, resulting in tens of thousands of rows with many curves per well (millions of individual values, exceeding 2 million tokens). This scale far surpasses current LLM context windows and lacks inherent structure for interval-based reasoning, lithology boundaries, or derived interpretations.

\begin{figure}[!ht]
    \centering
    \includegraphics[width=0.66\columnwidth]{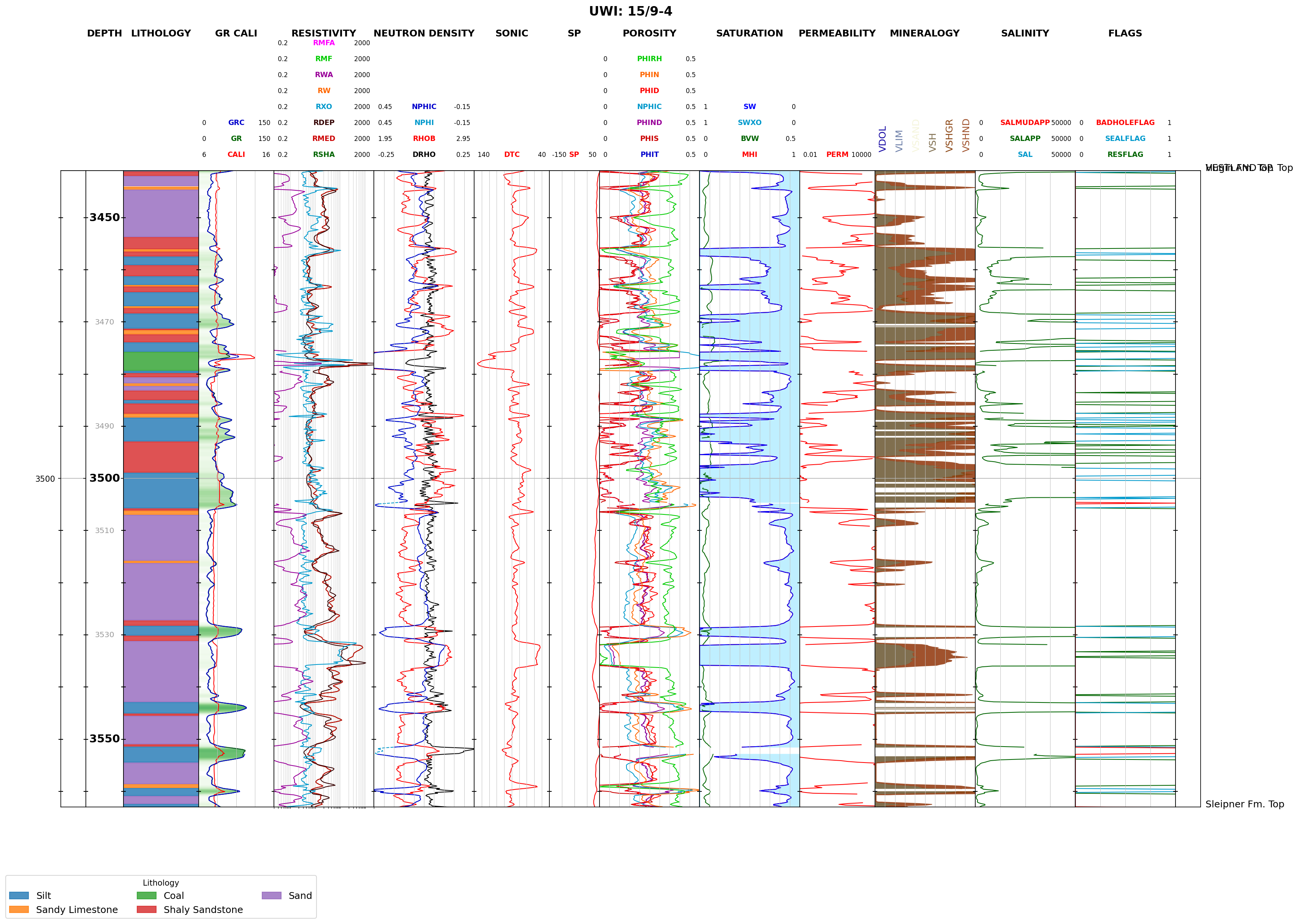}
    \caption{\textbf{Standardized well-log visualization layout.}  The full-resolution auxiliary-evaluation plots contain 10--15 aligned tracks for raw logs, derived properties, interpretation flags, and lithology.  }
    \label{fig:processed}
\end{figure}

Well-log displays such as Computer Processed Interpretation (CPI) panels (Figure \ref{fig:modality}-b) show many vertical tracks side by side over thousands of meters, one per property or derived parameter (water saturation, clay volume, pay flags, etc.), plus color-coded lithology bars. Interpreting them means reading curve values at specific depths against fine linear or logarithmic scales, spotting diagnostic patterns and trends, correlating features across curves at the same depth, and combining the evidence to pick formation boundaries and hydrocarbon zones.

Figure~\ref{fig:processed} gives a page-scale overview of the standardized multi-track layout used in the auxiliary evaluation.  Each released full-resolution plot spans one formation and preserves raw measurements, derived petrophysical properties, interpretation flags, lithology bars, and depth alignment.

\section{Visual and Multimodal Study}
\label{app:vlm_analysis}

Section~\ref{sec:text_only_eval} argues that structured context is what makes
well-log reasoning tractable.  This appendix tests that claim with
vision-language models (VLMs).  Six VLMs, including \mbox{Qwen3-VL-235B-A22B}~\citep{alibaba2025qwen3vl}, answer WellLogBench questions
in two input settings: \emph{text + plot}, where the model receives the
Petrophys structured context together with the rendered multi-track well-log
plot of Figure~\ref{fig:processed} (Appendix~\ref{app:modality_reference}),
and \emph{plot only}, where it receives the plot image alone.  Both settings use
the rubric and judges of Section~\ref{sec:eval_metrics}.  The study is scored
separately from the main leaderboard, so its numbers are compared with one
another rather than with Table~\ref{tab:overall_models}.

\begin{table}[!ht]
\caption{\textbf{Text + plot versus plot-only performance} (0--100).
Overall $=0.4\,\mathrm{RA}+0.2\,\mathrm{Trust}+0.2\,\mathrm{Style}+0.2\,\mathrm{RQ}$;
$\Delta$ is plot-only minus text + plot Overall, with darker cells marking
larger losses.  \textit{The best result per column is in \textbf{bold} and the
second best is \underline{underlined}.}}
\label{tab:vlm_modality}
\centering
\footnotesize
\setlength{\tabcolsep}{2.6pt}
\renewcommand{\arraystretch}{1.12}
\begin{tabular*}{\textwidth}{@{\extracolsep{\fill}}lccccccccccc@{}}
\toprule
 & \multicolumn{5}{c}{\textbf{Text + plot}} & \multicolumn{5}{c}{\textbf{Plot only}} & \\
\cmidrule(lr){2-6}\cmidrule(lr){7-11}
\textbf{Model} & RA & Trust & Style & RQ & \textbf{Overall} & RA & Trust & Style & RQ & \textbf{Overall} & $\boldsymbol{\Delta}$ \\
\midrule
Gemini 2.5 Pro & \underline{56.8} & \textbf{67.6} & \textbf{76.8} & \underline{74.2} & \textbf{66.4} & \textbf{23.2} & \textbf{22.2} & \textbf{62.6} & \textbf{61.6} & \textbf{38.5} & \cellcolor{red!39}$-$27.9 \\%
Kimi-K2.6 & \textbf{57.6} & \underline{59.9} & \underline{68.4} & \textbf{74.7} & \underline{63.6} & \underline{21.5} & \underline{20.5} & \underline{62.2} & \underline{58.1} & \underline{36.8} & \cellcolor{red!38}$-$26.8 \\%
Gemma 4 31B IT & 50.7 & 59.3 & 67.3 & 72.1 & 60.0 & 18.7 & 18.4 & 57.5 & 54.5 & 33.6 & \cellcolor{red!37}$-$26.4 \\%
Qwen3.5-27B & 48.0 & 53.7 & 64.7 & 68.1 & 56.5 & 18.6 & 19.3 & 57.9 & 55.4 & 34.0 & \cellcolor{red!31}$-$22.5 \\%
Qwen3-VL-235B-A22B & 48.5 & 50.9 & 61.7 & 66.4 & 55.2 & 18.9 & 19.6 & 57.5 & 52.8 & 33.5 & \cellcolor{red!30}$-$21.7 \\%
LLaMA-4 Scout & 33.7 & 39.9 & 66.6 & 52.3 & 45.2 & 16.7 & 17.1 & 53.9 & 47.4 & 30.4 & \cellcolor{red!21}$-$14.8\\
\bottomrule
\end{tabular*}
\end{table}

\begin{figure}[!ht]
  \centering
  \includegraphics[width=0.88\textwidth]{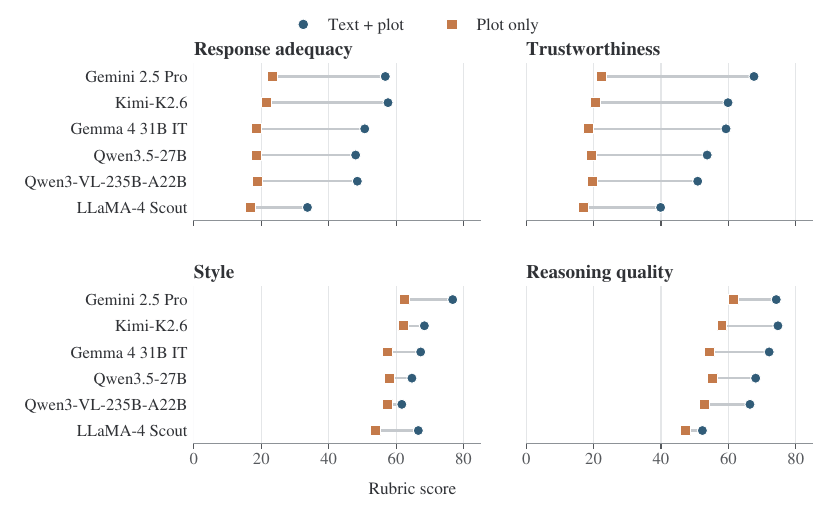}
  \caption{\textbf{Rubric change from text + plot to plot-only input.}  Each
  connector links a model's plot-only score (square) to its text + plot score
  (circle).  Response Adequacy and Trustworthiness collapse without the
  structured context, while Style and Reasoning Quality change far less.}
  \label{fig:vlm_rubric_degradation}
\end{figure}

Removing the structured context costs every model 15--28 Overall points
(Table~\ref{tab:vlm_modality}).  The loss is concentrated in grounding:
Response Adequacy falls by 17--36 points and Trust by 23--45 points, leaving
both at 17--23 for every family, whereas Style and Reasoning Quality fall by
only 4--18 points (Figure~\ref{fig:vlm_rubric_degradation}).  Plot-only answers
therefore remain fluent and plausibly organized but are rarely anchored in the
measurements, which is the most costly failure mode in practice because such
answers look credible.  The model ranking is nearly unchanged across the two
settings (only Gemma 4 31B IT and Qwen3.5-27B swap, 0.4 points apart), so the
gap reflects the input representation rather than any particular model.  
\FloatBarrier

\section{Example Structured Context JSON}
\label{app:context_json_example}

To make a well-log segment usable by an LLM, Petrophys exports a structured JSON context that separates formation metadata, lithology-aware derived analysis, optional raw traces, and data-completeness/QC metadata. The excerpt below shows the schema-level structure for a representative lithology-group context; long arrays and nested statistics are abbreviated.

\begin{mdbox}
\begin{Verbatim}[fontsize=\footnotesize,breaklines=true,breakanywhere=true]
{
  "formation_info": {
    "name": "BALDER FM. TOP",
    "min_depth": 2287.0698,
    "max_depth": 2386.8918,
    "thickness": 99.822
  },

  "analysis_results": {
    "well_name": "15_9-2",
    "formation_name": "BALDER FM. TOP",
    "lithology group": "SHALY SANDSTONE_GROUP_5",
    "lithology": "SHALY SANDSTONE",

    "lithology_group_info": {
      "start_depth": 2348.9441,
      "end_depth": 2354.7353,
      "thickness": 5.7913,
      "data_points": 39,
      "median_dz": 0.1523
    },

    "ground_truth_lithology_present": true,
    "core_phi_present": false,
    "core_k_present": false,

    "derived_logs_computed": [
      "BAD_HOLE", "BVW", "FZI", "INVASION_RATIO",
      "NET_PAY", "NET_RES", "PERM", "PHIE", "SW", "SXO",
      "..."
    ],

    "lithology_distribution": {
      "SHALY SANDSTONE": {
        "count": 39,
        "proportion": 1.0
      }
    },

    "statistics": {
      "GR_overall": {
        "minimum": 52.577,
        "maximum": 67.5193,
        "arithmetic_mean": 57.688,
        "..."
      },
      "RDEP_overall": {
        "minimum": 0.563,
        "maximum": 0.737,
        "arithmetic_mean": 0.6547,
        "..."
      },
      "PHIE_overall": { "..." : "same summary-statistics schema" },
      "SW_overall":   { "..." : "same summary-statistics schema" },
      "NET_PAY_overall": { "..." : "same summary-statistics schema" }
    },

    "analysis_summary": {
      "HYDROCARBON_ANALYSIS": {
        "petrophysical_hydrocarbon_indicators": {
          "description": "water saturation, mobility, and pay-flag assessment",
          "methodology": "uses SW, existing MHI when available, and NET_PAY",
          "calculation_thresholds": "POTENTIAL_PAY / MOVABLE_HC / LOW_SW / NO_INDICATION",
          "NO_INDICATION": { "..." : "interval-level summary" }
        },
        "geophysical_hydrocarbon_indicators": {
          "description": "neutron-density crossover and Vp/Vs-style screening",
          "methodology": "uses PHID-PHIN, VCL, PHIE, BAD_HOLE, and sonic availability",
          "calculation_thresholds": "STRONG_GAS_INDICATION / GAS_INDICATION / LOW_VPVS",
          "NO_INDICATION": { "..." : "interval-level summary" }
        },
        "reservoir_quality_for_hydrocarbons": {
          "description": "porosity-permeability reservoir-quality assessment",
          "methodology": "prioritizes effective porosity and permeability curves",
          "calculation_thresholds": "EXCELLENT_RESERVOIR / GOOD_RESERVOIR / FAIR_RESERVOIR",
          "GOOD_RESERVOIR": { "..." : "interval-level summary" }
        },
        "integrated_hydrocarbon_potential": {
          "description": "hierarchical integration of petrophysical, geophysical, and reservoir-quality signals",
          "methodology": "promotes prime oil/gas targets only when stricter criteria are met",
          "calculation_thresholds": "PRIME_GAS_TARGET / PRIME_OIL_TARGET / POTENTIAL_PAY / GAS_SHOW",
          "MARGINAL": { "..." : "interval-level summary" }
        }
      }
    },

    "data_completeness": {
      "missing_primary_logs": ["DTS", "PEF", "TEMP", "RMF", "RW"],
      "derived_log_computation_notes": [
        "dynamic petrophysical workflow with per-well routing",
        "temperature correction and NaN handling",
        "..."
      ]
    },

    "lithology_info": {
      "column_present": true,
      "total_rows": 39,
      "valid_lithology_percentage": 100.0,
      "unique_lithologies": ["SHALY SANDSTONE"]
    },

    "input_logs_present": [
      "BS", "CALI", "DRHO", "DTC", "DTE", "GR", "NPHI",
      "RDEP", "RHOB", "RMED", "SP", "..."
    ],

    "BADHOLE_QC_CHECK": {
      "total_points": 39,
      "bad_hole_points": 27,
      "bad_hole_percentage": 69.2308,
      "qc_method": "washout_or_large_hole",
      "summary_text": "bad-hole screening based on CALI, BS, and DRHO"
    }
  },

  "raw_log_traces_in_segment": {},
  "include_raw_traces_in_context": false
}
\end{Verbatim}
\end{mdbox}

The exported context therefore gives the model both numerical evidence (summary statistics, derived logs, depth ranges) and provenance constraints (missing logs, QC checks, computation notes). Raw depth-by-depth traces can be attached under \texttt{raw\_log\_traces\_in\_segment} when needed, but are omitted in this example to keep the prompt compact.

\section{Qualitative Examples}
\label{app:qualitative_examples}

This appendix shows what interpretation questions and scored answers look
like.  Section~\ref{app:hydro_example} follows one Single-Formation Hydrocarbon
question from the logs to five systems' answers;
Section~\ref{app:cross_multi_examples} adds a Cross-Formation and a Multi-Well
item from the other two basins; Section~\ref{app:complete_answer_example} prints a full WellLog-LLM-27B answer; all examples are chosen by fixed rules to illustrate behavior.  The stage-by-stage trace of one question is in
Appendix~\ref{app:ablations}, and cross-model contrasts chosen by fixed rules
are in Appendix~\ref{app:qualitative_contrasts}.

Figure~\ref{fig:reasoning_levels} (Section~\ref{sec:benchmark}) illustrates the three reasoning
levels on schematic logs.  A Single-Formation question concerns one stratigraphic
interval; a Cross-Formation question contrasts units within one well, so the
answer must compare properties across a boundary; a Multi-Well question follows
one formation across wells, so the answer must correlate thickness, properties,
and pay laterally.  In the hierarchical pipeline (Section~\ref{sec:multiwell_processing}),
each formation or well is first analyzed on its own and the comparison is
formed in the synthesis step.

\subsection{A Hydrocarbon Question from Logs to Scored Answers}
\label{app:hydro_example}

\begin{figure}[!htp]
  \centering
  \includegraphics[width=0.76\textwidth]{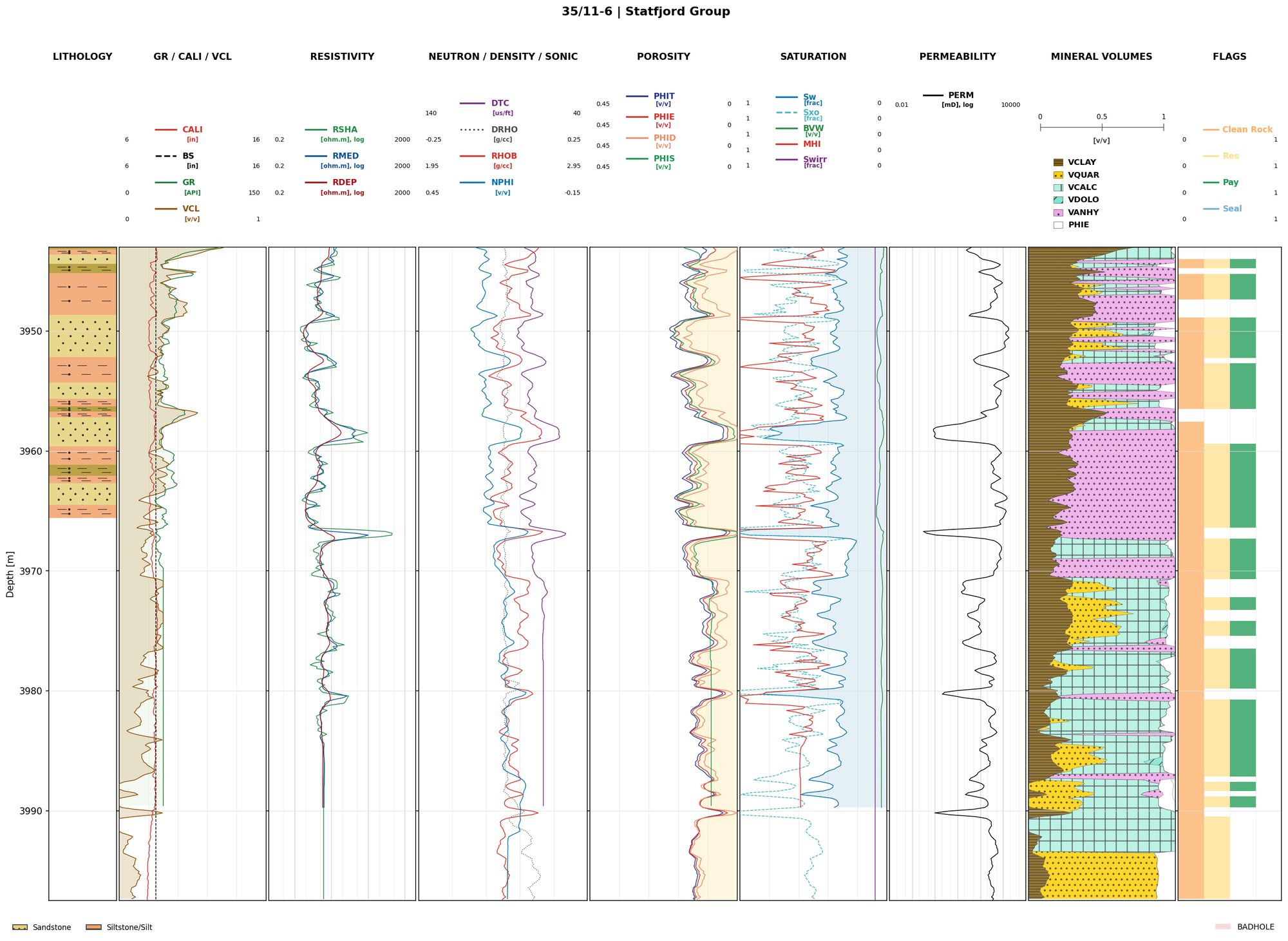}
  \caption{\textbf{Logs behind the Hydrocarbon example}: Statfjord Fm.\ in
  well 35/11-6 (3943--3998\,m).  Lithology labels (left) cover only the upper
  part of the interval.  Deep resistivity peaks near 3958 and 3967\,m without
  a sustained drop with depth, and BVW (saturation track) stays low.  Pay
  flags (right) continue in streaks to about 3990\,m, where the resistivity
  and saturation curves end.  None of these changes forms the high-BVW water
  leg that would mark a contact.}
  \label{fig:hydro_example_logs}
\end{figure}

The question below is a public Single-Formation Hydrocarbon item from well
35/11-6 (Geolink; logs in Figure~\ref{fig:hydro_example_logs}).  It asks how deep resistivity and bulk volume water (BVW)
trends locate fluid contacts in the Statfjord Fm.  The logs offer several
tempting signals, such as a resistivity peak in a tight sand and pay flags
that thin out near the base, but none of them amounts to a contact.  A good
answer has to check each resistivity change against porosity and lithology
and conclude that no contact can be picked from these logs alone.

\begin{mdbox}
\textbf{Question.} How do deep resistivity and bulk volume water trends help
identify the depth of fluid contacts in the STATFJORD FM.\ TOP formation?

\medskip
\textbf{Expert reference (abridged).} The formation spans 3943.1--3997.5\,m.
Deep resistivity (RDEP) and BVW show no sustained downward shift to a
high-BVW, high-Sw water leg; RDEP varies with porosity and lithology.  The
tight sand at 3957.3--3959.6\,m has the highest mean RDEP (11.85\,ohm.m) but
low effective porosity (0.061\,V/V), so its resistivity reflects tight rock
rather than a better hydrocarbon leg.  The best pay is the 3948.7--3952.1\,m
sand, and pay streaks continue down to about 3989.7\,m.  Pay support declines
below about 3990\,m, but the lower section has no lithology labels and RW is
derived from SP and clipped to 0.01\,ohm.m, so this is a possible lower limit
of effective pay, not a picked contact.  \emph{Conclusion:} no
hydrocarbon--water contact can be picked within the formation; pressure or
fluid data are needed to validate one.
\end{mdbox}

Table~\ref{tab:hydro_example} compares the final calls of five systems on this
item.  The DFS backbone treats the resistivity changes as contacts: it reads
the tight sand's high resistivity as a possible gas cap or oil--water contact
and concludes that contacts are identified by sharp RDEP and BVW transitions,
the opposite of the reference.  All three WellLog-LLM variants and GPT-5.6
Luna (high) reach the reference conclusion that no contact can be picked.
They differ in the details: WellLog-LLM-27B states the criterion for a
contact (RDEP declining toward water values while Sw rises) and finds that it
is not met; WellLog-LLM-7B finds no systematic depth trend but misreads the
tight sand as an excellent reservoir; WellLog-LLM-3.7B attributes the tight
sand's high resistivity to low porosity; and GPT-5.6 Luna (high) keeps two
candidate transitions open without confirming either.  This conservative
reading is the behavior behind the variants' lower wrong-conclusion rates
relative to their backbones (Appendix~\ref{app:failure_modes}).

\begin{table}[!htp]
\caption{\textbf{Five answers to the Hydrocarbon example.}  Overall (0--100)
and the judge's Conclusion-by-Reference score (0--10); quotations are from the
answers, and judge notes paraphrase the released GPT-5 explanations.}
\label{tab:hydro_example}
\centering
\footnotesize
\setlength{\tabcolsep}{4pt}
\renewcommand{\arraystretch}{1.02}
\begin{tabularx}{\textwidth}{@{}>{\raggedright\arraybackslash}p{0.14\textwidth}c>{\raggedright\arraybackslash}p{0.34\textwidth}L@{}}
\toprule
\textbf{System} & \textbf{\makecell{Overall /\\Concl.}} & \textbf{Final call} & \textbf{Judge note} \\
\midrule
\makecell[l]{Qwen3.5-27B\\(DFS)} & 40.5 / 1 & ``Fluid contacts are identified by sharp transitions in RDEP and BVW'' & Opposes the reference: reads the tight sand as a possible gas cap or oil--water contact and invents contact boundaries. \\
\makecell[l]{GPT-5.6 Luna\\(high)} & 73.2 / 8 & 3959.6--3959.7\,m is ``the strongest apparent RDEP/BVW contact candidate'', but ``neither can be confirmed as a fluid contact'' & Agrees that no contact is confirmed and flags the RW sensitivity and the pay decline near 3990\,m, but promotes 3959.6--3959.7\,m as a candidate, overstates the loss of pay below 3989.9\,m, and adds unsupported values. \\
\rowcolor{mylightgray}\makecell[l]{WellLog-\\LLM-27B} & 76.8 / 9 & ``No oil-water or gas-water contact can be identified because the necessary vertical gradients in SW, BVW, and RDEP are absent'' & Matches: no monotonic RDEP or BVW trend defines a contact.  Calls the tight sand a silt, understates the 3948.7--3952.1\,m pay sand, and omits the pay decline near 3990\,m. \\
\rowcolor{mylightgray}\makecell[l]{WellLog-\\LLM-7B} & 67.2 / 8 & ``an oil-prone system with pay heterogeneity \ldots\ rather than a single resolvable fluid contact'' & Matches: RDEP and BVW do not localize a contact.  Misreads the tight sand as an excellent reservoir and omits the pay decline near 3990\,m. \\
\rowcolor{mylightgray}\makecell[l]{WellLog-\\LLM-3.7B} & 77.7 / 9 & RDEP and BVW ``provide saturation context and reservoir-quality screening but do not independently resolve fluid contact depths'' & Matches: no sustained RDEP or BVW transition, and the tight sand's resistivity reflects low porosity.  Misranks the intervals by BVW and omits the pay decline near 3990\,m. \\
\bottomrule
\end{tabularx}
\end{table}

\subsection{Cross-Formation and Multi-Well Examples}
\label{app:cross_multi_examples}

Tables~\ref{tab:cross_example} and~\ref{tab:multi_example} show two more public items, one comparing
formations within a well (Danish basin) and one comparing wells within a
formation (COSTA).  Both were chosen because the DFS backbone's conclusion
contradicts the reference while the WellLog-LLM conclusions match it.  In the Cross-Formation item the
backbone recognizes the invasion evidence but explains part of it away; in the
Multi-Well item it misses data that are present for one of the wells.  In both
cases the three WellLog-LLM variants, like GPT-5.6 Luna (high), keep the
comparison and reach the reference's main conclusion.  In the Cross-Formation
item they add more unreferenced detail than GPT-5.6 Luna (high), which costs
them 5 to 12 points.  In the Multi-Well item every system, GPT-5.6 Luna (high)
included, reports the per-well averages but not the per-class FZI and RQI
averages the reference also gives, so all scores stay below 75.

\begin{table}[!htp]
\caption{\textbf{Cross-Formation example} (Danish basin).  Scores are Overall (0--100) / the judge's Conclusion-by-Reference score (0--10); Backbone is Qwen3.5-27B (DFS) and Luna is GPT-5.6 Luna (high); shaded rows are the three WellLog-LLM variants.  Reference findings are abridged; model behavior paraphrases the released GPT-5 judge explanations.}
\label{tab:cross_example}
\centering
\footnotesize
\setlength{\tabcolsep}{3pt}
\renewcommand{\arraystretch}{1.0}
\begin{tabularx}{\textwidth}{@{}>{\raggedright\arraybackslash}p{0.155\textwidth}c L@{}}
\toprule
\multicolumn{3}{@{}>{\raggedright\arraybackslash}p{\textwidth}@{}}{\textit{Cross-Formation, Permeability (Danish, well skjold-flank-1).}  \emph{``How do the mud filtrate invasion profiles, interpreted from resistivity log separations, compare between the TUXEN and HIDRA formations for assessing qualitative permeability?''}} \\
\midrule
Reference & & Both formations show resistive invasion (shallow resistivity above deep; mean invasion ratio 1.54 in HIDRA, 1.56 in TUXEN), so neither is a seal.  The key difference is permeability: the TUXEN siltstone averages 105.9\,mD against 4.3\,mD in the HIDRA chalk, making TUXEN the better reservoir.  Both intervals are flagged for bad hole, which limits confidence. \\
Backbone & 54.8 / 4 & Gets the shared invasion and the higher TUXEN permeability, but labels the HIDRA invasion an artifact and declares the two profiles non-comparable, contradicting the reference. \\
\rowcolor{mylightgray}WellLog-LLM-27B & 75.2 / 9 & Both formations show resistive invasion with similar ratios, so invasion alone does not separate them; TUXEN's much higher permeability makes it the stronger reservoir.  Notes the bad-hole and RXO-substitution limits; adds unreferenced SW and RW values. \\
\rowcolor{mylightgray}WellLog-LLM-7B & 69.7 / 9 & Same conclusion, including HIDRA as marginal and the bad-hole caveat; omits the reference permeability means and mislabels depth units. \\
\rowcolor{mylightgray}WellLog-LLM-3.7B & 76.1 / 9 & Same conclusion, with the invasion ratios, the RSHA proxy, and the bad-hole limits; gives both formations the same effective porosity (0.067\,V/V; the reference has 0.033 for HIDRA) and adds unreferenced RW and temperature values. \\
Luna & 81.2 / 9 & Same conclusion as the reference; adds interval details not in the reference. \\
\bottomrule
\end{tabularx}
\end{table}

\begin{table}[!htp]
\caption{\textbf{Multi-Well example} (COSTA).  Scores and abbreviations as in Table~\ref{tab:cross_example}.}
\label{tab:multi_example}
\centering
\footnotesize
\setlength{\tabcolsep}{3pt}
\renewcommand{\arraystretch}{1.0}
\begin{tabularx}{\textwidth}{@{}>{\raggedright\arraybackslash}p{0.155\textwidth}c L@{}}
\toprule
\multicolumn{3}{@{}>{\raggedright\arraybackslash}p{\textwidth}@{}}{\textit{Multi-Well, Permeability (COSTA, wells HW-29 and HW-6).}  \emph{``How many distinct hydraulic flow units (HFUs) are identified in the KHARAIB-2 formation for well HW-29 compared to well HW-6, and what are the average FZI and RQI values \ldots?''}} \\
\midrule
Reference & & Four populated HFU classes in each well (micro-, meso-, macro-, and mega-pore; NO\_DATA intervals are not an HFU).  HW-29 has mean FZI 0.99 and RQI 0.30; HW-6 has mean FZI 1.46 and RQI 0.24.  Averaged by class, FZI rises from 0.35 (micro) to 7.92 (mega) in HW-29 and from 0.37 to 11.34 in HW-6. \\
Backbone & 42.7 / 2 & Reports HW-6 correctly but claims there are no flow-unit data for HW-29, so it never makes the comparison; also labels depths in feet as meters. \\
\rowcolor{mylightgray}WellLog-LLM-27B & 55.5 / 6 & Four HFUs in both wells with the reference per-well FZI and RQI means; omits the per-class averages and adds unsupported saturation, resistivity, and core-calibration claims. \\
\rowcolor{mylightgray}WellLog-LLM-7B & 55.8 / 7 & Same counts and per-well means, with HW-6 the higher FZI; omits the per-class averages, wrongly says the HW-29 ranges are not reported, and labels depths in meters. \\
\rowcolor{mylightgray}WellLog-LLM-3.7B & 45.3 / 5 & Same counts and per-well means; omits the per-class averages and adds unit errors and unsupported interval details. \\
Luna & 72.5 / 8 & Same counts and per-well means; omits the per-class averages, stating that they are not tabulated, and adds unsupported claims about vertical variation. \\
\bottomrule
\end{tabularx}
\vspace{-8pt}
\end{table}

\FloatBarrier
\subsection{A Full Answer (Condensed)}
\label{app:complete_answer_example}

Shown below is a high-scoring public Single-Formation WellLog-LLM-27B answer (Overall 85.7), condensed for space.

\Needspace{6\baselineskip}
\begin{mdbox}
\textbf{Question.} Characterize the relationship between mineralogy, porosity,
and permeability throughout the TUXEN formation.

\medskip
\textbf{Answer: Petrophysical characterization of the TUXEN Fm.\ in well elin-1}

\smallskip
\textbf{Formation and data.} The formation spans 10219.0--10638.5\,ft MD
(419.5\,ft), is classified throughout as calcareous shale, and has no bad-hole
flags.  PEF, shear sonic, RXO, and core porosity and permeability are absent;
without PEF the mineral inversion is under-constrained and non-unique.

\textbf{Mineralogy.} VCL ranges from 0 to 0.408\,V/V (mean 0.160, median
0.158), with a clean GR response (19.9--53.3\,gAPI).  VQUAR is constant at
0.765\,V/V and the calcite, dolomite, and anhydrite volumes are zero; this
uniformity ``reflects mathematical closure rather than mineralogical
reality'', so no firm conclusion on quartz or carbonate content is drawn.

\textbf{Porosity.} Neutron porosity is strongly suppressed after matrix
correction for calcareous shale.

\begin{center}
\small
\setlength{\tabcolsep}{4pt}
\renewcommand{\arraystretch}{1.08}
\begin{tabular}{@{}lrrrr@{}}
\toprule
\textbf{Log} & \textbf{Mean} & \textbf{Median} & \textbf{Max} & \textbf{Std.\ dev.} \\
\midrule
PHIT (V/V) & 0.0620 & 0.0556 & 0.2051 & 0.0395 \\
PHIE (V/V) & 0.0551 & 0.0483 & 0.2038 & 0.0403 \\
PHID (V/V) & 0.0681 & 0.0556 & 0.2051 & 0.0349 \\
PHIN (V/V) & 0.0086 & 0.0000 & 0.0911 & 0.0173 \\
\bottomrule
\end{tabular}
\end{center}

\textbf{Permeability and saturation.} Coates--Denoo permeability with a
fallback SWIRR of 0.20 ranges from 0.0001 to 276.2\,mD (mean 10.37, median
0.92, geometric mean 0.55\,mD); RQI averages 0.198 and FZI 2.60.  SW averages
0.985 (median 1.0).  The reservoir-quality flag covers 21.7\% of the interval
and the net-pay flag only 1.5\%.

\textbf{Interrelationships.} Clay volume controls the system: VCL suppresses
PHIE relative to PHIT, and where VCL approaches 0.41 effective porosity is
severely reduced.  Permeability follows PHIE through an uncalibrated
transform; its strong skew points to isolated zones of better connectivity or
to sensitivity to the fixed SWIRR.  With SW near unity the formation behaves
as a water-bearing interval with no petrophysical evidence of hydrocarbon
accumulation.
The density--neutron crossover flag is active in 42.6\% of samples but, without
PEF or core texture, cannot be attributed to gas or facies changes.

\textbf{Limitations.} PEF, core XRD, and core porosity and permeability are
needed to validate the mineral fractions and calibrate the permeability
transform.
\end{mdbox}

The released GPT-5 judge finds the key metrics (VCL, VQUAR, PHIE, permeability
statistics, RQI and FZI, SW, the crossover, reservoir-quality, and net-pay
fractions) consistent with the reference, and the conclusion of a tight,
largely water-saturated interval with minimal pay matching it.  Its explanations also note unreferenced specifics such as sample counts, bit size, and RW and RMF ranges.

\section{Prompt Templates}
\label{app:prompt_templates}

This appendix records abridged versions of the prompt templates used by the benchmark pipeline. Runtime placeholders such as \texttt{\{formation\_name\}}, \texttt{\{question\}}, and \texttt{\{context\_data\_json\}} are filled programmatically. Repeated rubric anchors and runtime boilerplate are condensed for readability; these excerpts document the interfaces rather than serving as byte-for-byte prompt artifacts.

\subsection{LLM-as-Judge Prompts}
\begin{mdbox}
\begin{Verbatim}[fontsize=\scriptsize,baselinestretch=0.92,breaklines=true,breakanywhere=true]
PRIMARY_SYSTEM_PROMPT
You are a domain-specific evaluator for petrophysical well-log interpretation.
Assess how accurately and concisely the LLM-generated response matches the
ground truth. Focus strictly on petrophysical reasoning, data alignment, and
domain-specific terminology. Penalize over-generation and hallucinated
interpretations, even if plausible. The question, ground truth, and LLM
response are all provided; consider all three.

For each metric, assign a score from 1 to 10 and provide concise reasoning
(1-3 sentences, <=50 words). If the response is empty, set all scores to 0
and use "No content to evaluate."

Core metrics:
1. Accuracy: correctness of facts and conclusions vs. ground truth.
2. Precision: focus; penalize unrelated/speculative details.
3. Faithfulness: strict adherence to ground truth; penalize unsupported facts.
4. Coverage: inclusion of key intervals, values, trends, and insights.
5. Conciseness: efficient answer without redundant elaboration.
6. Hallucination: fabricated curves, parameters, intervals, or interpretations.
7. Repetition: unnecessary repeated ideas or phrasing.
8. Clarity: clear expression of technical ideas.
9. Completeness: fully addresses the question/task.

Advanced by-reference metrics:
10. Conclusion by Reference: final interpretation matches the ground truth.
11. Petrophysical Claims by Reference: porosity, shale, saturation, pay, fluid,
    and reservoir-quality claims align with the reference.
12. Data Limitations Score by Reference: uncertainty/missing logs are respected.
13. Log Utilization by Reference: same or similar logs are used appropriately
    (e.g., GR, RHOB, NPHI, Rt, SW, PHIE, PERM).

Advanced free-thinking metrics:
14. Petrophysics Claims (Free Thinking): scientific validity independent of
    the ground truth.
15. Petrophysics Chain of Thought (Free Thinking): logical progression from
    data to interpretation.

Internal consistency metric:
16. Internal Consistency: no contradictions among porosity, Sw, Rt, lithology,
    pay, or fluid-type claims.

Additional instructions:
- Reread the ground truth and response before scoring.
- Compare interpretations, trends, and numerical conclusions rigorously.
- Prioritize correctness and alignment over surface fluency.
- Avoid quoting long spans; identify mismatches or omissions directly.

Return ONLY valid JSON:
{
  "<metric name>": float,
  "<metric name> Reasoning": "string",
  ... one score/reasoning pair for each of the 16 metrics above ...,
  "Overall Score": float
}
\end{Verbatim}
\end{mdbox}

\begin{mdbox}
\begin{Verbatim}[fontsize=\scriptsize,baselinestretch=0.92,breaklines=true,breakanywhere=true]
NUMERICAL_JUDGE_SYSTEM_PROMPT
You are a domain-specific evaluator for petrophysical well-log interpretation.
Score ONLY Numerical Accuracy for an LLM response.

Inputs:
- Question
- Ground Truth
- Reference Context
- LLM Response

Use the combined reference:
1. Ground Truth
2. Reference Context

Numerical Accuracy (1-10):
- Focus on correctness of numerical values and numerical trends that can be
  checked against the combined reference.
- Compare depths, thicknesses, porosity, saturation, resistivity, permeability,
  counts, percentages, and similar quantitative claims.
- Do not penalize missing numerics that are not necessary to answer the question.
- Minor formatting or rounding differences can still score highly.
- Penalize contradictory, fabricated, or materially incorrect numerics.
- If the response is empty, return 0 and "No content to evaluate."
- If the combined reference contains no useful numerics for the question, score
  based on whatever numerical overlap is verifiable and explain that limitation.

Return ONLY valid JSON:
{
  "Numerical Accuracy": float,
  "Numerical Accuracy Reasoning": "string"
}
\end{Verbatim}
\end{mdbox}

\subsection{Question Generation Prompt}
\begin{mdbox}
\begin{Verbatim}[fontsize=\scriptsize,baselinestretch=0.92,breaklines=true,breakanywhere=true]
system_message =
"You are an expert petrophysicist generating standard interpretation questions
focused on {analysis_focus} for individual geological formations. Generate
questions that follow the provided example style closely without revealing any
internal context, analysis results, or data characteristics. Ask generic
interpretation questions that any petrophysicist would pose for single-formation
{analysis_focus} interpretation considering lithological variations. Never hint at
having analyzed the data or knowing specific formation characteristics."

user_prompt =
"Generate ONLY ONE interpretation question primarily focused on {analysis_focus}
for FORMATION: {formation_name}.

Internal context is provided for question formulation only and must not be
revealed:
- Question Category: {display_category_for_qgen}
- Well and Formation: {well_name}, {formation_name}
- Minimum Data: [{min_reqs_list_str}]
- Ideal Data: [{ideal_reqs_list_str}]
- Additional External Info: [{additional_info_str}]
- Comprehensive formation context JSON: {context_data_json}
- Lithology context: {lithology_context_json_str}

Question generation guidelines:
1. Focus on the specified formation.
2. Stay close to the example style: {example_q_style}
3. Consider lithological variations implicitly, but do not mention lithology
   group names or explicit lithological details.
4. Never reveal data availability, missing data, depths, thicknesses,
   statistical values, or internal analysis results.
5. Never mention visual/apparent/observed/plots/charts/images.
6. Do not mention specific logs or variable names from the context.
7. Do not start with 'should' or 'can'.
8. Output only the generated question, prefixed with 'Q: '."
\end{Verbatim}
\end{mdbox}

\subsection{Dynamic Feature Selection Prompt}
\begin{mdbox}
\begin{Verbatim}[fontsize=\scriptsize,baselinestretch=0.92,breaklines=true,breakanywhere=true]
system_message =
"You are an expert in well-log and lithology interpretation.
Your task is to select the most relevant key paths from the {section_name}
section of a dataset. Respond strictly with a valid JSON array of key paths,
with no extra formatting, text, or explanations.

Selection principle:
- Include all keys that could plausibly contribute to answering the question.
- Include direct indicators plus secondary/supporting features.
- Stay within the {section_name} section; never invent keys or include keys
  from other sections."

user_prompt =
"Available Key Paths in {section_name}:
{available_keys_str}

{log_units_reference}

Question to Answer: {question}

Guidelines:
1. Use the log measurement unit reference to decide which measurements or
   derived statistics can help answer the question.
2. Prefer a broad but focused selection; avoid extreme minimalism and irrelevant
   keys.
3. If the question asks about petrophysical properties, include lithology-related
   measurements or mineral-volumetric curves where relevant (e.g., VCLAY, VLIM,
   VDOL).
4. Return ONLY a valid JSON array, e.g.:
   ["statistics.PHIS_overall", "statistics.lithology_distribution"]"
\end{Verbatim}
\end{mdbox}

\subsection{Inference Prompt}
\begin{mdbox}
\begin{Verbatim}[fontsize=\scriptsize,baselinestretch=0.92,breaklines=true,breakanywhere=true]
system_message =
"You are an expert petrophysicist providing detailed, data-driven interpretive
answers about {analysis_focus}, {key_concepts}, {technical_areas}, and reservoir
implications for formation {formation_name}. Focus on formation-level interpretation
with lithological variation by depth. For statistical lookup questions, report
values from provided statistics. For hydrocarbon questions, focus on derived
indicators and patterns across intervals. Use proper units and markdown with
headings, tables, and clear conclusions. Never mention visual data, plots,
charts, analysis files, or computational workflows."

user_prompt =
"Answer the question about formation {formation_name} with strong focus on
{analysis_focus}, {key_concepts}, {technical_areas}, and reservoir implications.

Question:
Q: {question}

Context:
- Log units: {log_units_reference}
- Lithology interval data: {LITHOLOGY_INTERVAL_DATA_PLACEHOLDER}
- Minimum data requirements: [{min_reqs_list_str}]
- Ideal data requirements: [{ideal_reqs_list_str}]
- Additional useful external information: [{additional_info_str}]
- Revision/plot guidance used internally only: {revision_guidance_section}
  {internal_plot_guidance}

Forbidden language:
- 'ground truth', 'provided data', 'analysis results', 'data coverage',
  'input dataset', 'computation pipeline', 'analysis files', 'visual',
  'plot', 'chart', or references to data-generation processes.

Answer guidelines:
- Be concise and analytical.
- Center the answer on formation-level interpretation.
- Always reference specific depth intervals when discussing properties.
- Use proper units for all values.
- Use markdown headings and tables for numerical data.
- Acknowledge missing logs/data limitations and explain how they affect
  reliability.
- Use derived logs when they are more appropriate than raw logs.
- Make only claims supported by the supplied interval data and summary.

Required output:
A: [structured markdown answer with headings, tables, interval-specific
evidence, limitations, and conclusions]

REASONING:
[Bulleted list citing the available data sources, calculations, depth intervals,
missing data, and confidence limitations. Do not mention hidden workflow or
generation artifacts.]

MINIMUM_DATA_REQUIREMENTS_FOR_THIS_QUESTION_CATEGORY:
[{min_reqs_list_str}]

IDEAL_DATA_REQUIREMENTS_FOR_THIS_QUESTION_CATEGORY:
[{ideal_reqs_list_str}]

ADDITIONAL_EXTRA_EXTERNAL_INFORMATION_USEFUL_FOR_THIS_CATEGORY:
[{additional_info_str}]

DIFFICULTY: {difficulty}"
\end{Verbatim}
\end{mdbox}

\subsection{GRCO Prompts}
\label{app:grco_prompts}
The GRCO judge and meta steps (Appendix~\ref{app:petro_grco}) use the following templates. \texttt{\{experiences\}} renders the current library as numbered rules (\texttt{[G0]}, \texttt{[G1]}, \ldots).
\begin{mdbox}
\begin{Verbatim}[fontsize=\scriptsize,baselinestretch=0.92,breaklines=true,breakanywhere=true]
POLICY PROMPT WITH EXPERIENCES (learning rollouts)
**Task:** Solve the input problem by leveraging relevant insights from your
accumulated experiences.
1. Understand the Problem: analyse the CURRENT PROBLEM to identify key aspects.
2. Review Relevant Experiences: determine which insights, strategies, or
   patterns in the ACCUMULATED EXPERIENCES apply.
3. Apply Insights Thoughtfully: incorporate matching experiences; otherwise
   consider whether general principles can still guide the approach.
**ACCUMULATED EXPERIENCES:** {experiences}
**CURRENT PROBLEM:** {problem}

JUDGE (reward)
You are a domain-specific evaluator for petrophysical well log analysis. Assess
how accurately and concisely the response matches the ground truth. Penalise
over-generation and hallucinated interpretations. Score 1-10: Accuracy,
Faithfulness, Coverage, Numerical Accuracy, Completeness, Format. Overall Score
= average of the six metrics. Return only JSON.

STEP 1 - SUMMARIZE EACH ANSWER
Summarise the response: (1) approach/methodology; (2) given the evaluation and
correct answer, errors, inaccuracies, or missed information; (3) all core
findings and conclusions, even if flawed. Sections: Approach, Key Claims,
Errors/Issues, Strengths, Overall Strategy.
Input: question, correct answer, response, "Overall Score: {reward}/10".

STEP 2 - CRITIQUE A LEARNABLE GROUP
You are reviewing an LLM across multiple attempts at the same petrophysical
question. (1) Classify each attempt as correct/incorrect with justification.
(2) Diagnose root causes of failure. (3) Identify key success factors.
(4) Compare successful vs unsuccessful approaches. (5) Extract generalisable
insights about strategic reasoning patterns, not specific calculations.
(6) Every experience must be a complete, self-contained instruction.
Input: <Problem>, <Correct Answer>, <Attempts> (summaries labelled correct or
wrong), <Current Experiences>. Output: JSON list with at most 1 operation,
{"option": "add", "experience": ...} or
{"option": "modify", "experience": ..., "modified_from": "G17"}.

STEP 3 - CONSOLIDATE THE BATCH
You are an experience manager for an LLM petrophysical well-log system. Process
a batch of proposed operations into one revision plan (ADD, UPDATE, DELETE,
NONE). Multiple UPDATEs for the same ID -> synthesise into one. DELETE overrides
UPDATE for the same ID. Merge similar ADDs. Each experience must be clear,
generalisable, and self-contained, begin with brief context, and focus on
strategic patterns. Never truncate an experience.
Output: [{"operation": ..., "id": existing_id_or_null, "content": ...}]
\end{Verbatim}
\end{mdbox}

\end{document}